%% file: main.tex
\documentclass[10pt,twocolumn,letterpaper]{article}

\usepackage[pagenumbers]{cvpr} 

\input{preamble}

\definecolor{cvprblue}{rgb}{0.21,0.49,0.74}
\usepackage[pagebackref,breaklinks,colorlinks,allcolors=cvprblue]{hyperref}

\def\confName{CVPR}
\def\confYear{2027}

\title{Move and Reweight: Robust Accuracy under Joint Distribution Shifts Reduces to Margins}

\author{Hon Ming Yam$^{1}$ \quad Chun Pong Lau$^{1}$\\
$^{1}$City University of Hong Kong \quad 
{\tt\small \{hmyam4, cplau27\}@cityu.edu.hk}
}

\begin{document}
\twocolumn[{%
\renewcommand\twocolumn[1][]{#1}%
\maketitle
\begin{center}
\vspace{-1.6em}
\includegraphics[width=0.8\textwidth]{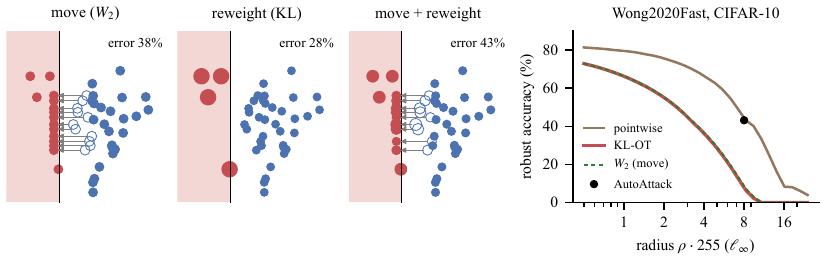}
\captionsetup{hypcap=false}%
\captionof{figure}{\textbf{Moving, reweighting, and both.} \emph{Left three panels:} worst-case distributions on a 2-D
toy problem with the decision boundary at $x_1=0$ (shaded side misclassified; marker area $\propto$ weight) under a
transport-only ($W_2$), a reweighting-only (KL) and a move-and-reweight budget. Moving flips the cheapest points;
reweighting up-weights points that are already wrong; doing both moves the points below a cutoff and up-weights them,
which gives the largest error. \emph{Right:} robust accuracy of \texttt{Wong2020Fast} on CIFAR-10 against the
$\ell_\infty$ radius, all curves computed from one set of margins (\cref{thm:margin}); the dot is AutoAttack at
$8/255$. KL-OT uses $s=64/255$ and is never above $W_2$, since its ball contains the $W_2$ ball. At $8/255$ its worst case moves the images by $7.9/255$ in root mean square, and none by more than the cutoff, $16.1/255$.}
\label{fig:teaser}
\vspace{0.8em}
\end{center}
}]
\input{sec/0_abstract}
\input{sec/1_intro}
\input{sec/2_related}
\input{sec/3_sets}
\input{sec/4_accuracy}
\input{sec/5_loss}
\input{sec/6_experiments}
\input{sec/7_conclusion}
{
    \small
    \bibliographystyle{ieeenat_fullname}
    \bibliography{main}
}

\clearpage
\onecolumn  
\setcounter{page}{1}
\renewcommand{\thepage}{S\arabic{page}}
\begin{center}
\Large\textbf{\thetitle}\\[0.5em]
Supplementary Material
\end{center}
\vspace{1em}
\setcounter{section}{0}
\setcounter{equation}{0}
\setcounter{table}{0}
\setcounter{figure}{0}
\setcounter{theorem}{0}
\setcounter{algorithm}{0}
\renewcommand{\thesection}{S\arabic{section}}
\renewcommand{\theequation}{S\arabic{equation}}
\renewcommand{\thetable}{S\arabic{table}}
\renewcommand{\thefigure}{S\arabic{figure}}
\renewcommand{\thetheorem}{S\arabic{theorem}}
\renewcommand{\thealgorithm}{S\arabic{algorithm}}
\renewcommand{\theHsection}{S\arabic{section}}
\renewcommand{\theHequation}{S\arabic{equation}}
\renewcommand{\theHtable}{S\arabic{table}}
\renewcommand{\theHfigure}{S\arabic{figure}}
\renewcommand{\theHtheorem}{S\arabic{theorem}}
\renewcommand{\theHalgorithm}{S\arabic{algorithm}}
\input{sec/X_suppl}

\end{document}

%% file: preamble.tex
\usepackage[T1]{fontenc} 
\usepackage{amsthm}
\usepackage{dsfont}
\usepackage{algorithm}
\usepackage{algpseudocode}
\usepackage{colortbl}
\definecolor{oursbg}{gray}{0.91}  

\AtEndPreamble{%
\newtheorem{theorem}{Theorem}
\newtheorem{proposition}[theorem]{Proposition}
\newtheorem{corollary}[theorem]{Corollary}
\newtheorem{lemma}[theorem]{Lemma}
\crefname{lemma}{Lemma}{Lemmas}\crefname{proposition}{Proposition}{Propositions}\crefname{corollary}{Corollary}{Corollaries}}

\newcommand{\mreval}{MR-Eval}
\newcommand{\mrattack}{MR-Attack}
\newcommand{\RA}{\mathrm{RA}}
\newcommand{\Err}{\mathrm{Err}}
\newcommand{\E}{\mathbb E}
\newcommand{\KL}{\mathrm{KL}}
\newcommand{\HK}{\mathrm{HK}}
\newcommand{\U}{\mathcal U}
\newcommand{\by}[1]{\text{\footnotesize(#1)}}

%% file: sec/0_abstract.tex
\begin{abstract}
Distribution shifts in vision often perturb every image a little and also change how often each kind of image occurs.
Robustness evaluations measure one effect at a time: pointwise and Wasserstein attacks perturb images but keep their
weights, and divergence balls only reweight. We evaluate image classifiers over two sets of distributions that do both:
the Hellinger--Kantorovich (HK) ball and the Kullback--Leibler-regularised optimal transport (KL-OT) ball. We prove that
the worst-case error over either set depends only on the per-sample margins, the distances from the test images to the
decision boundary, through a one-dimensional convex problem. No surrogate loss and no separation assumption are needed.
Margins from attacks then bound robust accuracy from above, certified radii bound it from below, and one set of margins
serves every budget and both sets. For a smooth loss, by contrast, both sets share a closed-form first-order
sensitivity built from the variance and the gradient of the loss, which is why loss-based scores misrank models. Our
method, Move-and-Reweight Evaluation (\mreval), combines per-sample attacks with this exact problem. On 14
RobustBench networks and the full CIFAR-10 test set, its Wasserstein bound is below the official numbers of the
Wasserstein distributional attack (WDA) on every defended model, by 0.9--12.5 points, and reweighting lowers the bound
by a further 0.7--1.5 points at a matched budget. Moving and reweighting together leave 7.6--50.6\% robust accuracy
where AutoAttack reports 43.2--83.7\%.
\end{abstract}

%% file: sec/1_intro.tex
\section{Introduction}
\label{sec:intro}

A classifier that resists small changes to single images can still fail when the test data change as a whole. Real
distribution shifts often do two things at once. A new camera, new weather or compression changes every image a little;
we call this \emph{moving} the data~\cite{hendrycks2019benchmarking,recht2018cifar,taori2020measuring}. Some kinds of
images also become more common than they were in training, such as one class or one subpopulation; we call this
\emph{reweighting} the data~\cite{lipton2018detecting,koh2021wilds}. An adversary who controls part of the test traffic
can do both: perturb the images that are easiest to break, and send more of them. To trust a model under such shifts,
we need its \emph{robust accuracy}: its accuracy on the worst distribution that a given budget of moving and
reweighting can reach.

\paragraph{What existing evaluations miss.} Each evaluation in use measures one of the two effects. \emph{Pointwise}
evaluation~\cite{szegedy2014intriguing,goodfellow2015explaining,madry2018towards}, standardised by AutoAttack
(AA)~\cite{croce2020reliable}, gives every image the same perturbation budget and keeps its weight. \emph{Wasserstein}
evaluation, with Wasserstein projected gradient descent (W-PGD)~\cite{bai2023wasserstein} and the Wasserstein
distributional attack (WDA)~\cite{le2025wasserstein}, lets the adversary spend a total budget unevenly across images,
but every image keeps its weight. Balls of a divergence such as the Kullback--Leibler (KL)
divergence~\cite{namkoong2017variance,duchi2021statistics,sagawa2020distributionally} only reweight. Two sets of
distributions allow both: the Hellinger--Kantorovich (HK) ball~\cite{chizat2018unbalanced,liero2018optimal} and the
KL-regularised optimal transport (KL-OT) ball~\cite{birrell2023adversarially}. Both have served as training objectives,
but there is no method to evaluate or certify robust accuracy over them. Our experiments show three concrete gaps.
(i)~Pointwise numbers are optimistic: on the 13 defended networks of \cref{tab:main}, AutoAttack reports 43.2--83.7\%,
while moving and reweighting with the same radius leave 7.6--50.6\%; reweighting alone leaves 73.4--88.9\%.
(ii)~The Wasserstein attacks search for misclassified points at a fixed radius and miss closer ones: adding the points
of W-PGD's own run at four times the radius lowers its Wasserstein robust accuracy by 10.8--17.0 points, and the closer points we find give 0.9--12.5
points less than the official WDA numbers (\cref{sec:exp-scale}). (iii)~Scores computed on a surrogate loss such as the
cross-entropy (CE) rank models poorly: their Kendall rank correlation $\tau$ with KL-OT robust accuracy is 0.52 for
$\ell_\infty$ and 0.79 for $\ell_2$ models (\cref{tab:rank}).

\paragraph{Our approach.} For accuracy, only one number per image matters: its \emph{margin}, the distance from the
image to the closest misclassified point~\cite{elsayed2018large}. We prove that robust accuracy over either ball is a
function of the margins alone, given by a one-dimensional convex problem. The worst case is simple
(\cref{fig:teaser}): the adversary pushes every image whose margin is below a cutoff just across the decision boundary,
and gives more weight to the images that are cheap to break or already wrong. Evaluation therefore splits into two
stages: estimate each margin with any per-image attack, then solve the one-dimensional problem exactly. Margins from
attacks give upper bounds, certified radii give lower bounds, and one set of margins serves every
budget and both balls.

\noindent Our contributions are:
\begin{itemize}[leftmargin=*,itemsep=1pt,topsep=2pt]
\item \emph{Theory for accuracy.} We reduce robust accuracy over the HK and KL-OT balls exactly to margins
(\cref{thm:margin}), give the worst case explicitly, bound it from both sides with attacks and certificates
(\cref{cor:sandwich}), and show that at small budgets it falls as $\sqrt r$ or $r^{\beta/(\beta+2)}$, set by how many
images lie close to the boundary (\cref{prop:regimes}).
\item \emph{Why loss-based scores misrank models.} For a smooth loss, both balls share a closed-form first-order
sensitivity built from the variance and the gradient of the loss (\cref{thm:universal}); they separate at second order
(\cref{thm:second}) and by mass creation beyond a threshold (\cref{prop:teleport}). Loss and accuracy depend on
different statistics, which explains the misranking reported in~\cite{le2025wasserstein}.
\item \emph{An evaluation method.} \mreval\ (Move-and-Reweight Evaluation) keeps the closest point found by several
margin estimators for each image and then allocates the budget exactly (\cref{fig:pipeline}, \cref{alg:mr-eval}).
\item \emph{An evaluation at scale.} On 14 RobustBench~\cite{croce2021robustbench} networks and the full CIFAR-10 test
set, against the official code of W-PGD and WDA, \mreval\ gives the lowest Wasserstein bound on every defended model,
measures the extra harm of reweighting, and gives certified lower bounds for 1-Lipschitz networks (\cref{sec:exp}).
\end{itemize}

%% file: sec/2_related.tex
\section{Related work}
\label{sec:related}

\paragraph{Pointwise and distributional robustness.} Evaluations with weak attacks have
overstated robustness~\cite{carlini2017towards,athalye2018obfuscated}. AutoAttack~\cite{croce2020reliable}, an ensemble
of APGD, FAB~\cite{croce2020minimally} and Square~\cite{andriushchenko2020square}, and
RobustBench~\cite{croce2021robustbench} standardise pointwise evaluation. Bai \etal~\cite{bai2023wasserstein} introduce W-PGD, a Wasserstein variant of projected gradient
descent (PGD) that maximises a surrogate loss, and convert loss sensitivities into accuracy under a separation
assumption; its error points come from a search at a fixed radius on a surrogate loss, not from the closest error
points. The Wasserstein
distributional attack (WDA) of Le \etal~\cite{le2025wasserstein} searches candidate error points at a given radius
and allocates the budget with a linear program; on identical margins this allocation equals ours (\cref{app:wda}), so
the gap in \cref{tab:main} comes from the candidates. Ho-Nguyen and Wright~\cite{ho2023adversarial} write the
Wasserstein-robust 0--1 error as a fractional knapsack over margins. All three cover transport only. We extend the
margin formulation to balls that also reweight, with certificates as well as attacks.

\paragraph{Sensitivity of distributionally robust optimisation (DRO).} Wasserstein DRO has tractable
duals~\cite{mohajerin2018data,blanchet2019quantifying,gao2023distributionally} and a training
counterpart~\cite{sinha2018certifying}. First-order sensitivities are known for
$\varphi$-divergence balls~\cite{lam2016robust,namkoong2017variance,duchi2021statistics} and for Wasserstein
balls~\cite{bartl2021sensitivity}; Sauldubois~\cite{sauldubois2026higher} gives second-order expansions for
the latter. Garc\'ia Trillos \etal~\cite{garciatrillos2025wasserstein} contrast Fisher--Rao and Wasserstein
sensitivities of estimators. Our first-order constant combines the two for the worst-case loss of a classifier. These expansions describe a
smooth loss; robust accuracy follows a different small-budget law (\cref{prop:regimes}).

\paragraph{Unbalanced optimal transport.} The HK distance~\cite{kondratyev2016new,chizat2018unbalanced,liero2018optimal}
extends optimal transport~\cite{villani2009optimal,peyre2019computational} to measures of unequal mass. HK and
OT-regularised divergences such as KL-OT, the basis of the ARMOR training framework~\cite{birrell2023adversarially},
have been used as training objectives, with finite-sample guarantees for DRO over such
sets~\cite{birrell2026statistical}. These works train on a surrogate loss over the ball but do not measure or certify the
resulting robust accuracy; \mreval\ does both.

%% file: sec/3_sets.tex
\section{Move-and-reweight balls}
\label{sec:sets}

Let $P$ be the data distribution on $\mathcal X\times\mathcal Y$, with images $\mathcal X\subseteq\mathbb R^d$ and labels
$\mathcal Y$, and let $\|\cdot\|$ be the norm of the threat model. Shifts act on images only: every cost below is
$+\infty$ between different labels.

\paragraph{Hellinger--Kantorovich.} The HK distance with length scale $s>0$ is
\begin{align}
\HK_s^2(\mu,\nu)={}&\inf_{(\gamma_0,\gamma_1)}\int\Big[\rho_0+\rho_1\notag\\
&\quad-2\sqrt{\rho_0\rho_1}\cos_{\pi/2}\!\Big(\frac{\|x-x'\|}s\Big)\Big]d\gamma,
\label{eq:hk}
\end{align}
over semi-couplings $(\gamma_0,\gamma_1)$: the first marginal of $\gamma_0$ is $\mu$ and the second marginal of $\gamma_1$
is $\nu$. Here $\gamma$ dominates both, $\rho_i=d\gamma_i/d\gamma$, and $\cos_{\pi/2}(\theta)=\cos(\min(\theta,\pi/2))$.
Changing a mass $a$ in place into $b$ costs $(\sqrt a-\sqrt b)^2$, the squared Hellinger distance. Moving a unit mass by
$D$ costs $2-2\cos(D/s)\approx D^2/s^2$. Beyond $D=\pi s/2$ it is cheaper to destroy mass and create it elsewhere. The
HK ball is $\{Q:\HK_s(P,Q)\le\delta\}$.

\paragraph{KL-OT.} The KL-OT ball first reweights $P$ and then transports the result~\cite{birrell2023adversarially}:
\begin{equation}
\U_r=\big\{Q:\ \exists\,\eta\ll P,\ \KL(\eta\|P)+\alpha\,T_2(\eta,Q)\le r\big\},
\label{eq:klot}
\end{equation}
with $T_2(\eta,Q)=\inf_{\pi\in\Pi(\eta,Q)}\int\|x-x'\|^2d\pi$ the squared-distance transport cost. Since $\eta\ll P$,
KL-OT cannot create mass where $P$ has none; HK can.

\paragraph{Matching the budgets.} For a reweighting with growth rate $w$ ($\E w=0$) and a displacement field $u$, both
costs equal $\E[w^2/4+\|u\|^2/s^2]$ to second order once $\alpha=2/s^2$ and $r=2\delta^2$. This is the
Wasserstein--Fisher--Rao (WFR) metric, and we use this matching throughout. The scale $s$ is the exchange rate between
moving and reweighting: a transport of size $\rho$ corresponds to $\delta=\rho/s$. As $s\to0$ both balls only
reweight; as $s\to\infty$ with $\rho=\delta s$ fixed, both become the $W_2$ ball of radius $\rho$, which only moves.
Pointwise robustness is the $W_\infty$ ball.

%% file: sec/4_accuracy.tex
\section{Robust accuracy reduces to margins}
\label{sec:acc}

We treat the 0--1 loss directly, without a surrogate. Let $S$ be the set of correctly classified pairs $(x,y)$ and
$A=P(S)$ the clean accuracy. The \emph{margin} $d(x,y)=\inf\{\|z-x\|:(z,y)\notin S\}$ is the label-preserving distance to
the error region, and $d=0$ off $S$. The robust error of a ball $\U$ is $\Err=\sup_{Q\in\U}Q(S^c)$, and the robust
accuracy is $\RA=1-\Err$. For HK let
\begin{equation}
H(t):=\E_P\max\Big(\frac1t,\ \frac{\cos^2_{\pi/2}(d/s)}{t-1}\Big),\qquad t>1.
\label{eq:H}
\end{equation}

\begin{theorem}[Exact reduction to margins]\label{thm:margin}
For every $P$, $r>0$ and $0<\delta\le\sqrt2$: (i)~for KL-OT,
\begin{equation}
\Err_{\rm KO}(r)=\inf_{\lambda>0}\ \lambda r+\lambda\log\E_P\exp\!\Big(\frac{(1-\lambda\alpha d^2)_+}{\lambda}\Big);\label{eq:ko-dual}
\end{equation}
(ii)~for HK,
\begin{equation}
\Err_{\HK}(\delta)=\inf_{t>1}\ t-\frac{(1-\delta^2/2)^2}{H(t)}.\label{eq:hk-dual}
\end{equation}
If the infimum in \eqref{eq:ko-dual} is attained at $\lambda^*$ and nearest error points exist, the value is attained:
reweight each sample by $w\propto\exp((1-\lambda^*\alpha d^2)_+/\lambda^*)$, move it to its nearest error point if
$\lambda^*\alpha d^2<1$, and move a fraction of the samples with $\lambda^*\alpha d^2=1$ so that the budget is spent
exactly.
\end{theorem}

\noindent\emph{Proof idea.} For the 0--1 loss, the inner problem of the dual, $\sup_z\mathds 1[(z,y)\notin S]-\lambda\alpha\|z-x\|^2$,
has two candidates: stay at $x$, or move to the nearest error point. Its value is $(1-\lambda\alpha d^2)_+$, and weak
duality gives ``$\le$''. For ``$\ge$'', a Gibbs variational identity shows that the distribution above spends exactly
$r$ and attains the dual. For HK, strong duality follows from two scalar multipliers, one for the budget and one for the
total mass, and holds for every bounded loss. Full proofs are in \cref{app:proofs-acc}.

The adversary thus flips the cheapest images first, as in the $W_2$ knapsack of~\cite{ho2023adversarial}, and also
shifts weight towards them. Unlike the conversion of Bai \etal~\cite[Thm.~5.1]{bai2023wasserstein},
\cref{thm:margin} needs no surrogate loss and no separation between the classes.

\begin{corollary}[Sandwich]\label{cor:sandwich}
Both duals are non-increasing in each margin. Hence if $d^{\rm low}\le d\le d^{\rm up}$ samplewise, then
$\Err(d^{\rm up})\le\Err\le\Err(d^{\rm low})$, where $\Err(d')$ is the right-hand side of \eqref{eq:ko-dual} or
\eqref{eq:hk-dual} with margins $d'$.
\end{corollary}

Any minimum-norm attack gives $d^{\rm up}$, and the left bound is attained by an explicit distribution. Any per-sample
certificate gives $d^{\rm low}$, for example Lipschitz bounds~\cite{prach2024lipschitz} or randomized
smoothing~\cite{cohen2019certified}. \Cref{app:population} extends the certificate from the test set to the population.

\paragraph{Small budgets.} The robust error does not expand in $\sqrt r$ in general. It depends on the margin
mass near zero.

\begin{proposition}[Small-budget laws]\label{prop:regimes}
(a)~If $d\ge d_0>0$ on $S$, then for $r\le r_0=\frac12A(1-A)\alpha^2d_0^4\,(1+O(\alpha d_0^2))$ (exact $r_0$ in
\cref{app:regimes}) the robust error is
$\max\{q:\mathrm{kl}(q\|1-A)\le r\}=(1-A)+\sqrt{2rA(1-A)}+O(r)$, with $\mathrm{kl}$ the binary KL divergence: only
reweighting acts.
(b)~Let $P(S\cap\{d\le t\})=c\,t^\beta(1+o(1))$ as $t\downarrow0$, with $c,\beta>0$. If $\beta<2$, then
\begin{equation}
\Err_{\rm KO}(r)-(1-A)=c^{\frac2{\beta+2}}\Big(\frac{(\beta+2)\,r}{\beta\,\alpha}\Big)^{\frac\beta{\beta+2}}(1+o(1)),
\label{eq:power-law}
\end{equation}
and the same holds for HK with $\delta^2s^2$ in place of $r/\alpha$: transport dominates. If $\beta>2$ and $A<1$, both
excesses are $\sqrt{2rA(1-A)}\,(1+o(1))$, the reweighting value of (a).
\end{proposition}

The threshold $\beta=2$ has a simple source. Reweighting adds at most $\sqrt{r/2}$ to the $W_2$ robust error at radius
$\delta s$ (\cref{lem:transport-gap}, via Pinsker's inequality). Flipping the images below a cutoff $t$ gains
$ct^\beta$ at a cost of order $t^{\beta+2}$, which beats $\sqrt r$ exactly when $\beta<2$. Under the matching of
\cref{sec:sets}, (b) gives HK and KL-OT the same leading term, mass creation included. This is a small-budget
statement: with all mass at one correct image at margin $10s$ and $\delta=1/2$, KL-OT moves 0.25\% of it across the
boundary, while HK creates at least 23.4\% of error mass (\cref{app:regimes}).

\begin{figure*}[t]
\centering
\includegraphics[width=0.96\textwidth]{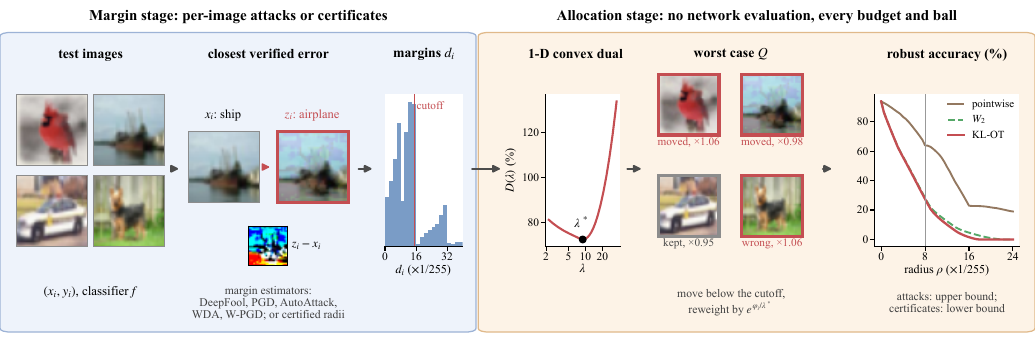}
\caption{\textbf{\mreval\ on \texttt{Xu2023Exploring}} ($\ell_\infty$, CIFAR-10 test set, KL-OT with $\delta=1/8$; models
carry their RobustBench names: first author, year and first word of the title, \cref{tab:app-models}).
\emph{Margin stage:} per-image margin estimators find, for each test image $x_i$, the closest point $z_i$ that the network
misclassifies (here a ship that becomes an airplane); its distance $d_i$ bounds the margin from above, and a
certified radius would bound it from below. \emph{Allocation stage:} the one-dimensional convex dual of
\cref{thm:margin} is minimised over a single scalar $\lambda$ for each budget and ball, without evaluating the
network. At the minimiser $\lambda^*$ the worst case $Q$ moves every image whose margin is below the cutoff
$1/\sqrt{\lambda^*\alpha}$ to its $z_i$ and reweights all images (weights relative to $1/n$; red frames: moved or
already misclassified; $\varphi_i=(1-\lambda^*\alpha d_i^2)_+$). Right: robust accuracy at every radius from the
same margins; vertical line: $\rho_0=8/255$.}
\label{fig:pipeline}
\end{figure*}

\subsection{\mreval}
\label{sec:alg}\label{sec:mreval}

\mreval\ (\cref{fig:pipeline}, \cref{alg:mr-eval}) follows the split of \cref{thm:margin}. Finding each margin needs
the network; spending the budget does not.

\paragraph{Margin stage.} A \emph{margin estimator} is any per-sample procedure that bounds a margin. An attack
bounds it from above by proposing error points; a certificate~\cite{wong2018provable,tsuzuku2018lipschitz,cohen2019certified} bounds it from below. Our attacks are
iterative
DeepFool~\cite{moosavi2016deepfool}, PGD~\cite{madry2018towards} or AutoAttack~\cite{croce2020reliable} followed by
bisection to the boundary, the candidate search of WDA~\cite{le2025wasserstein}, and W-PGD~\cite{bai2023wasserstein}. The network checks every candidate, and the
closest one it misclassifies sets $d_i$. A candidate counts as misclassified only if a wrong logit leads the true one by a
tolerance $\gamma=10^{-3}$, and every candidate is first pushed along its segment until it clears $2\gamma$. All candidates, WDA's and
W-PGD's included, are scored by this criterion.

\paragraph{Allocation stage.} For each budget, \mreval\ minimises \eqref{eq:ko-dual} or \eqref{eq:hk-dual} over one
scalar and reads off the worst case of \cref{thm:margin}. For $W_2$ this is the fractional knapsack
of~\cite{ho2023adversarial}.

\begin{algorithm}[t]
\caption{\mreval\ in its KL-OT form (HK: \cref{app:proofs-alg}; $d_i=\infty$ if $\mathcal C_i=\emptyset$)}
\label{alg:mr-eval}
\footnotesize
\begin{algorithmic}[1]
\Require classifier $f$; test set $\{(x_i,y_i)\}_{i=1}^n$; $\alpha>0$; budgets $r_1,\dots,r_J$; margin estimators
  $\mathcal E_1,\dots,\mathcal E_K$; logit-gap tolerance $\gamma$
\Ensure robust accuracies $\RA_j$ and worst-case distributions $Q_j$
\Statex \emph{Margin stage: the only stage that evaluates $f$}
\For{$i=1,\dots,n$}
  \If{$\arg\max_cf_c(x_i)\neq y_i$} $d_i\gets0$, $z_i\gets x_i$
  \Else
    \State $\mathcal C_i\gets\{z\in\cup_k\mathcal E_k(x_i):\max_{c\neq y_i}f_c(z)-f_{y_i}(z)>\gamma\}$
    \State $z_i\gets\arg\min_{z\in\mathcal C_i}\|z-x_i\|$, $d_i\gets\|z_i-x_i\|$ \label{line:closest}
  \EndIf
\EndFor
\Statex \emph{Allocation stage: no evaluation of $f$}
\For{$j=1,\dots,J$}
  \State $D_j(\lambda)\gets\lambda r_j+\lambda\log\frac1n\sum_ie^{(1-\lambda\alpha d_i^2)_+/\lambda}$ \label{line:dual}
  \State $\lambda_j\gets\arg\min_{\lambda>0}D_j(\lambda)$ \Comment{convex: golden-section search}
  \State $\RA_j\gets1-D_j(\lambda_j)$
  \State $w_i\propto e^{(1-\lambda_j\alpha d_i^2)_+/\lambda_j}$, $\theta_i\gets\mathds 1[\lambda_j\alpha d_i^2<1]$
  \State split the tied $i$ ($\lambda_j\alpha d_i^2=1$) so that the cost equals $r_j$ \label{line:ties}
  \State $Q_j\gets\sum_iw_i\big[(1-\theta_i)\delta_{(x_i,y_i)}+\theta_i\delta_{(z_i,y_i)}\big]$
\EndFor
\end{algorithmic}
\end{algorithm}

\begin{proposition}[Guarantees of \mreval]\label{prop:mr-eval}
For KL-OT and HK, at every budget: (i)~true margins give the exact robust accuracy; (ii)~the output is non-decreasing in
each margin, so adding a margin estimator never weakens the attack; (iii)~if every candidate is misclassified, the returned
distribution lies in the ball and attains the reported error; (iv)~if $d\le d^*$ samplewise, the output is a lower bound
on robust accuracy at every value of the scalar; (v)~beyond the margin estimators, all budgets of both balls cost
$O(nJ\log(1/\epsilon))$ arithmetic for $J$ budgets and accuracy $\epsilon$.
\end{proposition}

\Cref{app:proofs-alg} proves \cref{prop:mr-eval}, and \cref{app:regimes} proves \cref{prop:regimes}.

%% file: sec/5_loss.tex
\section{Loss-level sensitivity}
\label{sec:loss}

Training objectives and many analyses use a surrogate loss $\ell$, such as CE, instead of the 0--1 loss. We ask
what the worst-case loss $V(\delta)=\sup_Q\E_Q\ell$ over each ball measures, and where the two balls differ. Write
$m=\E_P\ell$, $\mathrm{Var}=\mathrm{Var}_P\ell$ and $G=\E_P|\nabla_x\ell|^2$. Assumption~(A1) asks that, $P$-almost surely,
$0\le\ell\le L_0$, $|\nabla_x\ell|\le L_1$ at the data point, $\ell(\cdot,y)$ is $C^2$ with
$\|\nabla_x^2\ell\|\le L_2$ within a distance $\bar\rho>0$ of it, and $\ell$ grows at most quadratically beyond.
Assumption~(A2) asks that $L:=\sup\ell<\infty$; CE on $[0,1]^d$ with continuous logits satisfies it.

\begin{theorem}[First-order universality]\label{thm:universal}
Let $K:=\sqrt{4\,\mathrm{Var}+s^2G}>0$. There are $C,\delta_0>0$ such that for $\delta\le\delta_0$:
(i)~under (A1) and (A2), $|V_{\HK}(\delta)-m-\delta K|\le C\delta^2$;
(ii)~under (A1) alone,
\begin{equation}
|V_{\rm KO}(2\delta^2)-m-\delta K|\le C\delta^2;
\label{eq:first-order}
\end{equation}
(iii)~in both balls, moving each sample by $\delta s^2\nabla_x\ell/K$ and reweighting it by $1+4\delta(\ell-m)/K$, with
$\delta$ reduced by $O(\delta^2)$ to meet the budget, attains $m+\delta K-O(\delta^2)$.
\end{theorem}

$K$ is the dual norm of the loss gradient in the WFR metric: reweighting contributes the variance of the loss and
transport its squared gradient, and the two add in quadrature. As $s\to0$, $K\to2\sqrt{\mathrm{Var}}$, the sensitivity
of a $\varphi$-divergence ball~\cite{lam2016robust,duchi2021statistics}; as $s\to\infty$ with $\rho=\delta s$ fixed,
$\delta K\to\rho\sqrt G$, that of a $W_2$ ball~\cite{bartl2021sensitivity,bai2023wasserstein}. The two terms are
equal at the balanced scale $s_{\rm bal}:=2\sqrt{\mathrm{Var}/G}$. For KL-OT the first order
needs no smoothness: for any Lipschitz, directionally differentiable loss on the pixel box, ReLU networks included,
\eqref{eq:first-order} holds with $|\nabla_x\ell|$ replaced by the steepest feasible one-sided slope and an $o(\delta)$
remainder (\cref{thm:unified}).

\begin{theorem}[Second order]\leavevmode\label{thm:second}
Assume (A1), that $\nabla^2_x\ell(\cdot,y)$ is $L_3$-Lipschitz within $\bar\rho$ of the data, and (A2) for HK. Let
$\kappa_3=\E(\ell-m)^3$, $C_{\ell g}=\mathrm{Cov}(\ell,|\nabla_x\ell|^2)$ and
$\Omega=\E[\nabla_x\ell^\top\nabla^2_x\ell\,\nabla_x\ell]$. Then $V(\delta)=m+\delta K+\delta^2\Gamma+O(\delta^3)$, with
\begin{align}
\Gamma_{\HK}&=\big(4\kappa_3+3s^2C_{\ell g}+\tfrac{s^4}2\Omega\big)/K^2,\notag\\
\Gamma_{\rm KO}&=\big(\tfrac83\kappa_3+2s^2C_{\ell g}+\tfrac{s^4}2\Omega\big)/K^2.
\label{eq:gamma}
\end{align}
\end{theorem}

The curvature $\Omega$ enters both balls alike; the skewness $\kappa_3$ and the covariance $C_{\ell g}$ separate them. Since
$\Gamma_{\HK}-\Gamma_{\rm KO}=(\tfrac43\kappa_3+s^2C_{\ell g})/K^2$, HK is the more pessimistic ball when the loss is
right-skewed and high-loss points have large gradients.

\begin{proposition}[Mass creation]\label{prop:teleport}
(i)~For $\delta\in(0,\sqrt2]$, $V_{\HK}(\delta)\ge m+(\delta^2-\delta^4/4)(\sup\ell-m)$. Hence $V_{\HK}=+\infty$ for every
$\delta>0$ if $\ell$ is unbounded, and $V_{\HK}(\delta)>m+\delta K$ once $\delta(1-\delta^2/4)>2\delta_c$, with
$\delta_c:=K/(2(\sup\ell-m))$. (ii)~Under (A1) alone, $V_{\rm KO}$ is finite.
\end{proposition}

\Cref{app:proofs-loss} proves \cref{thm:universal,thm:second,prop:teleport}.

\paragraph{Loss and accuracy disagree.} The constant $K$ ranks models by $(\mathrm{Var}\,\ell,\E|\nabla_x\ell|^2)$.
Robust accuracy depends on $A$ and on the margin mass near zero (\cref{prop:regimes}), and even its exponent in $r$
changes, from $1/2$ to $\beta/(\beta+2)$. No single smooth expansion covers both levels, which explains the misranking
of~\cite{le2025wasserstein} and the rankings of \cref{sec:exp-rank}.

%% file: sec/6_experiments.tex
\section{Experiments}
\label{sec:exp}

\input{tables/tab_main}

\paragraph{Models and data.} We evaluate 14 RobustBench networks~\cite{croce2021robustbench} on the full CIFAR-10
test set~\cite{krizhevsky2009learning}: six $\ell_\infty$ and seven $\ell_2$ adversarially trained networks, and the
undefended \texttt{Standard} network, which appears in both groups. They range from ResNet-18 to wide residual networks
with depth 28 and width 10 (WRN-28-10)~\cite{zagoruyko2016wide}; \cref{tab:app-models} lists names, architectures and
venues. The radius $\rho_0$ is the RobustBench one, $8/255$ for $\ell_\infty$ and $0.5$ for $\ell_2$,
and the ground norm is that of the threat model.

\paragraph{Budgets.} We set $s=8\rho_0$, so that $\delta=1/8$ at $\rho_0$, with $\alpha=2/s^2$ and $r=2\delta^2$. This KL
budget lets one class of ten grow from 10\% to 18.3\% of the data. \Cref{app:grid} reports the full grid of radii and,
at fixed $\rho_0$ ($s=\rho_0/\delta$), of $\delta$.

\paragraph{Attacks.} The baselines are the official code of WDA~\cite{le2025wasserstein} and
W-PGD~\cite{bai2023wasserstein} with their released settings, and AutoAttack as reported by RobustBench.
\mreval\ keeps, for each image, the closest candidate of five margin estimators: iterative DeepFool (50 iterations, overshoot
0.02, the three most likely wrong classes); PGD on the logit gap (10 steps) at the radii $\rho_0/8,\rho_0/4,\dots,4\rho_0$;
AutoAttack (standard version) at $\rho_0$ and $2\rho_0$; the WDA search at $\rho_0/2,\rho_0,2\rho_0,4\rho_0$; and W-PGD at
$\rho_0$ and $4\rho_0$. Every candidate is bisected towards its image and scored by the common criterion.

\paragraph{Settings chosen from data.} Three settings were chosen on the test images. The tolerance $\gamma=10^{-3}$
comes from a sweep on two models (\cref{app:gap}): for $\gamma\in[10^{-4},10^{-2}]$, the $W_2$ robust accuracy of the
DeepFool, PGD, WDA and W-PGD candidates moves by at most 0.4 points. The second AutoAttack radius, $2\rho_0$, was set near the
KL-OT cutoffs on the test images (1.9--2.4$\rho_0$). The balanced scale $s_{\rm bal}$ of \cref{sec:exp-loss} is
computed on the 500 test images used there. The power law of \cref{sec:exp-worst} is fitted on test images 1--5,000
and tested on 5,001--10,000. All other settings are the rules and defaults above. Intervals are 95\% paired
bootstrap intervals over test images (1000 resamples); differences are computed before rounding. All runs use
L40 GPUs.

\subsection{Distributional robust accuracy at scale}
\label{sec:exp-scale}

\Cref{tab:main} gives the main numbers, and \cref{fig:teaser} (right) shows them across radii for
\texttt{Wong2020Fast}: both distributional bounds stay far below pointwise robust accuracy.

\paragraph{\mreval\ gives the lowest $W_2$ bound among the attacks tested.} Its $W_2$ bound is below the official WDA
number on all 13 defended models, by 0.94--12.47 points (\texttt{Xu2023Exploring}: 28.28 against 40.75). The official W-PGD number stays 17.20--29.51 points above
\mreval. Adding the points of W-PGD's own run at $4\rho_0$, moved back to the boundary, lowers its $W_2$ robust
accuracy by 10.83--17.02 points (W-PGD$^\dagger$), so its search at $\rho_0$ misses closer error points. On the two
undefended models all three reach 0.00.

\begin{figure*}[t]
\centering
\includegraphics[width=0.70\textwidth]{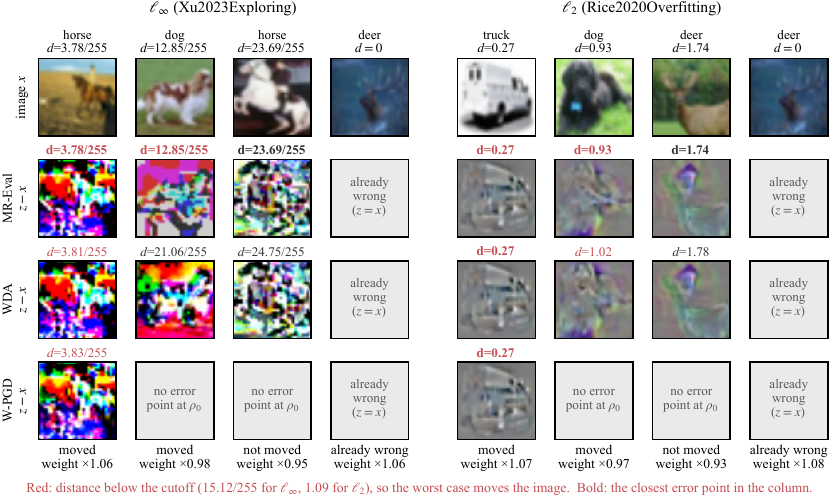}
\caption{\textbf{What the KL-OT worst case at $\rho_0$ ($\delta=1/8$) does to individual test images, and the error points
each attack finds.} For an
$\ell_\infty$ and an $\ell_2$ model, four images: a small margin, a margin just below the cutoff
$1/\sqrt{\lambda^*\alpha}$ (15.12/255 and 1.09), a margin beyond it, and a misclassified image. Top row: the image with
its label and margin $d$. Next rows: $z-x$ for the closest error point $z$ found by \mreval, by WDA's run at $\rho_0$
and by W-PGD's run at $\rho_0$, with its distance (bold: the smallest); one colour scale per column. A misclassified image is its own error point ($z=x$). Bottom: whether the worst case of \cref{thm:margin} moves the image, and its weight relative to $1/n$.
Selection: per slot, of the five images whose margin is closest to 0.25, 0.85 or 1.6 times the cutoff (among margins
from DeepFool, PGD or AutoAttack, which can be re-run on one image; the first three misclassified images for the last
slot), the one whose re-run distance is closest to its margin.}
\label{fig:qualitative}
\end{figure*}

\paragraph{The gain comes from the support, not the allocation.} Both baselines allocate exactly: on the candidates of
their own runs at $\rho_0$, our allocation reproduces the W-PGD number and is within 0.14 points of the WDA number
(\cref{tab:app-stats}; WDA's linear program solves the same problem, \cref{app:wda}). With the allocation fixed, the
union of candidates lowers $W_2$ robust accuracy on all 13 defended models, by 0.90--11.94 points against the WDA
candidates (searched at four radii) and 3.19--13.27 against the W-PGD candidates. For KL-OT, the union is
0.93--11.24, 3.15--12.65, 1.32--11.35 and 0.39--1.94 points below the candidates of WDA, W-PGD, DeepFool with PGD, and
AutoAttack. All these differences are significant (\cref{tab:app-stats}). On the images that the worst case moves,
W-PGD's run at $\rho_0$ finds no error point for 32.6--45.5\% of them, and WDA's points are 1.00--1.12 times farther at
the median. Near the cutoff, this decides whether an image counts as an error. In \cref{fig:qualitative}, \mreval\
puts the $\ell_\infty$ dog at 12.85/255, below the cutoff of 15.12/255, so the worst case moves it; WDA (21.06/255)
and W-PGD (no point found) count it as correct.

\paragraph{Reweighting adds harm on top of transport.} At the matched budget, the KL-OT bound is 0.73--1.49 points below
the $W_2$ bound on all 13 defended models, and every difference is significant. Reweighting alone costs 6.22--9.94 points of
clean accuracy (73.40--88.94\% robust accuracy). The harm grows quickly with $\delta$: averaged over
the defended models it is 0.9 / 1.4 points ($\ell_\infty$ / $\ell_2$) at $\delta=1/8$, 3.6 / 5.1 at $\delta=1/4$ and
12.8 / 17.1 at $\delta=1/2$. HK and KL-OT differ by at most 0.41 points on every model, as \cref{prop:regimes}(b)
predicts for $\beta<2$ (\cref{sec:exp-worst}).

\paragraph{The margins agree with AutoAttack pointwise.} At $\rho_0$, the share of test images whose margin exceeds
$\rho_0$ is within $-0.01$ to $+0.14$ points of the AutoAttack accuracy reported by RobustBench on every defended
model.

\subsection{What the worst case does}
\label{sec:exp-worst}

\Cref{fig:qualitative} shows the worst case on individual images. The adversary moves every image whose margin is
below the cutoff, 15.12/255 for \texttt{Xu2023Exploring} and 1.09 for \texttt{Rice2020Overfitting}, to its closest
error point, and leaves the others in place. At $\delta=1/8$ the weights stay between 0.93 and 1.08 times $1/n$: the
reweighting tilts mass mildly towards cheap and already misclassified images, and most of the error comes from
transport.

\begin{figure*}[t]
\centering
\includegraphics[width=0.66\textwidth]{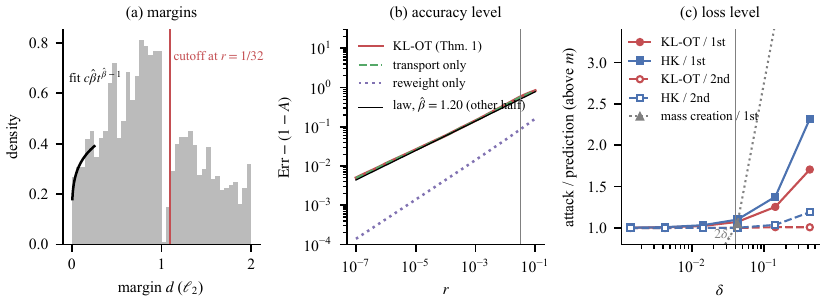}
\caption{\textbf{Margins, accuracy and loss for \texttt{Rice2020Overfitting}} ($\ell_2$; $s=4$ in (a, b),
$s=s_{\rm bal}$ in (c)). (a)~\mreval\ margins of test
images 5,001--10,000, the density $c\hat\beta t^{\hat\beta-1}$ fitted on images 1--5,000 for $d\le0.25$, and the cutoff
$1/\sqrt{\lambda^*\alpha}$ at $r=1/32$. (b)~Drop in KL-OT robust accuracy implied by the margins of images
5,001--10,000 (\cref{thm:margin}), against transport alone, reweighting alone, and the power law \eqref{eq:power-law}
with the fitted $(c,\hat\beta)$; vertical line: $r=1/32$. (c)~Loss level (\cref{sec:loss}) on 500 test images at
$s=s_{\rm bal}=2\sqrt{\mathrm{Var}/G}=1.00$ (computed on these images): value of the attack of
\cref{thm:universal}(iii) (\cref{alg:mr-score}) over the first-order (solid) and second-order (dashed) predictions, and
the mass-creation bound of \cref{prop:teleport}; vertical line: $2\delta_c$.}
\label{fig:theory}
\end{figure*}

\paragraph{The small-budget law.} Maximum-likelihood fits of $P(S\cap\{d\le t\})=ct^\beta$ on $d\le\rho_0/2$ give
$\hat\beta=1.06$--$1.26$ on all 13 defended models, so \cref{prop:regimes}(b) predicts transport to dominate.
\Cref{fig:theory}(a,b) checks the law on held-out images. Fitted on images 1--5,000 ($\hat\beta=1.20$), it stays within
14\% of the exact drop on images 5,001--10,000 for every $r$ from $10^{-7}$ to $1/32$. A linear density ($\beta=1$) is
within 7\% for $r\le10^{-5}$ and 38\% off at $r=1/32$.

\subsection{Model rankings}
\label{sec:exp-rank}

\input{tables/tab_rank}

The ranking by KL-OT robust accuracy matches the $W_2$ ranking for every $\delta\le1/8$, with $\tau\ge0.93$ up to
$\delta=1/2$ (\cref{tab:app-s}). Against the KL-OT ranking, the official WDA numbers misorder the $\ell_\infty$ models
($\tau=0.81$, \cref{tab:rank}), and the CE score of \cref{thm:universal} ranks models poorly ($\tau=0.52$ and $0.79$),
as \cref{sec:loss} explains. One-step DeepFool margins overstate the five WRN-28-10 models by 3.4--29.3 points.

\subsection{Certified lower bounds}
\label{sec:exp-cert}

\input{tables/tab_cert}

\Cref{tab:cert} applies \cref{cor:sandwich} to three 1-Lipschitz networks. HK and KL-OT certificates differ by at most
0.02 points. At $\rho=0.125$ the certified KL-OT robust accuracy is 8.95--12.59 points below the attack. At $\rho_0=0.5$
the certificates are at most 0.02\%: the budget $\rho_0^2=0.25$ reaches or nearly reaches the mean squared certified
radius (0.222--0.251), so transport can carry almost every image to its certified radius, while the attacks leave
12.19--20.29\%. \Cref{app:certified} adds randomized smoothing and population
certificates.

\subsection{Loss level}
\label{sec:exp-loss}

\Cref{fig:theory}(c) checks \cref{sec:loss} on \texttt{Rice2020Overfitting}, where attacks give lower bounds on $V$. At
$\delta\approx10^{-3}$ they lie within 0.4\% of $m+\delta K$, and with $\Gamma$ added within 0.3\% up to
$\delta\approx0.04$. From about $2\delta_c\approx0.04$, creating mass at the largest loss found (39.4) beats the
first-order prediction, and at $\delta=0.14$ it exceeds the best transport attack 2.5-fold.

%% file: tables/tab_main.tex
\begin{table*}[t]
\centering
\footnotesize
\setlength{\tabcolsep}{3.2pt}
\caption{\textbf{Upper bounds on robust accuracy (\%; $\downarrow$: lower is a stronger attack)} on the 10k CIFAR-10 test images at the RobustBench radius $\rho_0$, with $\delta=1/8$ for KL-OT. Within each ball, the strongest attack is in \textbf{bold}. ``Official'': the WDA and W-PGD numbers under their own protocols, from their runs at $\rho_0$. $^\dagger$: the candidate points of WDA (searched at $\rho_0/2$, $\rho_0$, $2\rho_0$, $4\rho_0$) or of W-PGD (at $\rho_0$ and $4\rho_0$), scored by the common criterion of \cref{sec:mreval} (a wrong logit leads by $\gamma=10^{-3}$) and allocated exactly by \cref{thm:margin}. \mreval: the closest candidate over all margin estimators, which include those of WDA and W-PGD and AutoAttack. Last column: \mreval\ KL-OT minus \mreval\ $W_2$, in points, computed before rounding; $^*$: the 95\% paired-bootstrap interval over test images excludes 0. AA: AutoAttack accuracy reported by RobustBench. Shaded: \mreval. HK values are in \cref{tab:app-hk}.}
\label{tab:main}
\begin{tabular}{@{}l rr rrrr>{\columncolor{oursbg}}r rr>{\columncolor{oursbg}}r r@{}}
\toprule
 & & & \multicolumn{5}{c}{$W_2$ ball $\downarrow$} & \multicolumn{3}{c}{KL-OT ball $\downarrow$} & KL-OT \\
\cmidrule(lr){4-8}\cmidrule(lr){9-11}
Model & Clean & AA & WDA & WDA$^\dagger$ & W-PGD & W-PGD$^\dagger$ & \mreval{} & WDA$^\dagger$ & W-PGD$^\dagger$ & \mreval{} & $-\,W_2$ \\
 & & & official & & official & & & & & & \\
\midrule
\multicolumn{12}{@{}l}{\emph{$\ell_\infty$ models, $\rho_0=8/255$}} \\
\texttt{Wong2020Fast} & 83.34 & 43.21 & 13.00 & 12.74 & 37.85 & 21.60 & \textbf{8.34} & 11.76 & 20.26 & \textbf{7.61} & $-0.73^*$ \\
\texttt{Sehwag2021Proxy} & 84.59 & 55.54 & 25.18 & 24.97 & 46.63 & 31.46 & \textbf{20.58} & 23.64 & 29.87 & \textbf{19.60} & $-0.98^*$ \\
\texttt{Rebuffi2021Fixing} & 83.53 & 56.66 & 25.96 & 25.79 & 44.26 & 30.61 & \textbf{23.25} & 24.34 & 28.93 & \textbf{21.89} & $-1.36^*$ \\
\texttt{Standard} & 94.78 & 0.00 & \textbf{0.00} & \textbf{0.00} & \textbf{0.00} & \textbf{0.00} & \textbf{0.00} & \textbf{0.00} & \textbf{0.00} & \textbf{0.00} & $0.00$ \\
\texttt{Cui2023Decoupled} & 92.16 & 67.73 & 35.17 & 34.81 & 50.96 & 39.10 & \textbf{30.45} & 33.61 & 37.78 & \textbf{29.60} & $-0.86^*$ \\
\texttt{Wang2023Better} & 92.44 & 67.31 & 34.73 & 34.39 & 52.34 & 39.31 & \textbf{30.27} & 33.19 & 37.98 & \textbf{29.40} & $-0.87^*$ \\
\texttt{Xu2023Exploring} & 93.69 & 63.89 & 40.75 & 40.22 & 52.38 & 41.55 & \textbf{28.28} & 38.68 & 40.04 & \textbf{27.44} & $-0.85^*$ \\
\addlinespace
\multicolumn{12}{@{}l}{\emph{$\ell_2$ models, $\rho_0=0.5$}} \\
\texttt{Rice2020Overfitting} & 88.67 & 67.68 & 34.83 & 34.69 & 56.63 & 39.61 & \textbf{32.58} & 33.41 & 38.14 & \textbf{31.35} & $-1.24^*$ \\
\texttt{Sehwag2021Proxy} & 89.76 & 74.41 & 44.85 & 44.77 & 65.05 & 48.58 & \textbf{42.92} & 43.30 & 46.96 & \textbf{41.43} & $-1.49^*$ \\
\texttt{Rade2021Helper} & 90.57 & 76.15 & 46.35 & 46.31 & 62.77 & 48.60 & \textbf{45.41} & 44.84 & 47.06 & \textbf{43.91} & $-1.49^*$ \\
\texttt{Ding2020MMA} & 88.02 & 66.09 & 35.75 & 35.60 & 53.91 & 38.61 & \textbf{33.39} & 34.12 & 36.98 & \textbf{31.91} & $-1.48^*$ \\
\texttt{Engstrom2019Robustness} & 90.83 & 69.24 & 37.02 & 36.90 & 57.71 & 41.32 & \textbf{34.51} & 35.61 & 39.86 & \textbf{33.26} & $-1.24^*$ \\
\texttt{Standard} & 94.78 & 0.00 & \textbf{0.00} & \textbf{0.00} & \textbf{0.00} & \textbf{0.00} & \textbf{0.00} & \textbf{0.00} & \textbf{0.00} & \textbf{0.00} & $0.00$ \\
\texttt{Wang2023Better} & 95.16 & 83.68 & 54.51 & 54.42 & 69.10 & 56.38 & \textbf{51.90} & 53.18 & 55.10 & \textbf{50.62} & $-1.28^*$ \\
\texttt{Rebuffi2021Fixing} & 91.79 & 78.80 & 49.64 & 49.61 & 67.46 & 51.86 & \textbf{48.49} & 48.17 & 50.38 & \textbf{47.01} & $-1.48^*$ \\
\bottomrule
\end{tabular}
\end{table*}

%% file: tables/tab_rank.tex
\begin{table}[t]
\centering
\footnotesize
\setlength{\tabcolsep}{2.4pt}
\caption{\textbf{Kendall rank correlation $\tau$ between model rankings} on the 7 $\ell_\infty$ and 8 $\ell_2$ models of \cref{tab:main} ($\tau=1$: same order). Columns: the reference ranking, by \mreval\ KL-OT robust accuracy at $\rho_0$ or by AutoAttack. Rows: the ranking compared with it. Pointwise: the share of images whose \mreval\ margin exceeds $\rho_0$. One-step DeepFool: margins from a single linearisation per class, plugged into \cref{thm:margin}. CE score: the first-order worst-case cross-entropy $m+\delta K$ of \cref{thm:universal} at $\delta=1/8$, $s=8\rho_0$. Shaded: rankings from \mreval.}
\label{tab:rank}
\begin{tabular}{@{}l cc cc@{}}
\toprule
 & \multicolumn{2}{c}{vs KL-OT} & \multicolumn{2}{c}{vs AutoAttack} \\
\cmidrule(lr){2-3}\cmidrule(lr){4-5}
Ranking by & $\ell_\infty$ & $\ell_2$ & $\ell_\infty$ & $\ell_2$ \\
\midrule
Clean accuracy & 0.05 & 0.36 & 0.05 & 0.43 \\
AutoAttack & 1.00 & 0.93 & 1.00 & 1.00 \\
\rowcolor{oursbg}Pointwise, \mreval\ margins & 1.00 & 0.93 & 1.00 & 1.00 \\
$W_2$, official WDA & 0.81 & 1.00 & 0.81 & 0.93 \\
\rowcolor{oursbg}$W_2$, \mreval & 1.00 & 1.00 & 1.00 & 0.93 \\
KL-OT, one-step DeepFool & 0.81 & 0.93 & 0.81 & 0.86 \\
CE score $m+\delta K$ & 0.52 & 0.79 & 0.52 & 0.86 \\
\bottomrule
\end{tabular}
\end{table}

%% file: tables/tab_cert.tex
\begin{table}[t]
\centering
\footnotesize
\setlength{\tabcolsep}{3.2pt}
\caption{\textbf{Certified lower bounds against attack upper bounds} on robust accuracy (\%, $\ell_2$, 10k CIFAR-10 test images) for three 1-Lipschitz networks, the medium-size LipConvNet (LipConvNet-M) of~\cite{prach2024lipschitz} built from almost-orthogonal (AOL), convex-potential (CPL) or semidefinite-programming-based (SLL) layers, with $s=4$ and $\delta=\rho/s$. Pointwise to HK: certified by \cref{cor:sandwich} from the Lipschitz radii ($\uparrow$: higher is a stronger certificate). Attack: \mreval\ KL-OT upper bound (shaded; $\downarrow$: lower is a stronger attack). Gap: attack minus KL-OT certificate, in points ($\downarrow$: tighter).}
\label{tab:cert}
\begin{tabular}{@{}lrrrrr>{\columncolor{oursbg}}rr@{}}
\toprule
 & & \multicolumn{4}{c}{Certificate $\uparrow$} & Attack & Gap \\
\cmidrule(lr){3-6}
Layer & $\rho$ & Pointwise & $W_2$ & KL-OT & HK & $\downarrow$ & $\downarrow$ \\
\midrule
AOL & 0.125 & 62.61 & 39.14 & 38.97 & 38.96 & 51.56 & 12.59 \\
 & 0.5 & 28.58 & 0.00 & 0.00 & 0.00 & 16.91 & 16.91 \\
\addlinespace
CPL & 0.125 & 66.48 & 43.46 & 43.30 & 43.28 & 55.43 & 12.13 \\
 & 0.5 & 31.96 & 0.02 & 0.00 & 0.00 & 20.29 & 20.29 \\
\addlinespace
SLL & 0.125 & 64.41 & 41.02 & 40.86 & 40.85 & 49.81 & 8.95 \\
 & 0.5 & 29.52 & 0.00 & 0.00 & 0.00 & 12.19 & 12.19 \\
\bottomrule
\end{tabular}
\end{table}

%% file: sec/7_conclusion.tex
\section{Limitations and conclusion}
\label{sec:conclusion}

\paragraph{Limitations.} \emph{Attacks.} Every attack number is an upper bound, and a stronger margin estimator may
lower it. \emph{Certificates.} The sandwich is only as tight as the per-sample certificates (\cref{sec:exp-cert}).
\emph{Rankings.} At $\delta=1/8$, KL-OT and AutoAttack rank the $\ell_\infty$ models identically and differ by one pair
on $\ell_2$ (\cref{tab:rank}): the balls change the level of robust accuracy more than the order. \emph{Scale $s$.} The
exchange rate between moving and reweighting must be chosen; model rankings are the same for all
$\delta\le1/8$. \emph{Theory.} The second-order expansion needs a Lipschitz Hessian near the data, so for ReLU networks
$\Gamma$ is a heuristic, and the HK results at the loss level need a bounded loss. \emph{Data.} All experiments use
CIFAR-10, although \cref{thm:margin} holds for every data distribution and classifier.

\paragraph{Conclusion.} Under shifts that move and reweight images, robust accuracy is a one-dimensional convex
function of the per-sample margins: one margin computation bounds it from both sides at every budget, and the margin
mass near zero sets its small-budget behaviour. Loss-based scores follow the variance and gradient of the loss instead,
and need not rank models by robust accuracy.

%% file: sec/X_suppl.tex
\section{Models}\label{app:models}

\begin{table}[ht]
\centering
\footnotesize
\caption{\textbf{The 14 RobustBench networks} (CIFAR-10). Name: the RobustBench identifier, used in full here and shortened
by its architecture suffix in the paper; threat model: the RobustBench leaderboard of the entry; architecture and venue:
from RobustBench's model information. \texttt{Standard} is one undefended network that we evaluate under both threat
models.}
\label{tab:app-models}
\begin{tabular}{@{}llll@{}}
\toprule
Name & Threat model & Architecture & Venue \\
\midrule
\texttt{Wong2020Fast} & $\ell_\infty$ & PreActResNet-18 & ICLR 2020 \\
\texttt{Sehwag2021Proxy\_R18} & $\ell_\infty$ & ResNet-18 & ICLR 2022 \\
\texttt{Rebuffi2021Fixing\_R18\_ddpm} & $\ell_\infty$ & PreActResNet-18 & arXiv 2021 \\
\texttt{Cui2023Decoupled\_WRN-28-10} & $\ell_\infty$ & WideResNet-28-10 & NeurIPS 2024 \\
\texttt{Wang2023Better\_WRN-28-10} & $\ell_\infty$ & WideResNet-28-10 & ICML 2023 \\
\texttt{Xu2023Exploring\_WRN-28-10} & $\ell_\infty$ & WideResNet-28-10 & ICLR 2023 \\
\texttt{Rice2020Overfitting} & $\ell_2$ & PreActResNet-18 & ICML 2020 \\
\texttt{Sehwag2021Proxy\_R18} & $\ell_2$ & ResNet-18 & ICLR 2022 \\
\texttt{Rade2021Helper\_R18\_ddpm} & $\ell_2$ & PreActResNet-18 & OpenReview 2021 \\
\texttt{Ding2020MMA} & $\ell_2$ & WideResNet-28-4 & ICLR 2020 \\
\texttt{Engstrom2019Robustness} & $\ell_2$ & ResNet-50 & GitHub 2019 \\
\texttt{Wang2023Better\_WRN-28-10} & $\ell_2$ & WideResNet-28-10 & ICML 2023 \\
\texttt{Rebuffi2021Fixing\_28\_10\_cutmix\_ddpm} & $\ell_2$ & WideResNet-28-10 & arXiv 2021 \\
\texttt{Standard} & $\ell_\infty$, $\ell_2$ & WideResNet-28-10 & undefended \\
\bottomrule
\end{tabular}
\end{table}

\section{Guarantees of \mreval}\label{app:proofs-alg}

\Cref{alg:mr-eval} in the paper states \mreval\ in its KL-OT form. For HK, line~\ref{line:dual} becomes $D_j(t)=t-(1-\delta_j^2/2)^2/H(t)$ with $H$ of \eqref{eq:H}, minimised over $t>1$. On line~\ref{line:ties}, the tied points get the same $\theta^*\in[0,1]$, chosen so that $\KL(w\|\tfrac1n\mathbf 1)+\alpha\sum_iw_i\theta_id_i^2=r_j$ (\cref{app:ko-exact}).

\begin{proof}[Proof of Proposition~\ref{prop:mr-eval}]
\emph{(i) Exactness.} \mreval{} returns $1-\inf D(\cdot;d)$ for the empirical distribution $P$ of the test set.
With $d=d^*$, Theorem~\ref{thm:margin} gives $\inf D(\cdot;d^*)=\Err^*$, so $\RA(d^*)=1-\Err^*=\RA^*$.

\emph{(ii) Monotonicity.} By the proof of Corollary~\ref{cor:sandwich}, $D(\cdot;d)$ is non-increasing in each $d_i$ pointwise, so
$\inf D(\cdot;d)$ is non-increasing and $\RA(d)=1-\inf D(\cdot;d)$ is non-decreasing in each $d_i$. Line~\ref{line:closest} takes
$d_i=\min_kd_i^{(k)}\le d_i^{(k)}$ for every margin estimator $k$, so $\RA(\min_kd^{(k)})\le\RA(d^{(k)})$ for every $k$.

\emph{(iii) Valid attack.} Every $z_i$ is a verified error point at distance $d_i$, so the construction of
\S\ref{app:ko-exact} applies to these points, and $Q_j$ is its $Q_\theta$ with $\theta=\theta^*$. At an interior minimiser,
\begin{align*}
r_j-c_+(\lambda_j)=D'_{j,-}(\lambda_j)\le0\le D'_{j,+}(\lambda_j)=r_j-c_-(\lambda_j) && \by{Step 4 of \S\ref{app:ko-exact}; optimality},
\end{align*}
so $c_-\le r_j\le c_+$, $\theta^*\in[0,1]$ exists, and the cost of $Q_j$ is $(1-\theta^*)c_-+\theta^*c_+=r_j$: $Q_j$ lies in the
ball, and
\begin{align*}
Q_j(S^c)&=D_j(\lambda_j)-\lambda_j(r_j-r_j)=D_j(\lambda_j)=1-\RA_j && \by{Step 5 of \S\ref{app:ko-exact}}.
\end{align*}
For HK, use the exactness paragraph after Theorem~\ref{thm:hk-dual}.

\emph{(iv) Certificate.} For every $\lambda$,
\begin{align*}
\Err^*&\le D(\lambda;d^*) && \by{weak duality, Lemmas~\ref{lem:ko-weak} and~\ref{lem:hk-weak}}\\
&\le D(\lambda;d) && \by{$d\le d^*$; monotonicity in (ii)},
\end{align*}
so $1-D(\lambda;d)\le1-\Err^*=\RA^*$.

\emph{(v) Cost.} For KL-OT, $D_j$ is convex in $\lambda$ (Step 4 of \S\ref{app:ko-exact}), hence unimodal in $\log\lambda$, and
golden-section search shrinks the bracket by a constant factor per evaluation, reaching tolerance $\epsilon$ in
$O(\log(1/\epsilon))$ evaluations of $O(n)$ arithmetic each. For HK, let $L(\lambda,t):=\lambda\delta^2+t+\Psi_\lambda(t)$, with
$\Psi$ as in Step~3 of Theorem~\ref{thm:hk-dual}. It is a supremum over $Q$ of affine functions of $(\lambda,t)$, hence jointly
convex, and for $T:=t+\lambda>L^*$
\begin{align*}
\Psi_\lambda(t)&\ge\lambda^2H(T)-\lambda && \by{Step 4 of Theorem~\ref{thm:hk-dual}}\\
\Psi_\lambda(t)&\le\lambda^2H(T)-\lambda && \by{first claim of Lemma~\ref{lem:hk-weak} with $p=\lambda h_T$, $q=(T-\ell)/\lambda$},
\end{align*}
where the second line uses, for every $Q\in\mathcal M_+$, $\lambda\HK_s^2(P,Q)\ge\lambda+\lambda Q(\mathcal X)-\lambda^2H(T)-\int(T-\ell)\,dQ$.
Hence $L(\lambda,t)=\lambda\delta^2+t-\lambda+\lambda^2H(t+\lambda)$, and
\begin{align*}
D_j(T)&=\min_\lambda\big[T-\lambda(2-\delta^2)+\lambda^2H(T)\big]=\min_\lambda L(\lambda,T-\lambda) && \by{Lemma~\ref{lem:hk-weak}; substitute $t=T-\lambda$}
\end{align*}
is a partial minimum of a jointly convex function of $(\lambda,T)$, hence convex in $T$. Both duals use only the margins.
\end{proof}

\paragraph{Implementation of line~\ref{line:ties}.} On a finite sample the minimiser of the dual often sits at a
critical value $1/(\alpha d_i^2)$, where the one-sided derivatives of $D_j$ jump, but in floating point a numerical
minimiser is rarely equal to it, so testing $\lambda_j\alpha d_i^2=1$ for equality misses the ties. We therefore take
$\lambda_j$ as the smallest $\lambda$ with $c_-(\lambda)\le r_j$ (bisection on $\log\lambda$; $c_-$ is non-increasing by
Step~4 of \S\ref{app:ko-exact}), snap it to the nearest critical value when the two agree to a relative $10^{-9}$, and
split the tied points as on line~\ref{line:ties}. On the final margins of the 18 margin sets we report (the 15 entries of \cref{tab:main} and the three networks of \cref{tab:cert}), at the five radii of the grid, the returned $Q_j$ spends the budget up to a relative error of $2.2\times10^{-16}$, and its error equals the dual value to $2\times10^{-12}$. In 71 of these 90 cases the plan splits a tie. On the one-point example of \S\ref{app:ko-exact} the procedure returns $\theta^*=\frac14$ and the exact error $\frac14$.

\section{Preliminaries}\label{app:prelim}

\paragraph{How the proofs are written.} In every multi-line derivation the right-hand column gives the reason for the
step on that line: a definition, an earlier lemma, one of the scalar inequalities of Lemma~\ref{lem:scalar}, or an
algebraic step. Constants are explicit unless a proof says otherwise.

\paragraph{Notation.} Transport acts on $x$ only: every cost is $+\infty$ between different labels, and we write $\ell(x)$
for $\ell(x,y)$. At a fixed $x$ we write $g=\nabla_x\ell(x)$ and $H=\nabla_x^2\ell(x)$, and $m_k=\E\ell^k$. Assumption (A1) is
used in two ways: Taylor bounds of order two (three in \S\ref{app:second}) on the ball $B(x,\bar\rho)$ around a data
point, and the global growth bound $\ell(x+u)\le\ell(x)+L_1|u|+\frac{L_2}2|u|^2$, which serves only to show that points
farther than $O(1/\lambda)$ (KL-OT) or $O(1/t)$ (HK) from $x$ never matter, so that every Taylor bound is applied inside
$B(x,\bar\rho)$. For
$\mu,\nu\in\mathcal M_+$, with $\cos_{\pi/2}(\theta):=\cos(\min(\theta,\pi/2))$,
\[
\HK_s^2(\mu,\nu)=\inf_{(\gamma_0,\gamma_1)}\int\Big[\rho_0+\rho_1-2\sqrt{\rho_0\rho_1}\,\cos_{\pi/2}(|x-x'|/s)\Big]d\gamma ,
\]
over semi-couplings ($(\pi_x)_\#\gamma_0=\mu$, $(\pi_{x'})_\#\gamma_1=\nu$), with $\gamma$ dominating both and
$\rho_i=d\gamma_i/d\gamma$. The integrand $f(\rho_0,\rho_1)$ is convex and 1-homogeneous, hence sublinear.
$V_{\HK}(\delta)=\sup\{\E_Q\ell:Q\in\mathcal P,\ \HK_s(P,Q)\le\delta\}$ and
$V_{\rm KO}(r)=\sup\{\E_Q\ell:\exists\,\eta\ll P,\ \KL(\eta\|P)+\alpha T_2(\eta,Q)\le r\}$, where $T_2$ is the optimal
transport cost with $|x-x'|^2$. We prove the KL-OT statements for a general $\alpha$, with
$K_{\rm KO}=\sqrt{2\mathrm{Var}+G/\alpha}$ and $B=\mathrm{Var}/2+G/(4\alpha)=K_{\rm KO}^2/4$; at $\alpha=2/s^2$ and
$r=2\delta^2$, $\sqrt r\,K_{\rm KO}=\delta K$.

\subsection{Scalar inequalities}

\begin{lemma}[Scalar inequalities]\label{lem:scalar}
\leavevmode
\begin{enumerate}[label=(\alph*),leftmargin=*,itemsep=1pt]
\item For $|w|\le\frac12$: $(1+w)\log(1+w)\le w+\frac{w^2}2+\frac{|w|^3}3$, and
$\big|(1+w)\log(1+w)-w-\frac{w^2}2+\frac{w^3}6\big|\le\frac{w^4}6$.
\item For $|w|\le\frac12$: $\frac1{1-w}\le e^{w+w^2}$.
\item For $y\in[0,\frac12]$: $\frac1{1-y}\le1+2y$ and $(1-y)^{-3}\le1+14y$.
\item For $y>-1$: $\frac1{1+y}\ge1-y+y^2-y^3$.
\item For $y\in[0,1]$: $e^y\le1+y+y^2$.
\item For $\theta\in[0,\frac\pi2)$: $\cos^2\theta\le e^{-\theta^2}$; for every $\theta$: $\cos\theta\ge1-\frac{\theta^2}2$.
\item For $|w|\le\frac12$: $\sqrt{1+w}\ge1+\frac w2-\frac{w^2}8-0.36\,|w|^3$.
\item (Popoviciu.) A random variable with values in an interval of length $R$ has variance at most $R^2/4$.
\end{enumerate}
\end{lemma}

\begin{proof}
(a)~For $|w|<1$, $(1+w)\log(1+w)=w+\sum_{k\ge2}\frac{(-w)^k}{k(k-1)}$, whose $k=2$ and $k=3$ terms are $\frac{w^2}2$ and
$-\frac{w^3}6$. For $|w|\le\frac12$ the tails are bounded by
\begin{align*}
\Big|\sum_{k\ge3}\frac{(-w)^k}{k(k-1)}\Big|&\le|w|^3\sum_{j\ge0}\frac{2^{-j}}{(j+3)(j+2)}\le0.23\,|w|^3 && \by{$|w|^j\le2^{-j}$; sum the series}\\
\Big|\sum_{k\ge4}\frac{(-w)^k}{k(k-1)}\Big|&\le w^4\sum_{j\ge0}\frac{2^{-j}}{(j+4)(j+3)}\le0.13\,w^4 && \by{same}.
\end{align*}
(b)~For $|w|\le\frac12$,
\begin{align*}
\log\frac1{1-w}&=w+\sum_{k\ge2}\frac{w^k}k && \by{series of $-\log(1-w)$}\\
&\le w+w^2\sum_{j\ge0}\frac{2^{-j}}{j+2}=w+(4\log2-2)\,w^2\le w+w^2 && \by{$|w|^j\le2^{-j}$; $4\log2-2<0.78$}.
\end{align*}
(c)~$\frac1{1-y}\le1+2y$ is equivalent to $y(1-2y)\ge0$. The function $(1-y)^{-3}$ is convex and equals $1$ at $y=0$ and
$8$ at $y=\frac12$, so it lies below the chord $1+14y$.
(d)~$\frac1{1+y}-(1-y+y^2-y^3)=\frac{y^4}{1+y}\ge0$.
(e)~$e^y-1-y=\sum_{k\ge2}\frac{y^k}{k!}\le y^2\sum_{k\ge2}\frac1{k!}=(e-2)\,y^2\le y^2$ for $y\in[0,1]$.
(f)~$-\log\cos\theta=\int_0^\theta\tan v\,dv\ge\int_0^\theta v\,dv=\frac{\theta^2}2$, since $\tan v\ge v$ on
$[0,\frac\pi2)$; double both sides. Also $1-\cos\theta=2\sin^2\frac\theta2\le\frac{\theta^2}2$.
(g)~By Taylor's theorem with Lagrange remainder, $\sqrt{1+w}=1+\frac w2-\frac{w^2}8+\frac1{16}(1+\xi)^{-5/2}w^3$ for some
$\xi$ between $0$ and $w$, and $\frac1{16}(1+\xi)^{-5/2}\le\frac{2^{5/2}}{16}<0.36$ since $1+\xi\ge\frac12$.
(h)~$\mathrm{Var}X\le\E(X-c)^2\le(R/2)^2$ with $c$ the midpoint of the interval.
\end{proof}

\begin{lemma}[Log-moment generating function]\label{lem:mgf}
Let $X$ take values in an interval of length $R\le1$, and $\kappa_3(X)=\E(X-\E X)^3$. Then
\[
\text{(a)}\ \log\E e^X\le\E X+\tfrac12\mathrm{Var}X+\tfrac e6R^3,\qquad
\text{(b)}\ \log\E e^X\le\E X+\tfrac12\mathrm{Var}X+\tfrac16\kappa_3(X)+\tfrac e{24}R^4 .
\]
\end{lemma}

\begin{proof}
Let $Y=X-\E X$, so that $\E Y=0$ and $|Y|\le R\le1$. For $|y|\le R$ there is $\vartheta\in(0,1)$ with
\begin{align*}
e^y&=1+y+\frac{y^2}2+\frac{y^3}6e^{\vartheta y} && \by{Taylor, Lagrange remainder}\\
&\le1+y+\frac{y^2}2+\frac e6R^3 && \by{$|y|\le R\le1$, $e^{\vartheta y}\le e$}.
\end{align*}
Hence
\begin{align*}
\log\E e^X&=\E X+\log\E e^Y && \by{$X=\E X+Y$}\\
&\le\E X+\log\Big(1+\frac12\E Y^2+\frac e6R^3\Big) && \by{bound above; $\E Y=0$}\\
&\le\E X+\frac12\mathrm{Var}X+\frac e6R^3 && \by{$\log(1+z)\le z$}.
\end{align*}
For (b), expand one term further: $e^y\le1+y+\frac{y^2}2+\frac{y^3}6+\frac e{24}R^4$, and $\E Y^3=\kappa_3(X)$.
\end{proof}

\subsection{Weak duality}

\begin{lemma}[HK]\label{lem:hk-weak}
If $p,q>0$ are measurable with $p(x)q(x')\ge\cos^2_{\pi/2}(|x-x'|/s)$ for all $x,x'$, then
$\HK_s^2(\mu,\nu)\ge\mu(\mathcal X)+\nu(\mathcal X)-\int p\,d\mu-\int q\,d\nu$ for all $\mu,\nu\in\mathcal M_+$. Consequently,
for every $0<\delta\le\sqrt2$ and every $t>L:=\sup\ell$, with $h_t(x):=\sup_{x'}\cos^2_{\pi/2}(|x'-x|/s)/(t-\ell(x'))$ and
$H(t)=\E_Ph_t$,
\begin{equation}\label{eq:hk-cert}
V_{\HK}(\delta)\le D(t):=t-\frac{(1-\delta^2/2)^2}{H(t)} .
\end{equation}
\end{lemma}

\begin{proof}
\emph{First claim.} Fix a semi-coupling $(\gamma_0,\gamma_1)$ of $(\mu,\nu)$, a measure $\gamma$ dominating both, and
$\rho_i=d\gamma_i/d\gamma$. Write $c(x,x'):=\cos_{\pi/2}(|x-x'|/s)\in[0,1]$. At every $(x,x')$,
\begin{align*}
2\sqrt{\rho_0\rho_1}\,c(x,x')&\le2\sqrt{\rho_0\rho_1}\sqrt{p(x)q(x')} && \by{$0\le c\le\sqrt{p(x)q(x')}$ by assumption}\\
&=2\sqrt{\rho_0p(x)\cdot\rho_1q(x')} && \by{rearrange}\\
&\le\rho_0p(x)+\rho_1q(x') && \by{AM--GM, $2\sqrt{ab}\le a+b$},
\end{align*}
so the integrand satisfies $f(\rho_0,\rho_1)\ge\rho_0(1-p(x))+\rho_1(1-q(x'))$. Integrating,
\begin{align*}
\int f(\rho_0,\rho_1)\,d\gamma&\ge\int\rho_0\,(1-p(x))\,d\gamma+\int\rho_1\,(1-q(x'))\,d\gamma && \by{pointwise bound}\\
&=\int(1-p(x))\,d\gamma_0+\int(1-q(x'))\,d\gamma_1 && \by{$\rho_i\,d\gamma=d\gamma_i$}\\
&=\int(1-p)\,d\mu+\int(1-q)\,d\nu && \by{marginals of $\gamma_0$ and $\gamma_1$}\\
&=\mu(\mathcal X)+\nu(\mathcal X)-\int p\,d\mu-\int q\,d\nu && \by{linearity}.
\end{align*}
Each integral is well defined in $[-\infty,\infty)$, since $\rho_0(1-p)\le\rho_0$ and $\rho_1(1-q)\le\rho_1$. Take the
infimum over semi-couplings.

\emph{Certificate~\eqref{eq:hk-cert}.} Fix $t>L$ and $\lambda>0$, and set $q:=(t-\ell)/\lambda$ and $p:=\lambda h_t$. Both
are positive: $q\ge(t-L)/\lambda$, and $h_t(x)\ge1/(t-\ell(x))\ge1/t$ (take $x'=x$). Also $h_t\le1/(t-L)$, and $h_t$ is
lower semicontinuous, hence Borel, as a supremum over $x'$ of functions continuous in $x$. They satisfy the assumption:
\begin{align*}
p(x)\,q(x')&=h_t(x)\,(t-\ell(x')) && \by{definitions}\\
&\ge\frac{\cos^2_{\pi/2}(|x'-x|/s)}{t-\ell(x')}\,(t-\ell(x')) && \by{$h_t(x)$ is a supremum over $x'$}\\
&=\cos^2_{\pi/2}(|x-x'|/s) && \by{cancel $t-\ell(x')>0$}.
\end{align*}
Let $Q\in\mathcal P$ with $\HK_s(P,Q)\le\delta$. Then
\begin{align*}
\delta^2&\ge\HK_s^2(P,Q) && \by{$Q$ is in the ball}\\
&\ge1+1-\lambda\E_Ph_t-\frac1\lambda\int(t-\ell)\,dQ && \by{first claim, $P(\mathcal X)=Q(\mathcal X)=1$}\\
&=2-\lambda H(t)-\frac{t-\E_Q\ell}\lambda && \by{definition of $H$; $Q(\mathcal X)=1$}.
\end{align*}
Multiplying by $\lambda>0$ and solving for $\E_Q\ell$,
\begin{align*}
\E_Q\ell&\le t-\lambda(2-\delta^2)+\lambda^2H(t)\qquad\text{for every }\lambda>0 && \by{rearrange}\\
&\le t-\frac{(2-\delta^2)^2}{4H(t)} && \by{minimise the quadratic: $\lambda=\frac{2-\delta^2}{2H(t)}$}\\
&=t-\frac{(1-\delta^2/2)^2}{H(t)}=D(t) && \by{$\tfrac{(2-\delta^2)^2}4=(1-\tfrac{\delta^2}2)^2$; definition of $D$}.
\end{align*}
The minimiser is positive for $\delta<\sqrt2$; for $\delta=\sqrt2$ let $\lambda\downarrow0$. Take the supremum over $Q$.
\end{proof}

\begin{lemma}[KL-OT]\label{lem:ko-weak}
With $\varphi_\lambda(x):=\sup_{x'}\{\ell(x')-\lambda\alpha|x'-x|^2\}$, $V_{\rm KO}(r)\le\lambda r+\lambda\log\E_Pe^{\varphi_\lambda/\lambda}$
for every $\lambda>0$.
\end{lemma}

\begin{proof}
Let $Q$ be feasible, with $\eta\ll P$ such that $\KL(\eta\|P)+\alpha T_2(\eta,Q)\le r$, and let $\pi\in\Pi(\eta,Q)$ be any
coupling. Then
\begin{align*}
\E_Q\ell&=\int\ell(x')\,d\pi(x,x') && \by{second marginal of $\pi$ is $Q$}\\
&=\int\big[\ell(x')-\lambda\alpha|x'-x|^2\big]d\pi+\lambda\alpha\!\int|x-x'|^2d\pi && \by{add and subtract}\\
&\le\int\varphi_\lambda(x)\,d\pi+\lambda\alpha\!\int|x-x'|^2d\pi && \by{$\ell(x')-\lambda\alpha|x'-x|^2\le\varphi_\lambda(x)$}\\
&=\E_\eta\varphi_\lambda+\lambda\alpha\!\int|x-x'|^2d\pi && \by{first marginal of $\pi$ is $\eta$}\\
&\le\lambda\KL(\eta\|P)+\lambda\log\E_Pe^{\varphi_\lambda/\lambda}+\lambda\alpha\!\int|x-x'|^2d\pi && \by{Donsker--Varadhan, below}.
\end{align*}
Taking the infimum over $\pi\in\Pi(\eta,Q)$,
\begin{align*}
\E_Q\ell&\le\lambda\big[\KL(\eta\|P)+\alpha T_2(\eta,Q)\big]+\lambda\log\E_Pe^{\varphi_\lambda/\lambda} && \by{definition of $T_2$}\\
&\le\lambda r+\lambda\log\E_Pe^{\varphi_\lambda/\lambda} && \by{feasibility of $Q$; $\lambda>0$}.
\end{align*}
Take the supremum over feasible $Q$. The Donsker--Varadhan step is $\E_\eta f\le\KL(\eta\|P)+\log\E_Pe^f$ for
$f=\varphi_\lambda/\lambda\ge0$: if $Z:=\E_Pe^f<\infty$, then $0\le\KL(\eta\,\|\,e^fP/Z)=\KL(\eta\|P)-\E_\eta f+\log Z$;
otherwise the bound is trivial. As a supremum over $x'$ of a Borel function of $(x,x')$, $\varphi_\lambda$ is upper
semianalytic and hence universally measurable \citep[Prop.~7.47]{bertsekas1978stochastic}; in all our applications it is
continuous or a function of the margin.
\end{proof}

Only $\E_P$ appears in Lemma~\ref{lem:ko-weak} because $\eta\ll P$: KL-OT cannot create mass.

\section{Proofs for Section~\ref{sec:acc}}\label{app:proofs-acc}

Throughout, $\ell=\mathds 1_{S^c}$, $d$ is the margin and $\E_S[\cdot]:=\E[\,\cdot\,\mathds 1_S]$. When a nearest error
point is needed we use, for $\epsilon>0$, a measurable $z_\epsilon(x,y)$ with $(z_\epsilon,y)\notin S$ and
$|z_\epsilon-x|^2\le d(x,y)^2+\epsilon$ wherever $d<\infty$, which exists by measurable selection \citep[Ch.~18]{aliprantis2006infinite}; for
empirical $P$ it is chosen point by point. As in \cref{app:prelim}, the right-hand column of each derivation
gives the reason for its step.

\subsection{Proof of Theorem~\ref{thm:margin}(i)}\label{app:ko-exact}

\begin{proof}[Proof of Theorem~\ref{thm:margin}(i)]
\emph{Step 1 (the inner problem).} For the 0--1 loss, $\varphi_\lambda(x,y)=\sup_z\{\mathds 1_{S^c}(z,y)-\lambda\alpha|z-x|^2\}$ has two
candidates. If $(x,y)\in S^c$, then $d=0$ and
\begin{align*}
\varphi_\lambda&=1 && \by{$z=x$ gives 1, and $\mathds 1_{S^c}\le1$}.
\end{align*}
If $(x,y)\in S$, split the supremum by whether $(z,y)\in S$:
\begin{align*}
\varphi_\lambda&=\max\Big(\sup_{(z,y)\in S}-\lambda\alpha|z-x|^2,\ \sup_{(z,y)\notin S}1-\lambda\alpha|z-x|^2\Big) && \by{split the supremum}\\
&=\max\big(0,\ 1-\lambda\alpha d^2\big)=(1-\lambda\alpha d^2)_+ && \by{$z=x$; definition of $d$ as an infimum}.
\end{align*}
Both cases give $\varphi_\lambda=(1-\lambda\alpha d^2)_+$, and $\varphi_\lambda/\lambda=(1/\lambda-\alpha d^2)_+$.

\emph{Step 2 (upper bound).} By Lemma~\ref{lem:ko-weak}, for every $\lambda>0$,
\[
\Err_{\rm KO}(r)\le D(\lambda):=\lambda r+\lambda\log Z(\lambda),\qquad Z(\lambda):=\E_Pe^{\varphi_\lambda/\lambda}\ge1 .
\]

\emph{Step 3 (a family of distributions).} Fix $\lambda>0$ and let $w:=e^{\varphi_\lambda/\lambda}/Z(\lambda)$, so $\E_Pw=1$. Let
$M_-:=\{\lambda\alpha d^2<1\}$, $M_+:=\{\lambda\alpha d^2\le1\}$, and let $M$ be measurable with $M_-\subseteq M\subseteq M_+$.
First assume that nearest error points $z^*(x,y)$, with $|z^*-x|=d$ and $(z^*,y)\notin S$, exist. Let $Q_M$ reweight $P$ by $w$
and move the points of $M\cap S$ to $z^*$: $\eta=wP$ and $Q_M=T_\#\eta$ with $T=z^*$ on $M\cap S$ and $T=\mathrm{id}$
elsewhere. Since $d=0$ on $S^c$, $S^c\subseteq M_-\subseteq M$. Its value and cost are
\begin{align*}
Q_M(S^c)&=\E_P\big[w\,\mathds 1_{S^c\cup(S\cap M)}\big]=\E_P[w\,\mathds 1_M] && \by{moved points are errors; $S^c\subseteq M$}\\
c(Q_M)&:=\KL(wP\|P)+\alpha\E_P[w\,d^2\mathds 1_M] && \by{definition}\\
&\ \ge\KL(\eta\|P)+\alpha T_2(\eta,Q_M) && \by{coupling $(\mathrm{id},T)_\#\eta$}.
\end{align*}
On $M$, $\lambda\alpha d^2\le1$, so $\varphi_\lambda=1-\lambda\alpha d^2$; off $M$, $\lambda\alpha d^2\ge1$, so $\varphi_\lambda=0$. Hence
$\varphi_\lambda=(1-\lambda\alpha d^2)\mathds 1_M$, and
\begin{align*}
\KL(wP\|P)&=\E_P[w\log w]=\frac1\lambda\E_P[w\varphi_\lambda]-\log Z(\lambda) && \by{$\log w=\tfrac{\varphi_\lambda}\lambda-\log Z$}\\
&=\frac1\lambda\E_P[w\mathds 1_M]-\alpha\E_P[wd^2\mathds 1_M]-\log Z(\lambda) && \by{$\varphi_\lambda=(1-\lambda\alpha d^2)\mathds 1_M$},\\
c(Q_M)&=\frac1\lambda\E_P[w\mathds 1_M]-\log Z(\lambda) && \by{add $\alpha\E_P[wd^2\mathds 1_M]$}.
\end{align*}
Combining the value with the cost (the Gibbs variational identity),
\begin{equation}\label{eq:lagrange-id}
Q_M(S^c)=\lambda\,c(Q_M)+\lambda\log Z(\lambda)=D(\lambda)-\lambda\big(r-c(Q_M)\big).
\end{equation}

\emph{Step 4 (convexity and one-sided derivatives of $D$).} The map $(\lambda,\phi)\mapsto\lambda\log\E e^{\phi/\lambda}$ is the
perspective of the convex function $\phi\mapsto\log\E e^\phi$, hence jointly convex for $\lambda>0$, and it is
non-decreasing in $\phi$. Since $\lambda\mapsto\varphi_\lambda=\max(0,1-\lambda\alpha d^2)$ is convex pointwise, for $\lambda_\theta=\theta\lambda_1+(1-\theta)\lambda_2$,
\begin{align*}
\lambda_\theta\log\E e^{\varphi_{\lambda_\theta}/\lambda_\theta}&\le\lambda_\theta\log\E e^{(\theta\varphi_{\lambda_1}+(1-\theta)\varphi_{\lambda_2})/\lambda_\theta} && \by{monotone in $\phi$; $\varphi_\lambda$ convex in $\lambda$}\\
&\le\theta\lambda_1\log Z(\lambda_1)+(1-\theta)\lambda_2\log Z(\lambda_2) && \by{joint convexity},
\end{align*}
so $D$ is convex. For one sample, $k(\lambda):=(1/\lambda-\alpha d^2)_+$ has right derivative $-\lambda^{-2}\mathds 1_{M_-}$ and left
derivative $-\lambda^{-2}\mathds 1_{M_+}$ (at a tie $\lambda\alpha d^2=1$, $k$ vanishes to the right of $\lambda$). The difference
quotients of $e^{k}$ are bounded near $\lambda$, so by dominated convergence
\begin{align*}
D'_+(\lambda)&=r+\log Z(\lambda)+\lambda\frac{Z'_+(\lambda)}{Z(\lambda)} && \by{product rule}\\
&=r+\log Z(\lambda)-\frac1\lambda\E_P[w\mathds 1_{M_-}] && \by{$Z'_+=-\lambda^{-2}\E[e^{\varphi_\lambda/\lambda}\mathds 1_{M_-}]$}\\
&=r-c_-(\lambda),\qquad c_-(\lambda):=c(Q_{M_-}) && \by{cost formula of Step 3},
\end{align*}
and in the same way $D'_-(\lambda)=r-c_+(\lambda)$ with $c_+(\lambda):=c(Q_{M_+})$.

\emph{Step 5 (the infimum is attained).} Let $\lambda^*$ minimise $D$. Then
\begin{align*}
D'_-(\lambda^*)\le0\le D'_+(\lambda^*)\iff c_-(\lambda^*)\le r\le c_+(\lambda^*) && \by{optimality; Step 4}.
\end{align*}
For $\theta\in[0,1]$ let $Q_\theta:=(1-\theta)Q_{M_-}+\theta Q_{M_+}$: the same $\eta=wP$, with the tied points moved with
probability $\theta$. Its cost is at most $(1-\theta)c_-+\theta c_+$, which equals $r$ for some $\theta$, and
\begin{align*}
Q_\theta(S^c)&=(1-\theta)\big[D(\lambda^*)-\lambda^*(r-c_-)\big]+\theta\big[D(\lambda^*)-\lambda^*(r-c_+)\big] && \by{eq.~\ref{eq:lagrange-id} for $M_-$ and $M_+$}\\
&=D(\lambda^*)-\lambda^*\big(r-(1-\theta)c_--\theta c_+\big)=D(\lambda^*) && \by{choice of $\theta$}.
\end{align*}
So $\Err_{\rm KO}(r)\ge Q_\theta(S^c)=D(\lambda^*)=\inf D$.

\emph{Step 6 (the infimum is not attained).} Since $D(\lambda)\ge\lambda r\to\infty$ as $\lambda\to\infty$ and $D$ is continuous,
a minimising sequence can only approach $\lambda=0$. Then $D'_+(\lambda)\ge0$ for every $\lambda$: if $D'_+(\lambda_0)<0$, convexity
would give $D(\lambda)\ge D(\lambda_0)+D'_+(\lambda_0)(\lambda-\lambda_0)>D(\lambda_0)$ for all $\lambda<\lambda_0$, and no minimising
sequence could approach $0$. Hence $c_-(\lambda)=r-D'_+(\lambda)\le r$, so $Q_{M_-}$ is feasible for every $\lambda$, and
\begin{align*}
\Err_{\rm KO}(r)\ge Q_{M_-}(S^c)&=D(\lambda)-\lambda D'_+(\lambda) && \by{eq.~\ref{eq:lagrange-id}; Step 4}\\
&\ge D(\lambda)-\lambda D'_+(1)\quad(\lambda\le1) && \by{$D'_+$ is non-decreasing}\\
&\to\inf D\quad(\lambda\downarrow0) && \by{minimising sequence; $D'_+(1)<\infty$}.
\end{align*}

\emph{Step 7 (nearest error points not attained).} A correctly classified point may have $d=0$ without being an
error (if the error region is open), so we use an additive approximation. Let $\tilde d:=|z_\epsilon-x|$ on $S\cap\{d<\infty\}$
and $\tilde d=d$ elsewhere, so that $\tilde d^2\le d^2+\epsilon$, and the construction above with $\tilde d$ in place of $d$
only moves points to the error points $z_\epsilon$. Write $D(\lambda;\tilde d)$ for $D$ computed with margins $\tilde d$.
For every $\lambda$,
\begin{align*}
(1-\lambda\alpha\tilde d^2)_+&\ge(1-\lambda\alpha d^2-\lambda\alpha\epsilon)_+\ge\varphi_\lambda-\lambda\alpha\epsilon && \by{$\tilde d^2\le d^2+\epsilon$; $(a-b)_+\ge a_+-b$, $b\ge0$}\\
\Longrightarrow\quad D(\lambda;\tilde d)&\ge\lambda r+\lambda\log\E e^{\varphi_\lambda/\lambda-\alpha\epsilon}=D(\lambda)-\lambda\alpha\epsilon && \by{$\exp$, $\log$ increasing}.
\end{align*}
Also $D(\lambda;\tilde d)\ge\lambda r$, and $\inf D\le\lim_{\lambda\downarrow0}D(\lambda)\le1$. Hence, for $r>0$,
\begin{align*}
\Err_{\rm KO}(r)&\ge\inf_\lambda D(\lambda;\tilde d) && \by{Steps 5--6 with $\tilde d$}\\
&\ge\min\Big(\inf_{\lambda\le2/r}\big[D(\lambda)-\lambda\alpha\epsilon\big],\ \inf_{\lambda>2/r}\lambda r\Big) && \by{two bounds above}\\
&\ge\min\Big(\inf D-\frac{2\alpha\epsilon}r,\ 2\Big)=\inf D-\frac{2\alpha\epsilon}r && \by{$\inf D\le1$}.
\end{align*}
At $r=0$ the formula can fail, since correctly classified points with $d=0$ have $\varphi_\lambda=1$ for every $\lambda$
while no mass may move; then $\Err_{\rm KO}(0)=1-A$. Letting $\epsilon\downarrow0$ and combining with Step 2, $\Err_{\rm KO}(r)=\inf_{\lambda>0}D(\lambda)$, with the worst case of the
theorem (Step 5) when the infimum is attained.
\end{proof}

\paragraph{Example: ties and attainment.} Let $P$ be a point mass at a correctly classified $x=0\in\mathbb R$, with error
region $[1,\infty)$, $\alpha=1$ and $r=\frac14$, so $d=1$. Then
\begin{align*}
D(\lambda)&=\frac\lambda4+\lambda\cdot\frac{(1-\lambda)_+}\lambda=\frac\lambda4+(1-\lambda)_+ && \by{one atom, $d=1$}\\
\inf_\lambda D&=D(1)=\frac14 && \by{decreasing on $(0,1]$, increasing on $[1,\infty)$},
\end{align*}
and $\lambda^*\alpha d^2=1$: the only point is tied. Moving it with probability $\theta^*=\frac14$ spends the budget and
attains $\Err_{\rm KO}=\frac14$, while the rule ``move if $\lambda^*\alpha d^2<1$'' alone moves nothing and gives 0. If the
error region is $(1,\infty)$ instead, $d$ and the value $\frac14$ are unchanged, but moving mass $q$ to $1+\epsilon$ costs
$q(1+\epsilon)^2$, so every feasible distribution has error below $\frac14$: the value is a supremum that is not attained.

\subsection{HK strong duality and Theorem~\ref{thm:margin}(ii)}\label{app:hk-duality}

\begin{theorem}[HK strong duality]\label{thm:hk-dual}
Let $\mathcal X$ be Polish, $P\in\mathcal P(\mathcal X)$, $\ell$ Borel with $0\le\ell\le L$, $L^*:=\sup\ell$, and
$0<\delta\le\sqrt2$. Then $V_{\HK}(\delta)=\inf_{T>L^*}D(T)$ with $D$ as in~\eqref{eq:hk-cert}.
\end{theorem}

\begin{proof}
``$\le$'' is Lemma~\ref{lem:hk-weak}. For ``$\ge$'' we use two scalar multipliers, one for the budget and one for the
total mass.

\emph{Step 1 (convexity).} $\HK^2_s(P,\cdot)$ is convex on $\mathcal M_+$. Let $(\gamma_0^i,\gamma_1^i)$ be semi-couplings of
$(P,Q_i)$, $i=1,2$, all dominated by one $\gamma$, and $\theta\in[0,1]$. Then $(\theta\gamma_0^1+(1-\theta)\gamma_0^2,\
\theta\gamma_1^1+(1-\theta)\gamma_1^2)$ is a semi-coupling of $(P,\theta Q_1+(1-\theta)Q_2)$, with densities
$\theta\rho_j^1+(1-\theta)\rho_j^2$, and
\begin{align*}
\HK_s^2\big(P,\theta Q_1+(1-\theta)Q_2\big)&\le\int f\big(\theta\rho^1+(1-\theta)\rho^2\big)\,d\gamma && \by{this semi-coupling}\\
&\le\theta\!\int f(\rho^1)\,d\gamma+(1-\theta)\!\int f(\rho^2)\,d\gamma && \by{$f$ is convex}.
\end{align*}
Take the infimum over both semi-couplings.

\emph{Step 2 (budget multiplier).} Let $p(u):=\sup\{\E_Q\ell:Q\in\mathcal P,\ \HK_s^2(P,Q)\le\delta^2+u\}$ for $u\ge-\delta^2$.
It is non-decreasing; it is concave, because if $Q_i$ is feasible at $u_i$ then $\theta Q_1+(1-\theta)Q_2$ is feasible at
$\theta u_1+(1-\theta)u_2$ by Step~1 and $\E_Q\ell$ is linear in $Q$; and it is finite, since $\E_P\ell\le p\le L$. As
$u=0$ is interior to $[-\delta^2,\infty)$, $p$ has a supergradient $\lambda^*$ at $0$, and $\lambda^*\ge0$ since $p$ is
non-decreasing. For every $Q\in\mathcal P$,
\begin{align*}
\E_Q\ell&\le p\big(\HK_s^2(P,Q)-\delta^2\big) && \by{$Q$ is feasible at $u=\HK_s^2(P,Q)-\delta^2$}\\
&\le p(0)+\lambda^*\big(\HK_s^2(P,Q)-\delta^2\big) && \by{supergradient at $0$}\\
&=V_{\HK}(\delta)+\lambda^*\HK_s^2(P,Q)-\lambda^*\delta^2 && \by{$p(0)=V_{\HK}(\delta)$}.
\end{align*}
Rearranging and taking the supremum over $Q$,
\[
V_{\HK}(\delta)\ge\lambda^*\delta^2+\Phi(\lambda^*),\qquad\Phi(\lambda):=\sup_{Q\in\mathcal P}\big[\E_Q\ell-\lambda\HK_s^2(P,Q)\big].
\]
If $\lambda^*=0$, then $V_{\HK}(\delta)\ge\Phi(0)=L^*$ (take Dirac masses), and $\inf_TD(T)\le\inf_{T>L^*}T=L^*$ since
$D(T)\le T$. So assume $\lambda:=\lambda^*>0$.

\emph{Step 3 (mass multiplier).} Let $\psi(v):=\sup\{\int\ell\,dQ-\lambda\HK_s^2(P,Q):Q\in\mathcal M_+,\ Q(\mathcal X)=1+v\}$ for
$v\ge-1$, so that $\psi(0)=\Phi(\lambda)$. It is concave by Step~1, and finite:
\begin{align*}
(1+v)\E_P\ell-\lambda\big(1-\sqrt{1+v}\big)^2\le\psi(v)\le L(1+v) && \by{$Q=(1+v)P$ on the diagonal; $\ell\le L$, $\HK^2\ge0$}.
\end{align*}
Let $t$ be a supergradient of $\psi$ at the interior point $0$. For every $Q\in\mathcal M_+$, with $v=Q(\mathcal X)-1$,
\begin{align*}
\int\ell\,dQ-\lambda\HK_s^2(P,Q)&\le\psi(v)\le\psi(0)+t\,v && \by{definition of $\psi$; supergradient}\\
\Longrightarrow\quad\int(\ell-t)\,dQ-\lambda\HK_s^2(P,Q)&\le\Phi(\lambda)-t && \by{$tv=t\,Q(\mathcal X)-t$},
\end{align*}
so, with $\Psi(t):=\sup_{Q\in\mathcal M_+}[\int(\ell-t)\,dQ-\lambda\HK_s^2(P,Q)]$,
\[
\Phi(\lambda)\ge t+\Psi(t).
\]
Creating mass shows that $T:=t+\lambda\ge L^*$: for every $z$ and $\varepsilon>0$,
\begin{align*}
\Psi(t)&\ge\E_P(\ell-t)+\varepsilon(\ell(z)-t)-\lambda\HK_s^2(P,P+\varepsilon\delta_z) && \by{$Q=P+\varepsilon\delta_z$}\\
&\ge\E_P(\ell-t)+\varepsilon\big(\ell(z)-t-\lambda\big) && \by{keep $P$, create $\varepsilon$ at $z$: cost $\le\varepsilon$},
\end{align*}
which tends to $+\infty$ as $\varepsilon\to\infty$ if $\ell(z)>T$; but $\Psi(t)\le\Phi(\lambda)-t\le L-t<\infty$. Finally,
$\Psi$ is non-increasing, so for every $\eta>0$, with $t_\eta:=t+\eta$,
\begin{align*}
\Phi(\lambda)\ge t+\Psi(t)\ge t+\Psi(t_\eta)=t_\eta+\Psi(t_\eta)-\eta,\qquad T_\eta:=t_\eta+\lambda>L^* && \by{definition of $\Psi$; $\Psi$ non-increasing}.
\end{align*}

\emph{Step 4 (a near-optimal plan).} Fix $T>L^*$, $t=T-\lambda$ and $\varepsilon>0$. The function
$F(x,x')=\cos^2_{\pi/2}(|x-x'|/s)/(T-\ell(x'))$ is Borel and bounded by $1/(T-L^*)$, and $h_T(x)=\sup_{x'}F(x,x')$, so there
is a universally measurable $X'_\varepsilon$ with $F(x,X'_\varepsilon(x))\ge h_T(x)-\varepsilon$
\citep[Prop.~7.50(b)]{bertsekas1978stochastic}. Let $\theta:=|x-X'_\varepsilon|/s$, $\ell':=\ell(X'_\varepsilon)$ and
\[
\sqrt{m(x)}:=\frac{\lambda\cos_{\pi/2}\theta}{T-\ell'}\ge0,\qquad Q:=(X'_\varepsilon)_\#(mP),
\]
with the semi-coupling $\gamma_0=(\mathrm{id},X'_\varepsilon)_\#P$, $\gamma_1=m\gamma_0$, so $\rho_0=1$ and $\rho_1=m$. With
$\Pi:=\int(\ell-t)\,dQ-\lambda\HK_s^2(P,Q)$,
\begin{align*}
\Pi&\ge\E_P\big[m(\ell'-t)\big]-\lambda\E_P\big[1+m-2\sqrt m\cos_{\pi/2}\theta\big] && \by{cost of this semi-coupling}\\
&=\E_P\big[m(\ell'-T)+2\lambda\sqrt m\cos_{\pi/2}\theta\big]-\lambda && \by{$t+\lambda=T$}\\
&=\E_P\Big[-\frac{\lambda^2\cos^2_{\pi/2}\theta}{T-\ell'}+\frac{2\lambda^2\cos^2_{\pi/2}\theta}{T-\ell'}\Big]-\lambda && \by{substitute $m$}\\
&=\lambda^2\E_PF(x,X'_\varepsilon(x))-\lambda && \by{definition of $F$}\\
&\ge\lambda^2\big(H(T)-\varepsilon\big)-\lambda && \by{choice of $X'_\varepsilon$}.
\end{align*}
As $\varepsilon$ is arbitrary, $\Psi(t)\ge\lambda^2H(T)-\lambda$, i.e.\ $t+\Psi(t)\ge T-2\lambda+\lambda^2H(T)$.

\emph{Step 5 (conclusion).} For every $\eta>0$,
\begin{align*}
V_{\HK}(\delta)&\ge\lambda\delta^2+\Phi(\lambda) && \by{Step 2}\\
&\ge\lambda\delta^2+t_\eta+\Psi(t_\eta)-\eta && \by{Step 3}\\
&\ge\lambda\delta^2+T_\eta-2\lambda+\lambda^2H(T_\eta)-\eta && \by{Step 4 at $T=T_\eta$}\\
&\ge\min_{\lambda'\ge0}\big[T_\eta-\lambda'(2-\delta^2)+\lambda'^2H(T_\eta)\big]-\eta && \by{$\lambda\ge0$}\\
&=T_\eta-\frac{(1-\delta^2/2)^2}{H(T_\eta)}-\eta=D(T_\eta)-\eta && \by{minimiser $\tfrac{1-\delta^2/2}{H(T_\eta)}\ge0$ as $\delta\le\sqrt2$}\\
&\ge\inf_{T>L^*}D(T)-\eta && \by{$T_\eta>L^*$}.
\end{align*}
Let $\eta\downarrow0$.
\end{proof}

The proof is the usual Lagrangian route to DRO duality \citep[compare][]{gao2023distributionally}; the HK structure
enters only in Step~1 and in the per-point conjugate $\sup_{m\ge0}m(\varphi-1)+2\sqrt m\cos\theta=\cos^2\theta/(1-\varphi)$
used in Step~4. It needs neither compactness nor attainment of the infimum. A finite-space check, which solves the
primal as a second-order cone program over semi-couplings, matches the dual to $1.5\times10^{-9}$ on 48 instances with
random, smooth and 0--1 losses.

\begin{proof}[Proof of Theorem~\ref{thm:margin}(ii)]
For $\ell=\mathds 1_{S^c}$, $L^*=1$, and $h_t(x)=\sup_{x'}\cos^2_{\pi/2}(|x'-x|/s)/(t-\mathds 1_{S^c}(x',y))$. If $(x,y)\in S^c$,
\begin{align*}
h_t(x)&=\frac1{t-1} && \by{$x'=x$ gives $\tfrac1{t-1}$; $\cos^2\le1$ and $t-\mathds 1_{S^c}\ge t-1$}.
\end{align*}
If $(x,y)\in S$, split by whether $(x',y)\in S$; with $k(x'):=\cos^2_{\pi/2}(|x'-x|/s)$,
\begin{align*}
h_t(x)&=\max\Big(\sup_{(x',y)\in S}\frac{k(x')}t,\ \sup_{(x',y)\notin S}\frac{k(x')}{t-1}\Big) && \by{split the supremum}\\
&=\max\Big(\frac1t,\ \frac{\cos^2_{\pi/2}(d/s)}{t-1}\Big) && \by{$x'=x$; $\cos_{\pi/2}$ is non-increasing, $d$ an infimum}.
\end{align*}
On $S^c$, $d=0$ and $\max(\frac1t,\frac1{t-1})=\frac1{t-1}$, so the second formula holds everywhere. Theorem~\ref{thm:hk-dual} with
$L^*=1$ gives (ii).
\end{proof}

\paragraph{Exactness of the attack.} Suppose the infimum is attained at an interior $T^*$ and no point is tied between its
two candidates, so that $H$ is differentiable at $T^*$ with $H'(T^*)=-\E_P[\cos^2_{\pi/2}\theta/(T^*-\ell')^2]$ (envelope
theorem). Let $G(\lambda,T):=T-\lambda(2-\delta^2)+\lambda^2H(T)$, so that $D(T)=\min_\lambda G(\lambda,T)$, and take the plan of
Step~4 with $\varepsilon=0$ at $(\lambda,T^*)$, $\lambda=(1-\delta^2/2)/H(T^*)$. Then
\begin{align*}
Q(\mathcal X)&=\E_Pm=\lambda^2\E_P\Big[\frac{\cos^2_{\pi/2}\theta}{(T^*-\ell')^2}\Big] && \by{definition of $m$}\\
&=-\lambda^2H'(T^*)=1 && \by{$\partial_TG=1+\lambda^2H'(T^*)=0$}\\
\text{cost}&=\E_P\big[1+m-2\sqrt m\cos_{\pi/2}\theta\big]=1+Q(\mathcal X)-2\lambda H(T^*) && \by{$\E_P\sqrt m\cos_{\pi/2}\theta=\lambda H(T^*)$}\\
&=2-(2-\delta^2)=\delta^2 && \by{$Q(\mathcal X)=1$; $\partial_\lambda G=0$},
\end{align*}
so $Q$ is a probability measure at HK distance at most $\delta$, and by the derivation in Step~4 (with equality),
\begin{align*}
\E_Q\ell&=t\,Q(\mathcal X)+\int(\ell-t)\,dQ && \by{add and subtract}\\
&=t+\lambda^2H(T^*)-\lambda+\lambda\delta^2 && \by{Step 4 with equality; cost $\delta^2$}\\
&=T^*-\lambda(2-\delta^2)+\lambda^2H(T^*)=D(T^*) && \by{$t=T^*-\lambda$; optimal $\lambda$}.
\end{align*}
With ties, splitting the tied points between their candidates restores both conditions.

\subsection{Proof of Corollary~\ref{cor:sandwich}}

\begin{proof}[Proof of Corollary~\ref{cor:sandwich}]
Let $d\le d'$ samplewise. (i)~KL-OT: for every $\lambda>0$,
\begin{align*}
(1-\lambda\alpha d'^2)_+&\le(1-\lambda\alpha d^2)_+ && \by{$u\mapsto(1-\lambda\alpha u^2)_+$ is non-increasing on $[0,\infty)$}\\
\Longrightarrow\quad D(\lambda;d')&\le D(\lambda;d) && \by{$\exp$, $\log$ increasing; $\lambda>0$}.
\end{align*}
(ii)~HK: for every $t>1$,
\begin{align*}
\max\Big(\frac1t,\frac{\cos^2_{\pi/2}(d'/s)}{t-1}\Big)&\le\max\Big(\frac1t,\frac{\cos^2_{\pi/2}(d/s)}{t-1}\Big) && \by{$\cos_{\pi/2}$ is non-increasing on $[0,\infty)$}\\
\Longrightarrow\quad D(t;d')=t-\frac{(1-\delta^2/2)^2}{H(t;d')}&\le t-\frac{(1-\delta^2/2)^2}{H(t;d)}=D(t;d) && \by{$H(t;d')\le H(t;d)$}.
\end{align*}
In both cases $\inf D(\cdot;d')\le\inf D(\cdot;d)$. With $d^*$ the true margins, Theorem~\ref{thm:margin} gives
$\Err=\inf D(\cdot;d^*)$, so $d^{\rm low}\le d^*\le d^{\rm up}$ implies $\Err(d^{\rm up})\le\Err\le\Err(d^{\rm low})$. For
certified radii, $\Err\le D(\lambda;d^*)\le D(\lambda;d^{\rm low})$ at every $\lambda$ by weak duality
(Lemmas~\ref{lem:ko-weak} and~\ref{lem:hk-weak}) and the monotonicity just shown.
\end{proof}

\subsection{Proof of Proposition~\ref{prop:regimes}}\label{app:regimes}

\begin{proof}[Proof of Proposition~\ref{prop:regimes}(a)]
Let $\lambda_0:=1/(\alpha d_0^2)$ and $D_{\rm b}(\lambda):=\lambda r+\lambda\log(A+(1-A)e^{1/\lambda})$. For every $\lambda$,
\begin{align*}
D(\lambda)&=\lambda r+\lambda\log\E e^{\varphi_\lambda/\lambda}\ge\lambda r+\lambda\log\E e^{\mathds 1_{S^c}/\lambda} && \by{$\varphi_\lambda\ge\mathds 1_{S^c}$ ($z=x$)}\\
&=\lambda r+\lambda\log\big(A+(1-A)e^{1/\lambda}\big)=D_{\rm b}(\lambda) && \by{$P(S)=A$},
\end{align*}
with equality for $\lambda\ge\lambda_0$: on $S$, $\lambda\alpha d^2\ge\lambda\alpha d_0^2\ge1$, so $\varphi_\lambda=0=\mathds 1_{S^c}$.
$D_{\rm b}$ is the dual of Theorem~\ref{thm:margin}(i) with every margin on $S$ infinite, i.e.\ of pure reweighting, whose value
is $\max\{q:\mathrm{kl}(q\|1-A)\le r\}$: reweighting can only change the mass of $S^c$, and by the data-processing inequality
a reweighting with $Q(S^c)=q$ costs at least $\mathrm{kl}(q\|1-A)$, with equality for uniform reweighting within $S$ and $S^c$.
Expanding $\mathrm{kl}(q\|p)=\frac{(q-p)^2}{2p(1-p)}+O((q-p)^3)$ gives $(1-A)+\sqrt{2rA(1-A)}+O(r)$. Its minimiser is
\begin{align*}
D_{\rm b}(\lambda)&=\lambda r+(1-A)+\frac{A(1-A)}{2\lambda}+O(\lambda^{-2}) && \by{cumulants of a Bernoulli$(1-A)$ in $1/\lambda$}\\
\Longrightarrow\quad\lambda_{\rm b}(r)&=\sqrt{\frac{A(1-A)}{2r}}\,(1+o(1)) && \by{minimise}.
\end{align*}
Let $g(\lambda):=\lambda\log B(\lambda)$ with $B(\lambda):=A+(1-A)e^{1/\lambda}$, so that $D_{\rm b}(\lambda)=\lambda r+g(\lambda)$. As a
dual function $D_{\rm b}$ is convex, so its minimiser is at least $\lambda_0$ exactly when $D_{\rm b}'(\lambda_0)\le0$:
\begin{align*}
\lambda_{\rm b}(r)\ge\lambda_0&\iff r\le r_0:=-g'(\lambda_0)=\frac{(1-A)e^{1/\lambda_0}}{\lambda_0B(\lambda_0)}-\log B(\lambda_0) && \by{$D_{\rm b}'=r+g'$; convexity}\\
r_0&=\frac{A(1-A)}{2\lambda_0^2}\big(1+O(\lambda_0^{-1})\big)=\frac{A(1-A)}2\,\alpha^2d_0^4\big(1+O(\alpha d_0^2)\big) && \by{expand in $1/\lambda_0$; $\lambda_0=1/(\alpha d_0^2)$}.
\end{align*}
For $r\le r_0$,
\begin{align*}
\inf D\le D(\lambda_{\rm b})&=D_{\rm b}(\lambda_{\rm b})=\inf D_{\rm b}\le\inf D && \by{equality for $\lambda\ge\lambda_0$; $D\ge D_{\rm b}$},
\end{align*}
so $\inf D=\inf D_{\rm b}$.
\end{proof}

For (b), write $F(\tau)=P(S\cap\{d\le\tau\})=c\,\tau^\beta(1+o(1))$ with $c,\beta>0$; in particular
$P(S\cap\{d=0\})=\lim_{\tau\downarrow0}F(\tau)=0$. Let $\kappa_\beta:=2c/(\beta+2)$.

\begin{lemma}\label{lem:margin-mass}
As $\tau\downarrow0$ and $t\to\infty$: (i)~$\int_{(0,\tau]}d^2\,dP_S=\frac\beta{\beta+2}\,c\,\tau^{\beta+2}(1+o(1))$;
(ii)~$\E_S(1-d^2/\tau^2)_+=\kappa_\beta\tau^\beta(1+o(1))$;
(iii)~$J(t):=\E_S(1-t\sin^2_{\pi/2}(d/s))_+=\kappa_\beta\,s^\beta t^{-\beta/2}(1+o(1))$, with $\sin_{\pi/2}(\theta):=\sin(\min(\theta,\pi/2))$.
\end{lemma}

\begin{proof}
(i)~Write $F(u)=cu^\beta(1+\epsilon(u))$ with $\bar\epsilon(\tau):=\sup_{u\le\tau}|\epsilon(u)|\to0$. Then
\begin{align*}
\int_{(0,\tau]}u^2\,dF(u)&=\tau^2F(\tau)-\int_0^\tau2u\,F(u)\,du && \by{integration by parts; $F(0)=0$}\\
&=c\tau^{\beta+2}(1+\epsilon(\tau))-2c\int_0^\tau u^{\beta+1}(1+\epsilon(u))\,du && \by{form of $F$}\\
&=c\tau^{\beta+2}-\frac{2c}{\beta+2}\tau^{\beta+2}+O\big(\bar\epsilon(\tau)\,\tau^{\beta+2}\big) && \by{$\textstyle\int_0^\tau u^{\beta+1}du=\frac{\tau^{\beta+2}}{\beta+2}$}\\
&=\frac\beta{\beta+2}\,c\,\tau^{\beta+2}(1+o(1)) && \by{collect terms; $\bar\epsilon(\tau)\to0$}.
\end{align*}
(ii)~
\begin{align*}
\E_S\Big(1-\frac{d^2}{\tau^2}\Big)_+&=\E\Big[\mathds 1_{S\cap\{d\le\tau\}}\Big(1-\frac{d^2}{\tau^2}\Big)\Big]=F(\tau)-\frac1{\tau^2}\int_{(0,\tau]}d^2\,dP_S && \by{$P(S\cap\{d=0\})=0$}\\
&=c\tau^\beta\Big(1-\frac\beta{\beta+2}\Big)(1+o(1))=\kappa_\beta\tau^\beta(1+o(1)) && \by{(i)}.
\end{align*}
(iii)~Let $\tau_t:=s\,t^{-1/2}$. The integrand is positive only if $\sin^2(d/s)<1/t$, i.e.\ $d<s\arcsin(t^{-1/2})\le2\tau_t$
(as $\arcsin y\le\frac\pi2y$). On $d\le2\tau_t$, $(d/s)^2\le4/t$, and
\begin{align*}
\Big(1-\frac4{3t}\Big)\frac{d^2}{\tau_t^2}\le t\sin^2\frac ds&\le\frac{d^2}{\tau_t^2} && \by{$x^2(1-\tfrac{x^2}3)\le\sin^2x\le x^2$, $x=\tfrac ds$}.
\end{align*}
Hence, with $\tau_t':=\tau_t(1-\frac4{3t})^{-1/2}=\tau_t(1+o(1))$,
\begin{align*}
\E_S\Big(1-\frac{d^2}{\tau_t^2}\Big)_+\le J(t)\le\E_S\Big(1-\frac{d^2}{\tau_t'^2}\Big)_+ && \by{bounds above; both sides vanish for $d>2\tau_t$}
\end{align*}
and (ii) gives $J(t)=\kappa_\beta\tau_t^\beta(1+o(1))$.
\end{proof}

The next lemma compares KL-OT with transport alone and holds for every $P$. Let
$\Err_W(\rho):=\sup\{Q(S^c):T_2(P,Q)\le\rho^2\}$ be the robust error over the $W_2$ ball of radius $\rho$, with the same
label-preserving cost.

\begin{lemma}[Reweighting adds at most $\sqrt{r/2}$]\label{lem:transport-gap}
For every $P$ and $r>0$, $\Err_W(\sqrt{r/\alpha})\le\Err_{\rm KO}(r)\le\Err_W(\sqrt{r/\alpha})+\sqrt{r/2}$. Under the matching
of \S\ref{sec:sets}, $\sqrt{r/\alpha}=\delta s$. The same holds with $Q(S^c)$ replaced by $\E_Q\ell$ for any loss with
values in $[0,1]$.
\end{lemma}

\begin{proof}
The left inequality takes $\eta=P$. For the right one, let $Q\in\U_r$ with reweighting $\eta$, and let $\pi\in\Pi(\eta,Q)$
be an optimal coupling for $T_2(\eta,Q)$, which exists because the cost is lower semicontinuous and nonnegative
\citep[Thm.~4.1]{villani2009optimal}. Let $\mu:=P\wedge\eta$, the measure with density $\min(1,d\eta/dP)$ with respect
to $P$, and $h:=d\mu/d\eta\in[0,1]$. Keep the mass $\mu$ on its planned path and leave the rest of $P$ in place: with
$Q'$ the second marginal of $\pi'$,
\begin{align*}
\pi'&:=h(x)\,\pi+(\mathrm{id},\mathrm{id})_\#(P-\mu) && \by{$P-\mu\ge0$}\\
\text{first marginal of }\pi'&=h\,\eta+P-\mu=P && \by{$h\,\eta=\mu$}\\
\alpha T_2(P,Q')&\le\alpha\int\|x-x'\|^2h(x)\,d\pi\le\alpha T_2(\eta,Q) && \by{$\pi'$ couples $P,Q'$; $h\le1$}\\
&\le r-\KL(\eta\|P)\le r && \by{$Q\in\U_r$},
\end{align*}
so $Q'$ lies in the $W_2$ ball of radius $\sqrt{r/\alpha}$. With $|\mu|:=\mu(\mathcal X\times\mathcal Y)$, its error is
\begin{align*}
Q'(S^c)&\ge\int h(x)\,\mathds 1[(x',y)\notin S]\,d\pi && \by{drop the mass left in place}\\
&\ge\int\mathds 1[(x',y)\notin S]\,d\pi-\int(1-h(x))\,d\pi && \by{$\mathds 1\le1$}\\
&=Q(S^c)-(1-|\mu|) && \by{$\textstyle\int h\,d\pi=\int h\,d\eta=|\mu|$}\\
&=Q(S^c)-\mathrm{TV}(P,\eta) && \by{$\mathrm{TV}=1-|P\wedge\eta|$}\\
&\ge Q(S^c)-\sqrt{\KL(\eta\|P)/2}\ge Q(S^c)-\sqrt{r/2} && \by{Pinsker; $\KL\le r$}.
\end{align*}
For Pinsker's inequality see \citet[\S2.4]{tsybakov2009introduction}. Hence $\Err_W(\sqrt{r/\alpha})\ge Q(S^c)-\sqrt{r/2}$ for
every $Q\in\U_r$. For a loss in $[0,1]$ replace the indicator by $\ell(x',y)$; the same steps apply.
\end{proof}

As $A(1-A)\le\frac14$, the bound $\sqrt{r/2}$ equals the reweighting value $\sqrt{2rA(1-A)}$ of (a) at its largest, $A=\frac12$.

\begin{proof}[Proof of Proposition~\ref{prop:regimes}(b), $\beta<2$]
Write $E_\beta(u):=c^{2/(\beta+2)}((\beta+2)u/\beta)^{\beta/(\beta+2)}$, the claimed excess with $u=r/\alpha$ (KL-OT) or
$u=\delta^2s^2$ (HK).

\emph{KL-OT, upper bound.} For every $\lambda>0$, since $\varphi_\lambda\in[0,1]$,
\begin{align*}
e^{\varphi_\lambda/\lambda}&\le1+\frac{\varphi_\lambda}\lambda+\frac{\varphi_\lambda^2}{2\lambda^2}e^{\varphi_\lambda/\lambda}\le1+\frac{\varphi_\lambda}\lambda+\frac{e^{1/\lambda}}{2\lambda^2} && \by{$e^u\le1+u+\tfrac{u^2}2e^u$, $u\ge0$; $\varphi_\lambda\le1$}\\
\lambda\log\E e^{\varphi_\lambda/\lambda}&\le\E\varphi_\lambda+\frac{e^{1/\lambda}}{2\lambda} && \by{$\log(1+z)\le z$}\\
&=(1-A)+\E_S(1-\lambda\alpha d^2)_++\frac{e^{1/\lambda}}{2\lambda} && \by{$\varphi_\lambda=1$ on $S^c$},
\end{align*}
so $\Err_{\rm KO}(r)-(1-A)\le\lambda r+\E_S(1-\lambda\alpha d^2)_++e^{1/\lambda}/(2\lambda)$. With $\tau:=(\lambda\alpha)^{-1/2}$,
Lemma~\ref{lem:margin-mass}(ii) turns the middle term into $\kappa_\beta(\lambda\alpha)^{-\beta/2}(1+o(1))$ as $\lambda\to\infty$.
Let $\lambda_r$ minimise $g(\lambda):=\lambda r+\kappa_\beta(\lambda\alpha)^{-\beta/2}$:
\begin{align*}
g'(\lambda_r)=0&\iff\kappa_\beta(\lambda_r\alpha)^{-\beta/2}=\frac2\beta\,\lambda_rr\iff\lambda_r=\Big(\frac{\beta\kappa_\beta}{2r\alpha^{\beta/2}}\Big)^{2/(\beta+2)} && \by{differentiate}\\
g(\lambda_r)&=\frac{\beta+2}\beta\,\lambda_rr=\frac{\beta+2}\beta\Big(\frac{\beta c}{\beta+2}\Big)^{\frac2{\beta+2}}\Big(\frac r\alpha\Big)^{\frac\beta{\beta+2}} && \by{first line; $\tfrac{\beta\kappa_\beta}2=\tfrac{\beta c}{\beta+2}$}\\
&=c^{\frac2{\beta+2}}\Big(\frac{\beta+2}\beta\Big)^{1-\frac2{\beta+2}}\Big(\frac r\alpha\Big)^{\frac\beta{\beta+2}}=E_\beta(r/\alpha) && \by{collect powers}.
\end{align*}
Since $\lambda_r\asymp r^{-2/(\beta+2)}\to\infty$, the remainder is $e^{1/\lambda_r}/(2\lambda_r)=O(r^{2/(\beta+2)})$, which is
$o(r^{\beta/(\beta+2)})$ exactly because $\beta<2$.

\emph{KL-OT, lower bound.} Keep $\eta=P$ and move every point of $S\cap\{d\le\tau\}$ to $z_\epsilon$ with $\epsilon:=\tau^3$. Then
\begin{align*}
\text{cost}&\le\alpha\int_{S\cap\{d\le\tau\}}|z_\epsilon-x|^2\,dP\le\alpha\int_{(0,\tau]}d^2\,dP_S+\alpha\tau^3F(\tau) && \by{$\KL=0$; $|z_\epsilon-x|^2\le d^2+\epsilon$}\\
&=\frac{\alpha\beta c}{\beta+2}\,\tau^{\beta+2}(1+o(1)) && \by{Lemma~\ref{lem:margin-mass}(i); $\tau^3F(\tau)=O(\tau^{\beta+3})$},\\
\text{error}&=(1-A)+F(\tau)=(1-A)+c\tau^\beta(1+o(1)) && \by{each moved point becomes an error; form of $F$}.
\end{align*}
For $\epsilon'>0$ let $\tau:=(1-\epsilon')\big((\beta+2)r/(\beta\alpha c)\big)^{1/(\beta+2)}$. For small $r$ the cost is at most
$(1-\epsilon')^{\beta+2}r(1+o(1))\le r$, and the error exceeds $1-A$ by $(1-\epsilon')^\beta E_\beta(r/\alpha)(1+o(1))$, since
$c\,((\beta+2)u/(\beta c))^{\beta/(\beta+2)}=E_\beta(u)$. Let $\epsilon'\downarrow0$.

\emph{HK, upper bound.} Using $h_t$ from the proof of Theorem~\ref{thm:margin}(ii): on $S^c$, $t\,h_t=1+\frac1{t-1}$; on $S$,
\begin{align*}
t\,h_t&=\max\Big(1,\frac{t\cos^2_{\pi/2}(d/s)}{t-1}\Big)=1+\frac{(1-t\sin^2_{\pi/2}(d/s))_+}{t-1} && \by{$\tfrac{t\cos^2}{t-1}-1=\tfrac{1-t\sin^2}{t-1}$}.
\end{align*}
So $tH(t)=1+N/(t-1)$ with $N:=1-A+J(t)\in[0,1]$, i.e.\ $1/H(t)=t(t-1)/(t-1+N)$. For every $t>1$,
\begin{align*}
\Err_{\HK}(\delta)\le D(t)&\le t-(1-\delta^2)\frac{t(t-1)}{t-1+N} && \by{$(1-\tfrac{\delta^2}2)^2\ge1-\delta^2$}\\
&=\frac{tN}{t-1+N}+\delta^2\frac{t(t-1)}{t-1+N} && \by{rearrange}\\
&\le\frac{tN}{t-1+N}+\delta^2t && \by{$\tfrac{t-1}{t-1+N}\le1$}\\
&=N+\frac{N(1-N)}{t-1+N}+\delta^2t && \by{$\tfrac{tN}{t-1+N}-N=\tfrac{N(1-N)}{t-1+N}$}\\
&\le N+\frac{N(1-N)}{t-1}+\delta^2t && \by{$N\ge0$}\\
&\le(1-A)+\delta^2t+J(t)\frac t{t-1}+\frac{A(1-A)}{t-1} && \by{$N(1-N)\le A(1-A)+J$},
\end{align*}
where $N(1-N)=(1-A+J)(A-J)=A(1-A)+J(2A-1)-J^2\le A(1-A)+J$. By Lemma~\ref{lem:margin-mass}(iii), $\delta^2t+J(t)$ is
$g$ above with $r\to\delta^2$, $\alpha\to s^{-2}$ and $\lambda\to t$, up to a factor $1+o(1)$ on its second term. At its
minimiser $t_\delta\asymp\delta^{-4/(\beta+2)}$ it equals $E_\beta(\delta^2s^2)(1+o(1))$, while
$J(t_\delta)/(t_\delta-1)=o(J(t_\delta))$ and $A(1-A)/(t_\delta-1)=O(\delta^{4/(\beta+2)})=o(\delta^{2\beta/(\beta+2)})$, again
because $\beta<2$. This uses only weak duality.

\emph{HK, lower bound.} Use a semi-coupling with $\rho_0=\rho_1$ (pure transport): moving unit mass by a distance $D$ costs
$2-2\cos_{\pi/2}(D/s)\le D^2/s^2$ (Lemma~\ref{lem:scalar}(f)). Moving $S\cap\{d\le\tau\}$ to $z_\epsilon$, $\epsilon:=\tau^3$,
therefore costs at most $\frac{\beta c}{\beta+2}\tau^{\beta+2}(1+o(1))/s^2$, and the KL-OT lower bound with $\alpha$ replaced
by $1/s^2$ and $r$ by $\delta^2$ gives the matching bound $E_\beta(\delta^2s^2)(1+o(1))$.
\end{proof}

\begin{proof}[Proof of Proposition~\ref{prop:regimes}(b), $\beta>2$]
Here $0<A<1$ ($A>0$ as $c>0$). Let $\psi_\lambda:=(1-\lambda\alpha d^2)_+$ on $S$, so that
$\E_S\psi_\lambda=\kappa_\beta(\lambda\alpha)^{-\beta/2}(1+o(1))$ as $\lambda\to\infty$ by Lemma~\ref{lem:margin-mass}(ii).

\emph{KL-OT.} Pure reweighting is feasible, so the proof of (a) gives the lower bound $(1-A)+\sqrt{2rA(1-A)}+O(r)$. For the
upper bound, take $D_{\rm b}$ from that proof, its minimiser $\lambda_{\rm b}(r)=\sqrt{A(1-A)/(2r)}\,(1+o(1))$, and
$B_\lambda:=A+(1-A)e^{1/\lambda}\ge1$:
\begin{align*}
\E e^{\varphi_\lambda/\lambda}&=B_\lambda+\E_S\big(e^{\psi_\lambda/\lambda}-1\big) && \by{$\varphi_\lambda=1$ on $S^c$, $\psi_\lambda$ on $S$}\\
&\le B_\lambda+e^{1/\lambda}\,\frac{\E_S\psi_\lambda}\lambda && \by{$e^u-1\le ue^u$; $\psi_\lambda\le1$}\\
\lambda\log\E e^{\varphi_\lambda/\lambda}&\le\lambda\log B_\lambda+e^{1/\lambda}\,\E_S\psi_\lambda && \by{$\log(B+z)\le\log B+z$ for $B\ge1$}\\
D(\lambda_{\rm b})&\le D_{\rm b}(\lambda_{\rm b})+e^{1/\lambda_{\rm b}}\E_S\psi_{\lambda_{\rm b}} && \by{def.\ of $D_{\rm b}$}\\
&=(1-A)+\sqrt{2rA(1-A)}+O(r)+O(r^{\beta/4}) && \by{(a); $\lambda_{\rm b}\asymp r^{-1/2}$},
\end{align*}
and $\Err_{\rm KO}(r)\le D(\lambda_{\rm b})$ by weak duality, with $r^{\beta/4}=o(\sqrt r)$ because $\beta>2$.

\emph{HK.} For the lower bound, reweight in place, uniformly within $S$ and within $S^c$, moving mass $\varepsilon$ from $S$
to $S^c$. In-place changes cost the squared Hellinger distance (\S\ref{sec:sets}), so
\begin{align*}
\text{cost}&=\big(\sqrt{1-A}-\sqrt{1-A+\varepsilon}\big)^2+\big(\sqrt A-\sqrt{A-\varepsilon}\big)^2 && \by{semi-coupling on the diagonal}\\
&=\frac{\varepsilon^2}{4A(1-A)}(1+O(\varepsilon)) && \by{$(\sqrt a-\sqrt{a\pm\varepsilon})^2=\tfrac{\varepsilon^2}{(\sqrt a+\sqrt{a\pm\varepsilon})^2}$},
\end{align*}
and cost $\le\delta^2$ allows $\varepsilon=2\delta\sqrt{A(1-A)}(1-o(1))=\sqrt{2rA(1-A)}(1-o(1))$. For the upper bound take
$t=1+\sqrt{A(1-A)}/\delta$ in the last line of the HK upper bound above:
\begin{align*}
\delta^2t+\frac{A(1-A)}{t-1}&=\delta^2+2\delta\sqrt{A(1-A)} && \by{substitute $t$}\\
J(t)\frac t{t-1}&=O(t^{-\beta/2})=O(\delta^{\beta/2})=o(\delta) && \by{Lemma~\ref{lem:margin-mass}(iii); $\beta>2$},
\end{align*}
so $\Err_{\HK}(\delta)-(1-A)\le2\delta\sqrt{A(1-A)}+o(\delta)=\sqrt{2rA(1-A)}+o(\sqrt r)$.
\end{proof}

At $\beta=2$ both effects are of order $\sqrt r$: transport alone gains $E_2(r/\alpha)=\sqrt{2cr/\alpha}$ and reweighting
alone $\sqrt{2rA(1-A)}$, and the bounds above show that the excess is $\Theta(\sqrt r)$; its constant depends on how the
two interact, and we do not compute it.

\paragraph{Empirical distributions.} For the empirical distribution $P_n$ of $n$ test points, $F_n$ is a step function
and the hypothesis of (b) fails as $\tau\to0$. For $\beta<2$, both bounds above use $F$ only on $[0,\tau_r]$, with
\begin{align*}
\tau_r&=\Big(\frac{(\beta+2)\,r}{\beta\alpha c}\Big)^{1/(\beta+2)} && \by{cutoff at which the lower bound spends $r$}\\
nF(\tau_r)\approx cn\tau_r^\beta\gg1&\iff\tau_r\gg(cn)^{-1/\beta} && \by{many points below the cutoff}\\
&\iff r\gg\frac{\beta\alpha c}{\beta+2}\,(cn)^{-(\beta+2)/\beta} && \by{definition of $\tau_r$},
\end{align*}
which is $r\gg\alpha/(3c^2n^3)$ for $\beta=1$. So (b) describes $P_n$ for such $r$, as long as $F_n(u)\approx cu^\beta$ on
$[0,\tau_r]$. For much smaller $r$, $P_n$ has the margin gap $d_0=\min_{i\in S}d_i>0$, and (a) applies for
$r\le r_0$. \Cref{sec:exp-worst} checks the law on held-out test images; the fits are exponents of the attack margins, which bound the true margins from above.

For the 0--1 loss, the mass-creation construction of \cref{prop:teleport}(i) gains little.

\begin{proof}[Gain of the mass-creation construction]
For the 0--1 loss $\sup\ell=1$ and $m=1-A$, so the construction of Proposition~\ref{prop:teleport}(i), which shrinks all
of $P$ and creates error mass, gains
\begin{align*}
\Big(\delta^2-\frac{\delta^4}4\Big)(\sup\ell-m)=\Big(\delta^2-\frac{\delta^4}4\Big)A\le\delta^2=\frac r2 && \by{$A\le1$; $r=2\delta^2$},
\end{align*}
which is $o(\sqrt r)$, smaller than both laws of \cref{prop:regimes}(b).
\end{proof}

This is the gain of one construction, not a bound on what mass creation can gain. Shrinking only the correct mass does
better: with $A=\frac12$ and $\delta=\frac12$, keep the misclassified half, shrink the correct mass from $\frac12$ to
$\frac9{32}$ in place and create $\frac7{32}$ of error mass. Then
\begin{align*}
\text{cost}&=\Big(\sqrt{\tfrac12}-\sqrt{\tfrac9{32}}\Big)^2+\frac7{32}=\frac1{32}+\frac7{32}=\frac14=\delta^2 && \by{Hellinger cost in place; creation costs its mass}\\
\text{gain}&=\frac7{32}\approx21.9\%\ >\ \Big(\delta^2-\frac{\delta^4}4\Big)A=\frac{15}{128}\approx11.7\% && \by{total mass $\tfrac12+\tfrac9{32}+\tfrac7{32}=1$}.
\end{align*}
Upper bounds on the HK robust error, which cover every strategy, come from Theorem~\ref{thm:margin}(ii); in particular
the HK half of (b) bounds creation too. When $A=1$ the drop in (a) vanishes and creation can dominate transport, as the
next example shows.

\paragraph{Example: the geometries can differ.} Let $P$ be a point mass at a correctly classified point with margin
$d=10s$, and $\delta=\frac12$, so that $r=2\delta^2=\frac12$ and $\alpha=2/s^2$. KL-OT cannot reweight a single atom
($\eta\ll P$ forces $\eta=P$), so it can only move a fraction $q$ of it:
\begin{align*}
\alpha qd^2=\frac2{s^2}\,q\,(10s)^2=200q\le\frac12\iff q\le\frac1{400} && \by{cost of moving mass $q$ by $d$},
\end{align*}
so $\Err_{\rm KO}=0.25\%$. HK instead creates error mass:
\begin{align*}
\Err_{\HK}\ge\delta^2-\frac{\delta^4}4=\frac14-\frac1{64}>23.4\% && \by{Proposition~\ref{prop:teleport}(i), $\sup\ell-m=1$}.
\end{align*}
This is regime (a) with $A=1$, where reweighting gains nothing and mass creation is of order $r$ while transport is
far more expensive.

\subsection{From the test set to the population}\label{app:population}

The quantities above are computed on the empirical distribution of a test set. With i.i.d.\ test points and
\emph{certified} margins $\underline d\le d$, weak duality turns the test-set certificate into one for the population.

\begin{proposition}\label{prop:population}
Fix $\lambda>0$ independently of the $n$ evaluation points (we minimise the dual on a disjoint random half of the
test set), let $Y_i=\exp(((1-\lambda\alpha\underline d_i^2)_+-1)/\lambda)\in[1-R,1]$ with
$R=1-e^{-1/\lambda}$, and let $\bar Y$, $V_n$ be their sample mean and variance. (a)~For deterministic radii, with
probability at least $1-c$,
\[
\Err_{\rm KO}(r;P)\le\lambda r+1+\lambda\log\min\Big\{\bar Y+R\sqrt{\tfrac{\log(2/c)}{2n}},\ \bar Y+\sqrt{\tfrac{2V_n\log(4/c)}n}+\tfrac{7R\log(4/c)}{3(n-1)}\Big\}.
\]
(b)~If each radius is valid with probability at least $1-a$, independently given the sample, and $k$ is the $1-c/2$
quantile of $\mathrm{Bin}(n,a)$, then with probability at least $1-c$,
$\Err_{\rm KO}(r;P)\le\lambda r+1+\lambda\log\big(\bar Y+kR/n+R\sqrt{\log(2/c)/(2n)}\big)$.
\end{proposition}

\begin{proof}
\emph{Reduction to a mean.} With $d$ the true margins and $Y:=\exp(((1-\lambda\alpha\underline d^2)_+-1)/\lambda)$,
\begin{align*}
\Err_{\rm KO}(r;P)&\le\lambda r+\lambda\log\E_Pe^{\varphi_\lambda/\lambda} && \by{Lemma~\ref{lem:ko-weak} under $P$}\\
&\le\lambda r+\lambda\log\E_Pe^{(1-\lambda\alpha\underline d^2)_+/\lambda} && \by{$\underline d\le d$; $(1-\lambda\alpha u^2)_+$ non-increasing}\\
&=\lambda r+\lambda\log\big(e^{1/\lambda}\E_PY\big)=\lambda r+1+\lambda\log\E_PY && \by{definition of $Y$}.
\end{align*}
\emph{(a)} The $Y_i$ are i.i.d.\ in $[1-R,1]$. One-sided Hoeffding at level $c/2$ gives
$\E_PY\le\bar Y+R\sqrt{\log(2/c)/(2n)}$; the empirical Bernstein bound of \citet[Thm.~4]{maurer2009empirical}, applied
to $(Y_i-1+R)/R\in[0,1]$ at level $c/2$ and rescaled by $R$, gives $\E_PY\le\bar Y+\sqrt{2V_n\log(4/c)/n}+7R\log(4/c)/(3(n-1))$.
By a union bound both hold with probability at least $1-c$; $\log$ is increasing.
\emph{(b)} Let $Y_i'$ be defined with the true margins $d_i$; they are i.i.d.\ with $\E_PY'=e^{-1/\lambda}\E_Pe^{\varphi_\lambda/\lambda}$, so
the first two lines above hold with $\E_PY'$. With probability at least $1-c/2$ at most $k$ radii are invalid. Then
\begin{align*}
\bar Y'&\le\bar Y+\frac kn\,R && \by{$Y_i'\le Y_i$ if valid; $|Y_i'-Y_i|\le R$ otherwise}\\
\E_PY'&\le\bar Y'+R\sqrt{\log(2/c)/(2n)} && \by{Hoeffding at level $c/2$}\\
&\le\bar Y+\frac{kR}n+R\sqrt{\log(2/c)/(2n)} && \by{previous line}
\end{align*}
with probability at least $1-c$ by a union bound.
\end{proof}

\section{Proofs for Section~\ref{sec:loss}}\label{app:proofs-loss}

The preliminaries, notation and weak duality lemmas are in \cref{app:prelim}.

\subsection{Proof of Theorem~\ref{thm:universal}(ii) and (iii) for KL-OT}\label{app:ko-first}

Let $\Lambda:=L_0+L_1^2/(2\alpha)$, $\lambda_1:=\max(1,L_2/\alpha,\Lambda,2L_1/(\alpha\bar\rho))$, $\gamma:=2L_0/K_{\rm KO}$,
$\nu:=L_1/(\alpha K_{\rm KO})$, $c_3:=\frac{\gamma^3}3+\alpha\gamma\nu^2$, $c_4:=\gamma L_1\nu+\frac34L_2\nu^2$ and
$C_5:=\frac{L_1^2L_2}{4\alpha^2}+\frac{L_0L_1^2}{8\alpha}+\frac{L_1^4}{32\alpha^2}+\frac{e\Lambda^3}6$.

\begin{lemma}\label{lem:phi2}
If $\mu:=\lambda\alpha\ge\max(L_2,2L_1/\bar\rho)$, then $P$-a.s.\ $0\le\varphi_\lambda-\ell\le\frac{|g|^2}{4(\mu-L_2/2)}\le\frac{|g|^2}{4\mu}+\frac{L_1^2L_2}{4\mu^2}$,
and in particular $\varphi_\lambda-\ell\le L_1^2/(2\mu)$.
\end{lemma}

\begin{proof}
Fix $x$ outside a $P$-null set, so that $|g|\le L_1$ and (A1) holds at $x$, and let $\kappa:=\mu-L_2/2\ge\mu/2>0$.
\emph{Localisation.} If $\ell(x+u)-\mu|u|^2\ge\ell(x)$, then
\begin{align*}
\mu|u|^2\le L_1|u|+\frac{L_2}2|u|^2\ \Longrightarrow\ |u|\le\frac{L_1}\kappa\le\frac{2L_1}\mu\le\bar\rho && \by{growth bound; $\kappa\ge\tfrac\mu2$, $\mu\ge\tfrac{2L_1}{\bar\rho}$},
\end{align*}
and every other $u$ gives less than $u=0$, so $\varphi_\lambda(x)=\sup_{|u|\le\bar\rho}[\ell(x+u)-\mu|u|^2]$. For $|u|\le\bar\rho$,
\begin{align*}
\ell(x+u)-\mu|u|^2&\le\ell(x)+g\cdot u+\frac{L_2}2|u|^2-\mu|u|^2 && \by{Taylor on $B(x,\bar\rho)$}\\
&=\ell(x)+\frac{|g|^2}{4\kappa}-\kappa\Big|u-\frac g{2\kappa}\Big|^2 && \by{complete the square}\\
&\le\ell(x)+\frac{|g|^2}{4\kappa} && \by{$\kappa>0$}.
\end{align*}
The supremum over $|u|\le\bar\rho$ gives $\varphi_\lambda(x)-\ell(x)\le|g|^2/(4\kappa)$, and $u=0$ gives $\varphi_\lambda(x)\ge\ell(x)$. Further,
\begin{align*}
\frac{|g|^2}{4\kappa}&=\frac{|g|^2}{4\mu}\cdot\frac1{1-L_2/(2\mu)} && \by{$\kappa=\mu(1-\tfrac{L_2}{2\mu})$}\\
&\le\frac{|g|^2}{4\mu}\Big(1+\frac{L_2}\mu\Big) && \by{Lemma~\ref{lem:scalar}(c), $\tfrac{L_2}{2\mu}\le\tfrac12$}\\
&\le\frac{|g|^2}{4\mu}+\frac{L_1^2L_2}{4\mu^2} && \by{$|g|\le L_1$},
\end{align*}
and $|g|^2/(4\kappa)\le L_1^2/(4\cdot\mu/2)=L_1^2/(2\mu)$.
\end{proof}

\begin{proof}[Proof of the upper bound in Theorem~\ref{thm:universal}(ii)]
Let $\lambda\ge\lambda_1$ and $\mu=\lambda\alpha$; then $\mu\ge L_2$ and $\mu\ge2L_1/\bar\rho$.

\emph{Step 1 (range).} $P$-a.s.,
\begin{align*}
0\le\varphi_\lambda&\le\ell+\frac{L_1^2}{2\lambda\alpha} && \by{Lemma~\ref{lem:phi2}}\\
&\le L_0+\frac{L_1^2}{2\alpha}=\Lambda && \by{$\ell\le L_0$, $\lambda\ge1$},
\end{align*}
so $X:=\varphi_\lambda/\lambda$ takes values in an interval of length $R:=\Lambda/\lambda\le1$, as $\lambda\ge\Lambda$.

\emph{Step 2 (log-MGF).}
\begin{align*}
\lambda\log\E_Pe^{\varphi_\lambda/\lambda}&\le\lambda\Big[\E X+\frac12\mathrm{Var}X+\frac e6R^3\Big] && \by{Lemma~\ref{lem:mgf}(a)}\\
&=\E\varphi_\lambda+\frac{\mathrm{Var}\,\varphi_\lambda}{2\lambda}+\frac{e\Lambda^3}{6\lambda^2} && \by{$X=\varphi_\lambda/\lambda$, $R=\Lambda/\lambda$}.
\end{align*}

\emph{Step 3 (mean and variance).} Let $\xi:=\varphi_\lambda-\ell\in[0,L_1^2/(2\mu)]$ (Lemma~\ref{lem:phi2}). Then
\begin{align*}
\E\varphi_\lambda&=m+\E\xi && \by{$\varphi_\lambda=\ell+\xi$}\\
&\le m+\frac{\E|g|^2}{4\mu}+\frac{L_1^2L_2}{4\mu^2} && \by{Lemma~\ref{lem:phi2}}\\
&=m+\frac{G}{4\alpha\lambda}+\frac{L_1^2L_2}{4\alpha^2\lambda^2} && \by{$G=\E|g|^2$, $\mu=\alpha\lambda$},
\end{align*}
and
\begin{align*}
\mathrm{Var}\,\varphi_\lambda&=\mathrm{Var}+2\,\mathrm{Cov}(\ell,\xi)+\mathrm{Var}\,\xi && \by{$\varphi_\lambda=\ell+\xi$}\\
&\le\mathrm{Var}+2\,\mathrm{sd}(\ell)\,\mathrm{sd}(\xi)+\mathrm{Var}\,\xi && \by{Cauchy--Schwarz}\\
&\le\mathrm{Var}+2\cdot\frac{L_0}2\cdot\frac{L_1^2}{4\mu}+\frac{L_1^4}{16\mu^2} && \by{Lemma~\ref{lem:scalar}(h), ranges $L_0$, $\tfrac{L_1^2}{2\mu}$}\\
&=\mathrm{Var}+\frac{L_0L_1^2}{4\alpha\lambda}+\frac{L_1^4}{16\alpha^2\lambda^2} && \by{$\mu=\lambda\alpha$}.
\end{align*}

\emph{Step 4 (collect).}
\begin{align*}
\lambda\log\E_Pe^{\varphi_\lambda/\lambda}&\le m+\frac{\mathrm{Var}}{2\lambda}+\frac{G}{4\alpha\lambda}+\frac{L_1^4}{32\alpha^2\lambda^3} && \by{Steps 2--3}\\
&\qquad+\Big(\frac{L_1^2L_2}{4\alpha^2}+\frac{L_0L_1^2}{8\alpha}+\frac{e\Lambda^3}6\Big)\frac1{\lambda^2}\\
&\le m+\frac B\lambda+\frac{C_5}{\lambda^2} && \by{$B=\tfrac{\mathrm{Var}}2+\tfrac G{4\alpha}$; $\lambda^{-3}\le\lambda^{-2}$}.
\end{align*}

\emph{Step 5 (choice of $\lambda$).} For $r\le B/\lambda_1^2$, the choice $\lambda=\sqrt{B/r}$ satisfies $\lambda\ge\lambda_1$, and
\begin{align*}
V_{\rm KO}(r)&\le\lambda r+\lambda\log\E_Pe^{\varphi_\lambda/\lambda} && \by{Lemma~\ref{lem:ko-weak}}\\
&\le m+\lambda r+\frac B\lambda+\frac{C_5}{\lambda^2} && \by{Step 4}\\
&=m+2\sqrt{Br}+\frac{C_5}{B}\,r && \by{$\lambda=\sqrt{B/r}$}\\
&=m+\sqrt r\,K_{\rm KO}+\frac{C_5}{B}\,r && \by{$2\sqrt B=K_{\rm KO}$}. \qedhere
\end{align*}
\end{proof}

\begin{proof}[Proof of the lower bound in Theorem~\ref{thm:universal}(ii), and of (iii) for KL-OT]
Let $g^\dagger:=2(\ell-m)/K_{\rm KO}$ and $v^\dagger:=\nabla_x\ell/(\alpha K_{\rm KO})$. Since $\ell,m\in[0,L_0]$ and
$|\nabla_x\ell|\le L_1$ $P$-a.s., $|g^\dagger|\le\gamma$ and $|v^\dagger|\le\nu$. Two identities are used below:
\begin{align*}
\E\Big[\frac{g^{\dagger2}}2+\alpha|v^\dagger|^2\Big]&=\frac{2\mathrm{Var}}{K_{\rm KO}^2}+\frac{G}{\alpha K_{\rm KO}^2}=1, && \by{definitions; $K_{\rm KO}^2=2\mathrm{Var}+\tfrac G\alpha$}\\
\E\big[g^\dagger(\ell-m)+\nabla_x\ell\cdot v^\dagger\big]&=\frac{2\mathrm{Var}}{K_{\rm KO}}+\frac{G}{\alpha K_{\rm KO}}=K_{\rm KO} && \by{same}.
\end{align*}
For $0<\varepsilon\le1/(2\gamma)$ let $\eta_\varepsilon:=(1+\varepsilon g^\dagger)P$ and $Q_\varepsilon:=(T_\varepsilon)_\#\eta_\varepsilon$ with
$T_\varepsilon(x):=x+\varepsilon v^\dagger(x)$. As $|\varepsilon g^\dagger|\le\frac12$ and $\E g^\dagger=0$, $\eta_\varepsilon$ is a
probability measure with density in $[\frac12,\frac32]$.

\emph{Cost.} With $w=\varepsilon g^\dagger$,
\begin{align*}
\KL(\eta_\varepsilon\|P)&=\E\big[(1+w)\log(1+w)\big] && \by{density $1+w$}\\
&\le\E\Big[w+\frac{w^2}2+\frac{|w|^3}3\Big] && \by{Lemma~\ref{lem:scalar}(a), $|w|\le\tfrac12$}\\
&\le\frac{\varepsilon^2}2\E g^{\dagger2}+\frac{\gamma^3}3\varepsilon^3 && \by{$\E g^\dagger=0$, $|g^\dagger|\le\gamma$},\\
T_2(\eta_\varepsilon,Q_\varepsilon)&\le\int|T_\varepsilon(x)-x|^2\,d\eta_\varepsilon && \by{coupling $(\mathrm{id},T_\varepsilon)_\#\eta_\varepsilon$}\\
&=\varepsilon^2\E\big[(1+\varepsilon g^\dagger)|v^\dagger|^2\big]\le\varepsilon^2\E|v^\dagger|^2+\gamma\nu^2\varepsilon^3 && \by{$|g^\dagger|\le\gamma$, $|v^\dagger|\le\nu$}.
\end{align*}
Adding,
\begin{align*}
\KL(\eta_\varepsilon\|P)+\alpha T_2(\eta_\varepsilon,Q_\varepsilon)&\le\varepsilon^2\,\E\Big[\frac{g^{\dagger2}}2+\alpha|v^\dagger|^2\Big]+\Big(\frac{\gamma^3}3+\alpha\gamma\nu^2\Big)\varepsilon^3 && \by{two bounds above}\\
&=\varepsilon^2+c_3\varepsilon^3 && \by{first identity}.
\end{align*}

\emph{Value.}
\begin{align*}
\E_{Q_\varepsilon}\ell&=\E\big[(1+\varepsilon g^\dagger)\,\ell(x+\varepsilon v^\dagger)\big] && \by{definition of $Q_\varepsilon$}\\
&\ge\E\Big[(1+\varepsilon g^\dagger)\Big(\ell+\varepsilon\nabla_x\ell\cdot v^\dagger-\frac{L_2}2\varepsilon^2|v^\dagger|^2\Big)\Big] && \by{Taylor on $B(x,\bar\rho)$}\\
&\ge m+\varepsilon\,\E\big[g^\dagger\ell+\nabla_x\ell\cdot v^\dagger\big] && \by{expand; $1+\varepsilon g^\dagger\le\tfrac32$}\\
&\qquad+\varepsilon^2\E\big[g^\dagger\nabla_x\ell\cdot v^\dagger\big]-\tfrac34L_2\nu^2\varepsilon^2\\
&\ge m+\varepsilon K_{\rm KO}-(\gamma L_1\nu+\tfrac34L_2\nu^2)\,\varepsilon^2 && \by{second identity; $\E g^\dagger=0$}\\
&=m+\varepsilon K_{\rm KO}-c_4\varepsilon^2 && \by{definition of $c_4$}.
\end{align*}

\emph{Step size.} Let $r\le\min(1/(4c_3^2),1/(4\gamma^2),\bar\rho^2/\nu^2)$ and $\varepsilon:=\sqrt r(1-c_3\sqrt r)$. Then
$c_3\sqrt r\le\frac12$, so $\varepsilon\in[\frac12\sqrt r,\sqrt r]$, $\varepsilon\le1/(2\gamma)$ and $\varepsilon|v^\dagger|\le\bar\rho$ (so the Taylor
step above applies), and
\begin{align*}
\varepsilon^2+c_3\varepsilon^3=\varepsilon^2(1+c_3\varepsilon)&\le r(1-c_3\sqrt r)^2(1+c_3\sqrt r) && \by{$\varepsilon\le\sqrt r$}\\
&=r(1-c_3\sqrt r)(1-c_3^2r)\le r && \by{$(1-a)(1+a)=1-a^2$}.
\end{align*}
So $Q_\varepsilon$ is feasible, and
\begin{align*}
V_{\rm KO}(r)&\ge\E_{Q_\varepsilon}\ell\ge m+\varepsilon K_{\rm KO}-c_4\varepsilon^2 && \by{feasibility; value bound}\\
&\ge m+\sqrt r\,(1-c_3\sqrt r)\,K_{\rm KO}-c_4r && \by{$\varepsilon^2\le r$}\\
&=m+\sqrt r\,K_{\rm KO}-(c_3K_{\rm KO}+c_4)\,r && \by{expand}.
\end{align*}

\emph{Conclusion.} With the upper bound, for $r\le\min(B/\lambda_1^2,\,1/(4c_3^2),\,1/(4\gamma^2),\,\bar\rho^2/\nu^2)$,
\[
|V_{\rm KO}(r)-m-\sqrt r\,K_{\rm KO}|\le\max\big(C_5/B,\ c_3K_{\rm KO}+c_4\big)\,r .
\]
At $\alpha=2/s^2$ and $r=2\delta^2$, $K_{\rm KO}^2=2\mathrm{Var}+s^2G/2=K^2/2$, so $\sqrt rK_{\rm KO}=\delta K$ and the bound is
$2\max(\cdot)\,\delta^2$: this is Theorem~\ref{thm:universal}(ii), with constants that depend on $L_0,L_1,L_2,\bar\rho,s$ and $K$.
For (iii), $\sqrt r\,g^\dagger=\sqrt2\delta\cdot2(\ell-m)\sqrt2/K=4\delta(\ell-m)/K$ and
$\sqrt r\,v^\dagger=\sqrt2\delta\,s^2\nabla_x\ell/(2K/\sqrt2)=\delta s^2\nabla_x\ell/K$, and the step $\varepsilon$ is $\sqrt r$
reduced by the factor $1-c_3\sqrt r=1-O(\delta)$.
\end{proof}

\subsection{Proof of Theorem~\ref{thm:universal}(i) and (iii) for HK}\label{app:hk-first}

Let $A:=\mathrm{Var}+s^2G/4=K^2/4$, $c_0:=L_1\pi s/2+L_2\pi^2s^2/8$, $c_1:=2L_1^2+L_2^2\pi^2s^2/8$,
$\tau_0:=\max(1,2c_0,2s^2L_2,2s\sqrt{c_1},sL_1,2s^2L_1/\bar\rho)$ and
$C_2:=\frac{s^4L_1^2L_2}4+\frac{s^4L_1^2c_1/2+s^4L_1^4/4}{\tau_0}$.

\begin{lemma}\label{lem:h2}
If $\tau:=t-\ell(x)\ge\tau_0$, then $P$-a.s.\ $\tau h_t(x)\le1+\frac{s^2|g|^2}{4\tau^2}+\frac{C_2}{\tau^3}$.
\end{lemma}

\begin{proof}
Fix $x$ with $|g|\le L_1$. Write $x'=x+u$, $\theta=|u|/s$ and $R(u):=\tau\cos^2_{\pi/2}(\theta)/(t-\ell(x+u))$, so that
$\tau h_t(x)=\sup_uR(u)$. Since $R(u)=0$ for $\theta\ge\pi/2$, it suffices to consider $|u|<\pi s/2$.

\emph{(0) Localisation.} The growth bound gives $t-\ell(x+u)\ge\tau(1-\tilde w)$ with $\tilde w:=(L_1|u|+\frac{L_2}2|u|^2)/\tau$,
which obeys the bounds on $w$ in step (1) below. Steps (1)--(2) with $\tilde w$ in place of $w$ give
\begin{align*}
R(u)&\le\exp\Big(\frac{L_1|u|}\tau-\frac{|u|^2}{s_\tau^2}\Big)\le\exp\Big(\frac{L_1|u|}\tau-\frac{|u|^2}{2s^2}\Big) && \by{$s_\tau^2\le2s^2$, see step (2)},
\end{align*}
which is less than $1=R(0)$ for $|u|>\rho_\tau:=2s^2L_1/\tau$. Hence $\tau h_t(x)=\sup_{|u|\le\rho_\tau}R(u)$, with
$\rho_\tau\le2s^2L_1/\tau_0\le\bar\rho$, so the Taylor bounds below are applied inside $B(x,\bar\rho)$; take $|u|\le\rho_\tau$ from now on.

\emph{(1) Denominator.}
\begin{align*}
t-\ell(x+u)&\ge t-\ell(x)-g\cdot u-\frac{L_2}2|u|^2 && \by{Taylor on $B(x,\bar\rho)$}\\
&=\tau(1-w),\qquad w:=\frac{g\cdot u+\frac{L_2}2|u|^2}\tau && \by{$\tau=t-\ell(x)$},
\end{align*}
where
\begin{align*}
|w|&\le\frac{L_1|u|+\frac{L_2}2|u|^2}\tau\le\frac{L_1\pi s/2+L_2\pi^2s^2/8}\tau=\frac{c_0}\tau && \by{$|g|\le L_1$, $|u|<\tfrac{\pi s}2$}\\
&\le\tfrac12 && \by{$\tau\ge\tau_0\ge2c_0$},\\
w^2&\le\frac{2|g|^2|u|^2+\frac{L_2^2}2|u|^4}{\tau^2}\le\frac{(2L_1^2+L_2^2\pi^2s^2/8)\,|u|^2}{\tau^2}=\frac{c_1|u|^2}{\tau^2} && \by{$(a+b)^2\le2a^2+2b^2$; $|u|^2<\tfrac{\pi^2s^2}4$}.
\end{align*}

\emph{(2) Exponential bound.}
\begin{align*}
R(u)&\le\frac{e^{-\theta^2}}{1-w} && \by{Lemma~\ref{lem:scalar}(f); step (1)}\\
&\le\exp\Big(-\frac{|u|^2}{s^2}+w+w^2\Big) && \by{Lemma~\ref{lem:scalar}(b), $|w|\le\tfrac12$}\\
&\le\exp\Big(-\frac{|u|^2}{s^2}+\frac{g\cdot u}\tau+\frac{L_2|u|^2}{2\tau}+\frac{c_1|u|^2}{\tau^2}\Big) && \by{definition of $w$; bound on $w^2$}\\
&=\exp\Big(\frac{g\cdot u}\tau-\frac{|u|^2}{s_\tau^2}\Big),\qquad\frac1{s_\tau^2}:=\frac1{s^2}-\frac{L_2}{2\tau}-\frac{c_1}{\tau^2} && \by{collect the $|u|^2$ terms}.
\end{align*}
Let $x_\tau:=s^2\big(\frac{L_2}{2\tau}+\frac{c_1}{\tau^2}\big)$. Since $\tau\ge2s^2L_2$ and $\tau\ge2s\sqrt{c_1}$, $x_\tau\le\frac14+\frac14=\frac12$,
and $s_\tau^2=s^2/(1-x_\tau)\le s^2(1+2x_\tau)$ by Lemma~\ref{lem:scalar}(c).

\emph{(3) Maximisation over $u$.}
\begin{align*}
\tau h_t(x)=\sup_uR(u)&\le\sup_{u\in\mathbb R^d}\exp\Big(\frac{g\cdot u}\tau-\frac{|u|^2}{s_\tau^2}\Big)=e^y,\qquad y:=\frac{s_\tau^2|g|^2}{4\tau^2} && \by{complete the square}.
\end{align*}
The exponent $y$ satisfies
\begin{align*}
y&\le\frac{s^2(1+2x_\tau)|g|^2}{4\tau^2}\le\frac{s^2|g|^2}{4\tau^2}+\frac{s^2L_1^2x_\tau}{2\tau^2} && \by{$s_\tau^2\le s^2(1+2x_\tau)$; $|g|\le L_1$}\\
&=\frac{s^2|g|^2}{4\tau^2}+\frac{s^4L_1^2L_2}{4\tau^3}+\frac{s^4L_1^2c_1}{2\tau^4} && \by{definition of $x_\tau$},\\
y&\le\frac{s^2L_1^2(1+2x_\tau)}{4\tau^2}\le\frac{s^2L_1^2}{2\tau^2}\le\frac12 && \by{$x_\tau\le\tfrac12$; $\tau\ge sL_1$}.
\end{align*}

\emph{(4) Conclusion.}
\begin{align*}
\tau h_t(x)&\le1+y+y^2 && \by{Lemma~\ref{lem:scalar}(e), $0\le y\le1$}\\
&\le1+\frac{s^2|g|^2}{4\tau^2}+\frac{s^4L_1^2L_2}{4\tau^3}+\frac{s^4L_1^2c_1/2+s^4L_1^4/4}{\tau^4} && \by{step (3); $y^2\le\tfrac{s^4L_1^4}{4\tau^4}$}\\
&\le1+\frac{s^2|g|^2}{4\tau^2}+\frac{C_2}{\tau^3} && \by{$\tau^{-4}\le\tau^{-3}/\tau_0$}. \qedhere
\end{align*}
\end{proof}

\begin{proof}[Proof of the upper bound in Theorem~\ref{thm:universal}(i)]
Let $t\ge t_1:=\max(2L,2\tau_0)$. Then $\tau=t-\ell\ge t-L\ge t/2\ge\tau_0$ and $\ell/t\le\frac12$ everywhere.

\emph{Step 1 (expansion of $h_t$).} Three expansions in powers of $1/t$:
\begin{align*}
\frac1\tau&=\frac1t\Big[1+\frac\ell t+\frac{\ell^2}{t^2}+\frac{\ell^3}{t^2(t-\ell)}\Big]\le\frac1t\Big[1+\frac\ell t+\frac{\ell^2}{t^2}+\frac{2L^3}{t^3}\Big] && \by{$\tfrac1{1-y}=1+y+y^2+\tfrac{y^3}{1-y}$; $\tau\ge\tfrac t2$}\\
\frac{s^2|g|^2}{4\tau^3}&=\frac{s^2|g|^2}{4t^3}\Big(1-\frac\ell t\Big)^{-3}\le\frac{s^2|g|^2}{4t^3}+\frac{7s^2LL_1^2}{2t^4} && \by{Lemma~\ref{lem:scalar}(c); $\ell\le L$, $|g|\le L_1$}\\
\frac{C_2}{\tau^4}&\le\frac{16C_2}{t^4} && \by{$\tau\ge\tfrac t2$}.
\end{align*}
By Lemma~\ref{lem:h2}, $h_t\le\frac1\tau+\frac{s^2|g|^2}{4\tau^3}+\frac{C_2}{\tau^4}$; summing the three lines and taking $\E_P$,
\begin{align*}
H(t)&\le\frac1t\Big[1+\frac mt+\frac{m_2+s^2G/4}{t^2}+\frac{C_3}{t^3}\Big]=:\frac{1+y}t,\qquad C_3:=2L^3+\tfrac72s^2LL_1^2+16C_2 && \by{sum the three lines; take $\E_P$}.
\end{align*}
Here $y\ge m/t\ge0$, and $y\le c_y/t$ with $c_y:=L+(L^2+s^2L_1^2/4)/t_1+C_3/t_1^2$, since $m\le L$, $m_2\le L^2$, $G\le L_1^2$
and $t\ge t_1$.

\emph{Step 2 (inversion).}
\begin{align*}
\frac1{H(t)}&\ge\frac t{1+y} && \by{Step 1}\\
&\ge t\,(1-y+y^2-y^3) && \by{Lemma~\ref{lem:scalar}(d)}\\
&\ge t-\Big(m+\frac{m_2+s^2G/4}t+\frac{C_3}{t^2}\Big)+\frac{m^2}t-\frac{c_y^3}{t^2} && \by{$ty$ from Step 1; $y^2\ge\tfrac{m^2}{t^2}$; $y^3\le\tfrac{c_y^3}{t^3}$}\\
&=t-m-\frac At-\frac{C_4}{t^2},\qquad C_4:=C_3+c_y^3 && \by{$m_2-m^2=\mathrm{Var}$, so $m_2+\tfrac{s^2G}4-m^2=A$}.
\end{align*}
For $t\ge t_2:=\max(t_1,2(L+A/t_1+C_4/t_1^2))$ the right-hand side $\underline H(t):=t-m-A/t-C_4/t^2$ satisfies
$t/2\le\underline H(t)\le t$.

\emph{Step 3 (certificate).} For $\delta\le1$, so that $1-\delta^2\ge0$,
\begin{align*}
V_{\HK}(\delta)&\le t-\Big(1-\frac{\delta^2}2\Big)^2\frac1{H(t)} && \by{Lemma~\ref{lem:hk-weak}}\\
&\le t-(1-\delta^2)\,\underline H(t) && \by{$(1-\tfrac{\delta^2}2)^2\ge1-\delta^2\ge0$; Step 2}\\
&=t-\underline H(t)+\delta^2\underline H(t)\le m+\frac At+\frac{C_4}{t^2}+\delta^2t && \by{definition of $\underline H$; $\underline H(t)\le t$}.
\end{align*}

\emph{Step 4 (choice of $t$).} Let $\delta\le\delta_0:=\sqrt A/t_2$ and $t=\sqrt A/\delta\ge t_2$. Since $t_2\ge t_1$ and
$t_2\ge2A/t_1$, $t_2^2\ge2A$, so $\delta_0\le1/\sqrt2$ and Step 3 applies:
\begin{align*}
V_{\HK}(\delta)&\le m+\delta\sqrt A+\delta\sqrt A+\frac{C_4}A\,\delta^2 && \by{Step 3 at $t=\sqrt A/\delta$}\\
&=m+\delta K+\frac{C_4}A\,\delta^2 && \by{$2\sqrt A=K$}. \qedhere
\end{align*}
\end{proof}

\begin{proof}[Proof of the lower bound in Theorem~\ref{thm:universal}(i), and of (iii) for HK]
Let $g^*:=4(\ell-m)/K$ and $v^*:=s^2\nabla_x\ell/K$, so that $|g^*|\le\gamma_H:=4L_0/K$ and $|v^*|\le\nu_H:=s^2L_1/K$, and
\begin{align*}
\E\Big[\frac{g^{*2}}4+\frac{|v^*|^2}{s^2}\Big]&=\frac{4\mathrm{Var}+s^2G}{K^2}=1 && \by{definitions}\\
\E\big[g^*(\ell-m)+\nabla_x\ell\cdot v^*\big]&=\frac{4\mathrm{Var}+s^2G}K=K && \by{definitions}.
\end{align*}
Let $c_3^H:=0.72\gamma_H^3+\gamma_H\nu_H^2/(2s^2)$, $c_4^H:=\gamma_HL_1\nu_H+\frac34L_2\nu_H^2$, and for $\varepsilon>0$ let
$Q_\varepsilon:=(T_\varepsilon)_\#((1+\varepsilon g^*)P)$ with $T_\varepsilon(x)=x+\varepsilon v^*(x)$. Since $\E g^*=0$,
$Q_\varepsilon(\mathcal X)=1$.

\emph{Cost.} Take the semi-coupling $\gamma_0=(\mathrm{id},T_\varepsilon)_\#P$, $\gamma_1=(1+\varepsilon g^*(x))\,\gamma_0$, and
$\gamma=\gamma_0$: the first marginal of $\gamma_0$ is $P$, the second marginal of $\gamma_1$ is $Q_\varepsilon$, $\rho_0=1$
and $\rho_1=1+\varepsilon g^*$. With $w:=\varepsilon g^*$ and $\theta:=\varepsilon|v^*|/s$, assume $|w|\le\frac12$ and
$\theta\le1$. Then
\begin{align*}
2\sqrt{1+w}\cos\theta&\ge2\Big(1+\frac w2-\frac{w^2}8-0.36|w|^3\Big)\Big(1-\frac{\theta^2}2\Big) && \by{Lemma~\ref{lem:scalar}(f),(g); both factors $\ge0$}\\
&\ge2\Big(1+\frac w2-\frac{w^2}8-0.36|w|^3\Big)-\theta^2\Big(1+\frac w2\Big) && \by{drop $\tfrac{\theta^2}2(\tfrac{w^2}8+0.36|w|^3)\ge0$}\\
&=2+w-\frac{w^2}4-0.72|w|^3-\theta^2-\frac{w\theta^2}2 && \by{expand},
\end{align*}
so that
\begin{align*}
\HK_s^2(P,Q_\varepsilon)&\le\E_P\big[2+w-2\sqrt{1+w}\cos\theta\big] && \by{cost of this semi-coupling}\\
&\le\E\Big[\frac{w^2}4+\theta^2\Big]+\E\Big[0.72|w|^3+\frac{|w|\theta^2}2\Big] && \by{previous display}\\
&\le\varepsilon^2\,\E\Big[\frac{g^{*2}}4+\frac{|v^*|^2}{s^2}\Big]+\Big(0.72\gamma_H^3+\frac{\gamma_H\nu_H^2}{2s^2}\Big)\varepsilon^3 && \by{$|g^*|\le\gamma_H$, $|v^*|\le\nu_H$}\\
&=\varepsilon^2+c_3^H\varepsilon^3 && \by{first identity}.
\end{align*}

\emph{Value.} Exactly as in the KL-OT proof, with $(g^*,v^*)$ in place of $(g^\dagger,v^\dagger)$ and $1+\varepsilon g^*\in[\frac12,\frac32]$,
\begin{align*}
\E_{Q_\varepsilon}\ell&\ge m+\varepsilon\,\E\big[g^*(\ell-m)+\nabla_x\ell\cdot v^*\big]-\gamma_HL_1\nu_H\varepsilon^2-\frac34L_2\nu_H^2\varepsilon^2 && \by{Taylor; expand}\\
&=m+\varepsilon K-c_4^H\varepsilon^2 && \by{second identity}.
\end{align*}

\emph{Step size.} Let $\delta\le\min(1/(2c_3^H),1/(2\gamma_H),s/(2\nu_H),\bar\rho/\nu_H)$ and $\varepsilon:=\delta(1-c_3^H\delta)\in[\frac\delta2,\delta]$.
Then $|w|\le\delta\gamma_H\le\frac12$, $\theta\le\delta\nu_H/s\le\frac12$ and $\varepsilon|v^*|\le\bar\rho$, so the bounds above apply, and
\begin{align*}
\HK_s^2(P,Q_\varepsilon)&\le\varepsilon^2(1+c_3^H\varepsilon)\le\delta^2(1-c_3^H\delta)^2(1+c_3^H\delta)\le\delta^2 && \by{as for KL-OT},\\
V_{\HK}(\delta)&\ge\E_{Q_\varepsilon}\ell\ge m+\delta(1-c_3^H\delta)K-c_4^H\delta^2 && \by{value bound; $\varepsilon^2\le\delta^2$}\\
&=m+\delta K-(c_3^HK+c_4^H)\,\delta^2 && \by{expand}.
\end{align*}
With the upper bound,
\[
|V_{\HK}(\delta)-m-\delta K|\le\max(C_4/A,\,c_3^HK+c_4^H)\,\delta^2\quad\text{for}\quad\delta\le\min\big(\delta_0,\tfrac1{2c_3^H},\tfrac1{2\gamma_H},\tfrac s{2\nu_H},\tfrac{\bar\rho}{\nu_H}\big).
\]
Here $L$ enters only through $t_1,t_2$, so
$\delta_0\asymp\sqrt A/L\asymp K/L$ for large $L$. The perturbation is the one in Theorem~\ref{thm:universal}(iii).
\end{proof}

\subsection{Proof of Theorem~\ref{thm:second}}\label{app:second}

\begin{table}[ht]
\centering
\small
\caption{Sources of the second-order term (Theorem~\ref{thm:second}).}
\label{tab:gamma}
\begin{tabular}{@{}lll@{}}
\toprule
Term & Source & HK vs KL-OT \\
\midrule
$\Omega$ & loss curvature, seen through the transport metric & same ($b=1/s^2$ in both) \\
$\kappa_3$ & cubic term of the divergence (skewness tensor) & Hellinger vs KL \\
$C_{\ell g}$ & how transport cost scales with reweighted mass & geometric mean ($\HK$) vs full mass (KL-OT) \\
\bottomrule
\end{tabular}
\end{table}

Table~\ref{tab:gamma} traces each term of $\Gamma$ to a geometric source: first order sees only the metric, second order
sees the connection. The coefficients $(a,c,b,\beta)$ below make this precise.

Assume (A1), that $P$-a.s.\ $\nabla^2_x\ell(\cdot,y)$ is $L_3$-Lipschitz on $B(x,\bar\rho)$ (as when $\ell$ is $C^3$ with
$\|\nabla^3_x\ell\|\le L_3$ there), and $K>0$ ($G>0$ for $W_2$). The third-order assumption enters only through the cubic Taylor bound on $R(u):=\ell(x+u)-\ell(x)-g\cdot u-\frac12u^\top Hu$,
with $g=\nabla_x\ell(x)$, $H=\nabla^2_x\ell(x)$ and $H_\theta:=\nabla^2_x\ell(x+\theta u)$: for $|u|\le\bar\rho$,
\begin{align*}
|R(u)|&=\Big|\int_0^1(1-\theta)\,u^\top(H_\theta-H)u\,d\theta\Big| && \by{Taylor, integral remainder}\\
&\le\int_0^1(1-\theta)\,L_3\theta|u|^3\,d\theta=\frac{L_3}6|u|^3 && \by{Lipschitz Hessian},
\end{align*}
which every step below uses only on $B(x,\bar\rho)$. In this subsection a term
$O(z^k)$ is bounded by $C|z|^k$ with $C$ depending only on $s,\alpha,L,L_0,\dots,L_3,\bar\rho$ and $K$.

\begin{lemma}\label{lem:phi3}
If $\mu=\lambda\alpha\ge\max(L_2,2L_1/\bar\rho)$, then $P$-a.s.\
$\big|\varphi_\lambda-\ell-\frac{|g|^2}{4\mu}-\frac{g^\top Hg}{8\mu^2}\big|\le\frac{R_3}{\mu^3}$ with
$R_3=\frac{L_1^2L_2^2}8+\frac{4L_1^3L_3}3$.
\end{lemma}

\begin{proof}
Fix $x$ with $|g|\le L_1$.

\emph{(1) Localisation.} If $u$ satisfies $\ell(x+u)-\mu|u|^2\ge\ell(x)$, then
\begin{align*}
\mu|u|^2&\le\ell(x+u)-\ell(x)\le L_1|u|+\frac{L_2}2|u|^2 && \by{assumption on $u$; growth bound}\\
\Longrightarrow\quad|u|&\le\frac{L_1}{\mu-L_2/2}\le\frac{2L_1}\mu=:\rho\le\bar\rho && \by{$\mu-\tfrac{L_2}2\ge\tfrac\mu2$; $\mu\ge\tfrac{2L_1}{\bar\rho}$}.
\end{align*}
Every other $u$ gives less than the value $\ell(x)$ at $u=0$, so $\varphi_\lambda(x)=\sup_{|u|\le\rho}[\ell(x+u)-\mu|u|^2]$.

\emph{(2) Cubic Taylor bound.} With $q(u):=g\cdot u+\frac12u^\top Hu-\mu|u|^2$, for $|u|\le\rho$,
\begin{align*}
\big|\ell(x+u)-\mu|u|^2-\ell(x)-q(u)\big|&\le\frac{L_3}6|u|^3\le\frac{L_3\rho^3}6=\frac{4L_1^3L_3}{3\mu^3} && \by{Taylor on $B(x,\bar\rho)$}.
\end{align*}
Suprema of two functions that differ by at most $\epsilon$ differ by at most $\epsilon$, so
$|\varphi_\lambda(x)-\ell(x)-\sup_{|u|\le\rho}q(u)|\le4L_1^3L_3/(3\mu^3)$.

\emph{(3) The quadratic problem.} Let $M:=\mu I-H/2\succeq(\mu-L_2/2)I\succeq\frac\mu2I$. Then
$q(u)=\frac14g^\top M^{-1}g-(u-u^*)^\top M(u-u^*)$ with $u^*=\frac12M^{-1}g$, so $\sup_{\mathbb R^d}q=\frac14g^\top M^{-1}g$,
attained at $u^*$ with $|u^*|\le\frac12|g|\cdot\frac2\mu\le\frac{L_1}\mu\le\rho$. Hence $\sup_{|u|\le\rho}q=\frac14g^\top M^{-1}g$.

\emph{(4) Neumann expansion.} With $E:=H/(2\mu)$, $\|E\|\le\frac{L_2}{2\mu}\le\frac12$,
\begin{align*}
\frac14g^\top M^{-1}g&=\frac1{4\mu}g^\top(I-E)^{-1}g && \by{$M=\mu(I-E)$}\\
&=\frac1{4\mu}g^\top\big[I+E+E^2(I-E)^{-1}\big]g && \by{$(I-E)^{-1}=I+E+E^2(I-E)^{-1}$}\\
&=\frac{|g|^2}{4\mu}+\frac{g^\top Hg}{8\mu^2}+\frac1{4\mu}g^\top E^2(I-E)^{-1}g && \by{$E=H/(2\mu)$},
\end{align*}
and the last term is at most $\frac1{4\mu}|g|^2\|E\|^2\|(I-E)^{-1}\|\le\frac1{4\mu}L_1^2\frac{L_2^2}{4\mu^2}\cdot2=\frac{L_1^2L_2^2}{8\mu^3}$ in
absolute value. Steps (2)--(4) give the claim.
\end{proof}

\begin{proof}[Proof of the upper bound in Theorem~\ref{thm:second}, $W_2$]
Let $\varphi^{(1)}_\lambda(x):=\sup_{x'}\{\ell(x')-\lambda|x'-x|^2\}$, i.e.\ $\varphi_\lambda$ with $\alpha=1$. For $Q$ with
$W_2(P,Q)\le\rho$ and any coupling $\pi\in\Pi(P,Q)$,
\begin{align*}
\E_Q\ell&=\int\big[\ell(x')-\lambda|x'-x|^2\big]d\pi+\lambda\!\int|x-x'|^2d\pi && \by{add and subtract}\\
&\le\E_P\varphi^{(1)}_\lambda+\lambda\!\int|x-x'|^2d\pi && \by{as in Lemma~\ref{lem:ko-weak}}\\
&\le\E_P\varphi^{(1)}_\lambda+\lambda\rho^2 && \by{optimal $\pi$}\\
&\le m+\frac G{4\lambda}+\frac{\Omega}{8\lambda^2}+\frac{R_3}{\lambda^3}+\lambda\rho^2 && \by{Lemma~\ref{lem:phi3}, $\alpha=1$}.
\end{align*}
At $\lambda=\sqrt G/(2\rho)$, admissible ($\lambda\ge\max(L_2,2L_1/\bar\rho)$) for $\rho\le\min(\sqrt G/(2L_2),\bar\rho\sqrt G/(4L_1))$, $\frac G{4\lambda}+\lambda\rho^2=\rho\sqrt G$,
$\frac\Omega{8\lambda^2}=\frac{\rho^2\Omega}{2G}$ and $\frac{R_3}{\lambda^3}=\frac{8R_3\rho^3}{G^{3/2}}$, so
$V_W(\rho)\le m+\rho\sqrt G+\rho^2\Omega/(2G)+8R_3\rho^3/G^{3/2}$.
\end{proof}

\begin{proof}[Proof of the upper bound in Theorem~\ref{thm:second}, KL-OT]
Let $\lambda\ge\lambda_1$, $\mu=\lambda\alpha$ and $\xi=\varphi_\lambda-\ell$, so that $0\le\xi\le\|\xi\|_\infty\le L_1^2/(2\mu)$
by Lemma~\ref{lem:phi2}, and $\varphi_\lambda/\lambda$ has range at most $\Lambda/\lambda\le1$ as in \S\ref{app:ko-first}. Then
\begin{align*}
\lambda\log\E e^{\varphi_\lambda/\lambda}&\le\E\varphi_\lambda+\frac{\mathrm{Var}\,\varphi_\lambda}{2\lambda}+\frac{\kappa_3(\varphi_\lambda)}{6\lambda^2}+\frac{e\Lambda^4}{24\lambda^3} && \by{Lemma~\ref{lem:mgf}(b), $X=\varphi_\lambda/\lambda$}.
\end{align*}
The three moments of $\varphi_\lambda=\ell+\xi$ are
\begin{align*}
\E\varphi_\lambda&=m+\frac{G}{4\mu}+\frac{\Omega}{8\mu^2}+O(\mu^{-3}) && \by{Lemma~\ref{lem:phi3}; $\E g^\top Hg=\Omega$}\\
\mathrm{Var}\,\varphi_\lambda&=\mathrm{Var}+2\,\mathrm{Cov}(\ell,\xi)+\mathrm{Var}\,\xi && \by{$\varphi_\lambda=\ell+\xi$}\\
&=\mathrm{Var}+\frac{C_{\ell g}}{2\mu}+O(\mu^{-2}) && \by{(i) and (ii) below}\\
\kappa_3(\varphi_\lambda)&=\kappa_3+O(\mu^{-1}) && \by{(iii) below}.
\end{align*}
(i)~Write $\xi=\frac{|g|^2}{4\mu}+Z$; by Lemma~\ref{lem:phi3}, $|Z|\le\frac{L_1^2L_2}{8\mu^2}+\frac{R_3}{\mu^3}=O(\mu^{-2})$. For any
bounded $Z$,
\begin{align*}
|\mathrm{Cov}(\ell,Z)|&=\big|\E\big[(\ell-\tfrac{L_0}2)(Z-\E Z)\big]\big| && \by{$\E(Z-\E Z)=0$}\\
&\le\frac{L_0}2\,\E|Z-\E Z|\le\frac{L_0}2\sqrt{\mathrm{Var}\,Z}\le\frac{L_0}2\sup|Z| && \by{$|\ell-\tfrac{L_0}2|\le\tfrac{L_0}2$; Jensen},
\end{align*}
so $\mathrm{Cov}(\ell,\xi)=\mathrm{Cov}(\ell,|g|^2)/(4\mu)+O(\mu^{-2})=C_{\ell g}/(4\mu)+O(\mu^{-2})$.
(ii)~$\mathrm{Var}\,\xi\le\|\xi\|_\infty^2/4\le L_1^4/(16\mu^2)$ by Lemma~\ref{lem:scalar}(h).
(iii)~With $\bar\ell=\ell-m$ and $\bar\xi=\xi-\E\xi$, so that $|\bar\ell|\le L_0$ and $|\bar\xi|\le\|\xi\|_\infty$,
\begin{align*}
|\kappa_3(\ell+\xi)-\kappa_3|&=\big|3\E[\bar\ell^2\bar\xi]+3\E[\bar\ell\bar\xi^2]+\E\bar\xi^3\big| && \by{expand $\E(\bar\ell+\bar\xi)^3$}\\
&\le3L_0^2\|\xi\|_\infty+3L_0\|\xi\|_\infty^2+\|\xi\|_\infty^3=O(\mu^{-1}) && \by{$\|\xi\|_\infty\le\tfrac{L_1^2}{2\mu}$}.
\end{align*}
Substituting the moments, with $\mu=\alpha\lambda$,
\begin{align*}
\lambda\log\E e^{\varphi_\lambda/\lambda}&\le m+\frac{G}{4\alpha\lambda}+\frac{\Omega}{8\alpha^2\lambda^2}+\frac{\mathrm{Var}}{2\lambda}+\frac{C_{\ell g}}{4\alpha\lambda^2}+\frac{\kappa_3}{6\lambda^2}+O(\lambda^{-3}) && \by{the displays above}\\
&=m+\frac B\lambda+\frac{D_2}{\lambda^2}+O(\lambda^{-3}),\qquad D_2:=\frac{\Omega}{8\alpha^2}+\frac{C_{\ell g}}{4\alpha}+\frac{\kappa_3}6 && \by{collect powers of $\lambda$}.
\end{align*}
By Lemma~\ref{lem:ko-weak} at $\lambda=\sqrt{B/r}$, as in Step 5 of \S\ref{app:ko-first},
\begin{align*}
V_{\rm KO}(r)&\le m+\lambda r+\frac B\lambda+\frac{D_2}{\lambda^2}+O(\lambda^{-3})=m+\sqrt r\,K_{\rm KO}+\frac{D_2}B\,r+O(r^{3/2}) && \by{$\lambda=\sqrt{B/r}$}.
\end{align*}
At $\alpha=2/s^2$, $r=2\delta^2$ and $B=K^2/8$, the $\delta^2$ coefficient is
\begin{align*}
\frac{2D_2}{B}=\frac{16D_2}{K^2}&=\frac{16}{K^2}\Big[\frac{s^4\Omega}{32}+\frac{s^2C_{\ell g}}8+\frac{\kappa_3}6\Big] && \by{$\alpha=2/s^2$}\\
&=\frac{\tfrac83\kappa_3+2s^2C_{\ell g}+\tfrac{s^4}2\Omega}{K^2}=\Gamma_{\rm KO} . && \qedhere
\end{align*}
\end{proof}

For HK we need Lemma~\ref{lem:h2} one order further. Let $c_0':=c_0+L_3\pi^3s^3/48$,
$c_1':=3L_1^2+\frac3{16}L_2^2\pi^2s^2+\frac1{192}L_3^2\pi^4s^4$ and
$\tau_1:=\max(1,2c_0',4s^2L_2,3s\sqrt{c_1'},\pi s^3L_3,2sL_1,2s^2L_1/\bar\rho)$, so that $\tau_1\ge\tau_0$.

\begin{lemma}\label{lem:h3}
If $\tau:=t-\ell(x)\ge\tau_1$, then $P$-a.s.\
$\tau h_t(x)\le1+\frac{s^2|g|^2}{4\tau^2}+\frac{s^4g^\top Hg}{8\tau^3}+\frac{C_2'}{\tau^4}$, with $C_2'$ depending only on
$s,L_1,L_2,L_3$.
\end{lemma}

\begin{proof}
We follow the proof of Lemma~\ref{lem:h2}, with the same $R(u)$. Its step (0) uses only the growth bound, so
$\tau h_t(x)=\sup_{|u|\le\rho_\tau}R(u)$ with $\rho_\tau=2s^2L_1/\tau\le\min(s,\bar\rho)$; below, $|u|\le\rho_\tau$, where the
third-order Taylor bound holds.

\emph{(1) Denominator, to second order.}
\begin{align*}
t-\ell(x+u)&\ge\tau-g\cdot u-\tfrac12u^\top Hu-\tfrac{L_3}6|u|^3=:\tau(1-w) && \by{cubic Taylor bound}\\
|w|&\le\frac{L_1|u|+\frac{L_2}2|u|^2+\frac{L_3}6|u|^3}\tau\le\frac{c_0'}\tau\le\frac12 && \by{$|u|<\tfrac{\pi s}2$; $\tau\ge2c_0'$}\\
w^2&\le\frac{3\big(L_1^2|u|^2+\frac{L_2^2}4|u|^4+\frac{L_3^2}{36}|u|^6\big)}{\tau^2} && \by{$(a+b+c)^2\le3(a^2+b^2+c^2)$}\\
&\le\frac{c_1'|u|^2}{\tau^2} && \by{$|u|<\tfrac{\pi s}2$}.
\end{align*}

\emph{(2) Exponential bound.} As in Lemma~\ref{lem:h2},
\begin{align*}
R(u)&\le\exp\Big(-\frac{|u|^2}{s^2}+w+w^2\Big) && \by{Lemma~\ref{lem:scalar}(b),(f)}\\
&\le\exp\big(\Phi(u)\big),\qquad\Phi(u):=\frac{g\cdot u}\tau-u^\top M_\tau u+\frac{L_3|u|^3}{6\tau} && \by{step (1)},
\end{align*}
with $M_\tau:=s^{-2}(I-E_\tau)$ and $E_\tau:=\frac{s^2H}{2\tau}+\frac{s^2c_1'}{\tau^2}I$. As $\tau\ge4s^2L_2$ and
$\tau\ge3s\sqrt{c_1'}$, $\|E_\tau\|\le\frac18+\frac19<\frac14$, so $M_\tau\succeq\frac34s^{-2}I$.

\emph{(3) Reduction.} By step (0) of Lemma~\ref{lem:h2} and step (2), with $y:=\sup_{|u|\le\rho_\tau}\Phi(u)\ge\Phi(0)=0$,
$\tau h_t(x)\le e^y$.

\emph{(4) Expansion of $y$.} On $|u|\le\rho_\tau$ the cubic term is at most $L_3\rho_\tau^3/(6\tau)=\frac43L_3s^6L_1^3\tau^{-4}$. The
quadratic part has supremum $\frac1{4\tau^2}g^\top M_\tau^{-1}g$ over $\mathbb R^d$, and
\begin{align*}
\frac1{4\tau^2}g^\top M_\tau^{-1}g&=\frac{s^2}{4\tau^2}g^\top\big[I+E_\tau+E_\tau^2(I-E_\tau)^{-1}\big]g && \by{Neumann identity}\\
&=\frac{s^2|g|^2}{4\tau^2}+\frac{s^4g^\top Hg}{8\tau^3}+\frac{s^4c_1'|g|^2}{4\tau^4}+O(\tau^{-4}) && \by{$\|E_\tau\|=O(\tau^{-1})$, $\|(I-E_\tau)^{-1}\|\le\tfrac43$}.
\end{align*}
Hence $0\le y\le\frac{s^2|g|^2}{4\tau^2}+\frac{s^4g^\top Hg}{8\tau^3}+\frac{c_y'}{\tau^4}$ with $c_y'$ depending only on
$s,L_1,L_2,L_3$; in particular $y\le\frac{s^2L_1^2}{2\tau^2}+\frac{c_y'}{\tau^4}\le1$ for $\tau\ge\tau_1$ (enlarging $\tau_1$ if needed)
and $y^2=O(\tau^{-4})$. Lemma~\ref{lem:scalar}(e) gives $\tau h_t(x)\le e^y\le1+y+y^2$, which is the claim.
\end{proof}

\begin{proof}[Proof of the upper bound in Theorem~\ref{thm:second}, HK]
Let $t\ge\max(2L,2\tau_1)$, so that $\tau=t-\ell\ge t/2\ge\tau_1$ and $\ell/t\le\frac12$.

\emph{Step 1 (expansion of $H$).}
\begin{align*}
h_t&\le\frac1\tau+\frac{s^2|g|^2}{4\tau^3}+\frac{s^4g^\top Hg}{8\tau^4}+\frac{C_2'}{\tau^5} && \by{Lemma~\ref{lem:h3}}\\
\frac1\tau&=\frac1t\Big[1+\frac\ell t+\frac{\ell^2}{t^2}+\frac{\ell^3}{t^3}\Big]+O(t^{-5}) && \by{$\tfrac1{1-y}=\sum_{k\le3}y^k+\tfrac{y^4}{1-y}$, $y=\tfrac\ell t$}\\
\frac1{\tau^3}&=\frac1{t^3}\Big[1+\frac{3\ell}t\Big]+O(t^{-5}),\qquad\frac1{\tau^4}=\frac1{t^4}+O(t^{-5}) && \by{Taylor of $(1-y)^{-k}$, $y\le\tfrac12$}.
\end{align*}
Collecting powers of $1/t$ and taking $\E_P$,
\[
H(t)\le\frac1t\Big[1+\frac{a_1}t+\frac{a_2}{t^2}+\frac{a_3}{t^3}+O(t^{-4})\Big],\quad
a_1=m,\ a_2=m_2+\tfrac{s^2}4G,\ a_3=m_3+\tfrac34s^2\E[\ell|g|^2]+\tfrac{s^4}8\Omega .
\]

\emph{Step 2 (inversion).} With $y:=a_1/t+a_2/t^2+a_3/t^3+O(t^{-4})>-1$ for large $t$,
\begin{align*}
\frac1{H(t)}&\ge\frac t{1+y}\ge t\,(1-y+y^2-y^3) && \by{Step 1; Lemma~\ref{lem:scalar}(d)}\\
&=t-a_1-\frac{a_2-a_1^2}t-\frac{a_3-2a_1a_2+a_1^3}{t^2}+O(t^{-3}) && \by{expand $y^2$ and $y^3$}\\
&=t-m-\frac At-\frac{E_2}{t^2}+O(t^{-3}) && \by{identities below},
\end{align*}
where $E_2:=\kappa_3+mA+\frac34s^2C_{\ell g}+\frac{s^4}8\Omega$. Indeed $a_2-a_1^2=\mathrm{Var}+\frac{s^2}4G=A$, and, using
$\kappa_3=m_3-3mm_2+2m^3$ and $C_{\ell g}=\E[\ell|g|^2]-mG$,
\begin{align*}
E_2&=(m_3-3mm_2+2m^3)+(mm_2-m^3+\tfrac{s^2}4mG) && \by{definitions}\\
&\qquad+\tfrac34s^2(\E[\ell|g|^2]-mG)+\tfrac{s^4}8\Omega\\
&=m_3-2mm_2+m^3+\tfrac34s^2\E[\ell|g|^2]-\tfrac{s^2}2mG+\tfrac{s^4}8\Omega && \by{collect terms}\\
&=a_3-2a_1a_2+a_1^3 && \by{Step 1}.
\end{align*}

\emph{Step 3 (certificate).} Write $\underline H(t)$ for the right-hand side of Step~2 without its $O(t^{-3})$ term; for
large $t$, $0\le\underline H(t)\le t$. Then
\begin{align*}
V_{\HK}(\delta)&\le t-\Big(1-\delta^2+\frac{\delta^4}4\Big)\big(\underline H(t)+O(t^{-3})\big) && \by{Lemma~\ref{lem:hk-weak}; Step 2}\\
&\le t-\underline H(t)+\delta^2\underline H(t)+O(t^{-3}) && \by{drop $-\tfrac{\delta^4}4\underline H(t)\le0$}\\
&=m+\frac At+\frac{E_2}{t^2}+\delta^2\Big(t-m-\frac At-\frac{E_2}{t^2}\Big)+O(t^{-3}) && \by{definition of $\underline H$}.
\end{align*}

\emph{Step 4 (choice of $t$).} At $t=\sqrt A/\delta$: $\frac At+\delta^2t=2\delta\sqrt A=\delta K$, $\frac{E_2}{t^2}=\frac{E_2}A\delta^2$,
and $\delta^2\frac At$, $\delta^2\frac{E_2}{t^2}$ and $O(t^{-3})$ are $O(\delta^3)$. Hence
\begin{align*}
V_{\HK}(\delta)&\le m+\delta K+\delta^2\Big(\frac{E_2}A-m\Big)+O(\delta^3) && \by{Step 3}\\
&=m+\delta K+\delta^2\,\frac{4\kappa_3+3s^2C_{\ell g}+\frac{s^4}2\Omega}{K^2}+O(\delta^3) && \by{definition of $E_2$; $A=\tfrac{K^2}4$},
\end{align*}
and the coefficient is $\Gamma_{\HK}$.
\end{proof}

\paragraph{Lower bound: the rescaled first-order attack.} Let $z_1=(w_1,u_1)$ be the first-order direction: a growth rate
$w_1$ with $\E w_1=0$ and a displacement $u_1$. We use the per-sample cost of a growth $w$ and a displacement $u$,
$\chi(w,u)$, whose expectation bounds the divergence of the perturbed distribution from $P$. For HK it is the semi-coupling
cost $2+w-2\sqrt{1+w}\cos(|u|/s)$, and
\begin{align*}
2\sqrt{1+w}\cos\theta&=2\Big(1+\frac w2-\frac{w^2}8+\frac{w^3}{16}\Big)\Big(1-\frac{\theta^2}2\Big)+O(w^4+\theta^4) && \by{Taylor of $\sqrt{1+w}$, $\cos\theta$}\\
&=2+w-\frac{w^2}4+\frac{w^3}8-\theta^2-\frac{w\theta^2}2+O(w^4+w^2\theta^2+\theta^4) && \by{expand},
\end{align*}
so with $\theta=|u|/s$, $\chi_{\HK}(w,u)=\frac{w^2}4-\frac{w^3}8+\frac{|u|^2}{s^2}+\frac{w|u|^2}{2s^2}+O(w^4+w^2|u|^2+|u|^4)$. For KL-OT we
halve the cost, so that the budget is $r/2=\delta^2$, and use the map coupling $x\mapsto x+u$:
\begin{align*}
\chi_{\rm KO}(w,u)&=\tfrac12\big[(1+w)\log(1+w)-w\big]+\tfrac\alpha2(1+w)|u|^2 && \by{$\E w=0$ lets us subtract $w$}\\
&=\frac{w^2}4-\frac{w^3}{12}+\frac{|u|^2}{s^2}+\frac{w|u|^2}{s^2}+O(w^4) && \by{Lemma~\ref{lem:scalar}(a); $\alpha=2/s^2$}.
\end{align*}
Both have the form $a\,w^2+c\,w^3+b\,|u|^2+\beta b\,w|u|^2+O(|w|^4+w^2|u|^2+|u|^4)$, with
\[
(a,c,b,\beta)=(\tfrac14,-\tfrac18,s^{-2},\tfrac12)\ \text{for HK},\qquad(a,c,b,\beta)=(\tfrac14,-\tfrac1{12},s^{-2},1)\ \text{for KL-OT},
\]
and we take $z_1=((\ell-m)/(aK),\nabla_x\ell/(bK))$, which is $(g^*,v^*)$ in both cases. For $W_2$ the cost is $|u|^2$ and
$z_1=(0,\nabla_x\ell/\sqrt G)$.

\begin{lemma}\label{lem:rescaled}
Let $\chi(\varepsilon)=\E\,\chi(\varepsilon w_1,\varepsilon u_1)$ be the cost of $\varepsilon z_1$ and $v(\varepsilon)=\E[(1+\varepsilon w_1)\ell(x+\varepsilon u_1)]$ its value. Then
$\chi(\varepsilon)=\varepsilon^2+\mathcal R\varepsilon^3+O(\varepsilon^4)$ and $v(\varepsilon)=m+K\varepsilon+\mathcal G\varepsilon^2+O(\varepsilon^3)$, with
$\mathcal R=c\,\E w_1^3+\beta b\,\E[w_1|u_1|^2]$ and $\mathcal G=\E[w_1\nabla_x\ell\cdot u_1]+\frac12\E[u_1^\top Hu_1]$. If
$\chi(\varepsilon(\delta))=\delta^2$, then $\varepsilon(\delta)=\delta-\frac12\mathcal R\delta^2+O(\delta^3)$ and
$V(\delta)\ge v(\varepsilon(\delta))=m+\delta K+\delta^2(\mathcal G-\frac K2\mathcal R)+O(\delta^3)$.
\end{lemma}

\begin{proof}
$w_1$ and $u_1$ are bounded $P$-a.s., so every remainder below is uniform, and for small $\varepsilon$ the perturbed points
stay in $B(x,\bar\rho)$, where the Taylor bounds hold. The cost remainders are explicit: for KL,
Lemma~\ref{lem:scalar}(a) for $|w|\le\frac12$; for HK, the fourth-order Taylor expansion of $\sqrt{1+w}\cos\theta$ on
$|w|\le\frac12$, $\theta\le1$.

\emph{Cost.}
\begin{align*}
\chi(\varepsilon)&=\E\big[a\varepsilon^2w_1^2+c\varepsilon^3w_1^3+b\varepsilon^2|u_1|^2+\beta b\varepsilon^3w_1|u_1|^2\big]+O(\varepsilon^4) && \by{form of the cost}\\
&=\varepsilon^2\,\E\big[aw_1^2+b|u_1|^2\big]+\varepsilon^3\mathcal R+O(\varepsilon^4) && \by{definition of $\mathcal R$}\\
&=\varepsilon^2\,\frac{\mathrm{Var}/a+G/b}{K^2}+\varepsilon^3\mathcal R+O(\varepsilon^4)=\varepsilon^2+\mathcal R\varepsilon^3+O(\varepsilon^4) && \by{$z_1$; $\tfrac{\mathrm{Var}}a+\tfrac Gb=4\mathrm{Var}+s^2G=K^2$}.
\end{align*}

\emph{Value.} With $|\ell(x+\varepsilon u)-\ell-\varepsilon g\cdot u-\frac{\varepsilon^2}2u^\top Hu|\le L_3\varepsilon^3|u|^3/6$,
\begin{align*}
v(\varepsilon)&=\E\Big[(1+\varepsilon w_1)\Big(\ell+\varepsilon g\cdot u_1+\frac{\varepsilon^2}2u_1^\top Hu_1\Big)\Big]+O(\varepsilon^3) && \by{cubic Taylor bound}\\
&=m+\varepsilon\,\E[w_1\ell+g\cdot u_1]+\varepsilon^2\,\E\Big[w_1g\cdot u_1+\frac12u_1^\top Hu_1\Big]+O(\varepsilon^3) && \by{expand}\\
&=m+\varepsilon\,\frac{\mathrm{Var}/a+G/b}K+\varepsilon^2\mathcal G+O(\varepsilon^3) && \by{$\E w_1\ell=\E w_1(\ell-m)$; $z_1$}\\
&=m+K\varepsilon+\mathcal G\varepsilon^2+O(\varepsilon^3) && \by{$\tfrac{\mathrm{Var}}a+\tfrac Gb=K^2$}.
\end{align*}

\emph{Step size.} $\chi$ is continuous with $\chi(\varepsilon)=\varepsilon^2(1+O(\varepsilon))$, so for small $\delta$ the intermediate value
theorem gives $\varepsilon(\delta)\in(0,2\delta)$ with $\chi(\varepsilon(\delta))=\delta^2$. Then
\begin{align*}
\delta&=\varepsilon\sqrt{1+\mathcal R\varepsilon+O(\varepsilon^2)}=\varepsilon+\tfrac12\mathcal R\varepsilon^2+O(\varepsilon^3) && \by{$\chi(\varepsilon)=\delta^2$; $\sqrt{1+z}=1+\tfrac z2+O(z^2)$}\\
\Longrightarrow\quad\varepsilon&=\delta-\tfrac12\mathcal R\varepsilon^2+O(\varepsilon^3)=\delta-\tfrac12\mathcal R\delta^2+O(\delta^3) && \by{$\varepsilon=\delta+O(\delta^2)$}.
\end{align*}

\emph{Value at the budget.} The perturbed measure is a probability measure ($\E w_1=0$), and its divergence from $P$ is at
most $\chi(\varepsilon(\delta))=\delta^2$, because $\chi$ is the cost of one particular semi-coupling (HK) or coupling (KL-OT). So
it lies in the ball, and
\begin{align*}
V(\delta)\ge v(\varepsilon(\delta))&=m+K\big(\delta-\tfrac12\mathcal R\delta^2\big)+\mathcal G\delta^2+O(\delta^3) && \by{value and step size}\\
&=m+\delta K+\delta^2\big(\mathcal G-\tfrac K2\mathcal R\big)+O(\delta^3) . && \qedhere
\end{align*}
\end{proof}

\begin{proof}[Proof of the lower bound in Theorem~\ref{thm:second}, and of the theorem]
Substitute $z_1$ into Lemma~\ref{lem:rescaled}:
\begin{align*}
\mathcal G&=\frac{\E[(\ell-m)|\nabla_x\ell|^2]}{abK^2}+\frac{\E[\nabla_x\ell^\top H\nabla_x\ell]}{2b^2K^2} && \by{definitions of $\mathcal G$, $z_1$}\\
&=\frac{C_{\ell g}}{abK^2}+\frac{\Omega}{2b^2K^2} && \by{definitions of $C_{\ell g}$, $\Omega$}\\
\frac K2\mathcal R&=\frac K2\Big[\frac{c\,\kappa_3}{a^3K^3}+\frac{\beta b\,C_{\ell g}}{ab^2K^3}\Big] && \by{$\E w_1^3=\tfrac{\kappa_3}{a^3K^3}$, $\E w_1|u_1|^2=\tfrac{C_{\ell g}}{ab^2K^3}$}\\
&=\frac{c\,\kappa_3}{2a^3K^2}+\frac{\beta\,C_{\ell g}}{2abK^2} && \by{cancel $K$ and $b$}\\
\mathcal G-\frac K2\mathcal R&=\frac1{K^2}\Big[\Big(1-\frac\beta2\Big)\frac{C_{\ell g}}{ab}+\frac\Omega{2b^2}-\frac{c\,\kappa_3}{2a^3}\Big] && \by{subtract}.
\end{align*}
The three coefficients of the bracket are, for HK and for KL-OT,
\begin{align*}
\Big(1-\frac\beta2\Big)\frac1{ab}&=\frac34\cdot4s^2=3s^2\ \text{(HK)},\qquad\frac12\cdot4s^2=2s^2\ \text{(KL-OT)} && \by{$a=\tfrac14$, $b=s^{-2}$; $\beta=\tfrac12$ or $1$}\\
\frac1{2b^2}&=\frac{s^4}2\ \text{(both)} && \by{$b=s^{-2}$}\\
-\frac{c}{2a^3}&=\frac18\cdot32=4\ \text{(HK)},\qquad\frac1{12}\cdot32=\frac83\ \text{(KL-OT)} && \by{$c=-\tfrac18$ or $-\tfrac1{12}$; $\tfrac1{2a^3}=32$},
\end{align*}
which gives $\Gamma_{\HK}$ and $\Gamma_{\rm KO}$. For $W_2$, $\mathcal R=0$ and the cost of $\rho z_1$ is exactly
$\rho^2$, so
\begin{align*}
V_W(\rho)&\ge\E\,\ell\big(x+\rho\nabla_x\ell/\sqrt G\big) && \by{$W_2^2(P,(x+\rho z_1)_\#P)\le\rho^2$}\\
&\ge m+\rho\frac{\E|\nabla_x\ell|^2}{\sqrt G}+\frac{\rho^2}2\frac{\E[\nabla_x\ell^\top H\nabla_x\ell]}G-\frac{L_3\rho^3\E|\nabla_x\ell|^3}{6G^{3/2}} && \by{cubic Taylor bound}\\
&\ge m+\rho\sqrt G+\frac{\rho^2\Omega}{2G}-\frac{L_3L_1^3\rho^3}{6G^{3/2}} && \by{$\E|\nabla_x\ell|^2=G$; $|\nabla_x\ell|\le L_1$}.
\end{align*}
Each lower bound matches the corresponding upper bound up to $O(\delta^3)$ (resp.\ $O(\rho^3)$), which proves
Theorem~\ref{thm:second}.
\end{proof}

\paragraph{Why no second-order correction of the direction is needed.} Write
$\langle z,z'\rangle:=\E[a\,ww'+b\,u\cdot u']$ for the bilinear form of the quadratic cost, so that $\langle z_1,z_1\rangle=1$ and the
linear gain of a perturbation $z$ is $\E[w(\ell-m)+\nabla_x\ell\cdot u]=K\langle z_1,z\rangle$. Perturb by
$\varepsilon z_1+\varepsilon^2z_2$ for any bounded $z_2$ with $\E w_2=0$. Then
\begin{align*}
\chi&=\varepsilon^2+\varepsilon^3\big(\mathcal R+2\langle z_1,z_2\rangle\big)+O(\varepsilon^4) && \by{expand $\langle z_1+\varepsilon z_2,z_1+\varepsilon z_2\rangle$}\\
v&=m+K\varepsilon+\varepsilon^2\big(\mathcal G+K\langle z_1,z_2\rangle\big)+O(\varepsilon^3) && \by{linear gain of $\varepsilon^2z_2$},
\end{align*}
and solving $\chi=\delta^2$ as in Lemma~\ref{lem:rescaled},
\begin{align*}
v&=m+K\Big(\delta-\tfrac12\big(\mathcal R+2\langle z_1,z_2\rangle\big)\delta^2\Big)+\big(\mathcal G+K\langle z_1,z_2\rangle\big)\delta^2+O(\delta^3) && \by{$\varepsilon=\delta-\tfrac12(\cdot)\delta^2$}\\
&=m+\delta K+\delta^2\big(\mathcal G-\tfrac K2\mathcal R\big)+O(\delta^3) && \by{the $\langle z_1,z_2\rangle$ terms cancel}.
\end{align*}
The $\delta^2$ term does not depend on $z_2$: rescaling $z_1$ to meet the budget already attains $\Gamma$.

\subsection{Proof of Proposition~\ref{prop:teleport}}\label{app:teleport}

\begin{proof}[Proof of Proposition~\ref{prop:teleport}]
\emph{(i)} Fix $z$, with its label chosen to maximise $\ell(z,\cdot)$, and $\varepsilon\in[0,1]$, and let
$\nu:=(1-\varepsilon)P+\varepsilon\delta_z$. Take the semi-coupling that keeps $P$ in place on the diagonal with target mass
$1-\varepsilon$ ($\rho_0=1$, $\rho_1=1-\varepsilon$, $\theta=0$) and creates mass $\varepsilon$ at $z$ from nothing ($\rho_0=0$,
$\rho_1=\varepsilon$). By sublinearity of $f$ its cost is at most the sum of the two parts:
\begin{align*}
\HK_s^2(P,\nu)&\le\big[1+(1-\varepsilon)-2\sqrt{1-\varepsilon}\big]+\varepsilon && \by{$f(1,1-\varepsilon)$ at $\theta=0$; $f(0,\varepsilon)=\varepsilon$}\\
&=2-2\sqrt{1-\varepsilon} && \by{add}.
\end{align*}
This is at most $\delta^2$ if and only if
\begin{align*}
\sqrt{1-\varepsilon}\ge1-\frac{\delta^2}2\iff1-\varepsilon\ge1-\delta^2+\frac{\delta^4}4\iff\varepsilon\le\delta^2-\frac{\delta^4}4 && \by{$1-\tfrac{\delta^2}2\ge0$ for $\delta\le\sqrt2$}.
\end{align*}
With $\varepsilon=\delta^2-\delta^4/4\in(0,1]$, $\nu$ is in the ball, and
\begin{align*}
V_{\HK}(\delta)\ge\E_\nu\ell&=(1-\varepsilon)m+\varepsilon\,\ell(z)=m+\Big(\delta^2-\frac{\delta^4}4\Big)(\ell(z)-m) && \by{definition of $\nu$}.
\end{align*}
Take the supremum over $z$. If $\ell$ is unbounded above, the right-hand side is $+\infty$ for every $\delta\in(0,\sqrt2]$,
and $V_{\HK}$ is non-decreasing in $\delta$. Otherwise the bound exceeds $m+\delta K$ if and only if
$\delta(1-\delta^2/4)>K/(\sup\ell-m)=2\delta_c$.

\emph{(ii)} Under (A1), for $\lambda\ge\max(L_2,2L_1/\bar\rho)/\alpha$,
\begin{align*}
V_{\rm KO}(r)&\le\lambda r+\lambda\log\E_Pe^{\varphi_\lambda/\lambda} && \by{Lemma~\ref{lem:ko-weak}}\\
&\le\lambda r+L_0+\frac{L_1^2}{2\lambda\alpha}<\infty && \by{Lemma~\ref{lem:phi2}: $\varphi_\lambda\le L_0+\tfrac{L_1^2}{2\lambda\alpha}$ $P$-a.s.}. \qedhere
\end{align*}
\end{proof}

A formal marginal version of (i), which spends $\eta^2$ of the budget on creation inside the first-order attack,
suggests that creation already pays from $\delta\approx\delta_c$.

\subsection{Piecewise-linear networks (KL-OT)}\label{app:pl}

Let $\ell=\psi\circ f$ with $f:\mathbb R^d\to\mathbb R^k$ piecewise affine (ReLU and leaky-ReLU layers, max-pooling,
residual sums, eval-mode batch normalisation, linear layers) and $\psi\in C^2$ Lipschitz with bounded Hessian
(cross-entropy qualifies). Then $\ell$ is $L_1$-Lipschitz with $L_1=\mathrm{Lip}(\psi)\mathrm{Lip}(f)$ but not $C^1$: its kink set
$N$ is closed and Lebesgue-null, and every $x$ has a radius $\rho(x)>0$ with $f(x+u)=f(x)+f'(x;u)$ for $|u|\le\rho(x)$,
$f'(x;\cdot)$ positively homogeneous \citep{scholtes2012introduction}. Replace $|\nabla_x\ell|$ by the largest one-sided
slope $D(x):=\max(0,\max_{|e|=1}\ell'(x;e))$, which equals $|\nabla_x\ell|$ off $N$.

\begin{theorem}\label{thm:pl}
If $\ell$ is bounded $P$-a.s., then $V_{\rm KO}(r)=m+\sqrt r\,\sqrt{2\mathrm{Var}+\E[D^2]/\alpha}+o(\sqrt r)$. If $P(N)=0$,
then $\E D^2=G$. If $\mathrm{dist}(\mathrm{supp}P,N)\ge\rho_0>0$, then (A1) holds with $\bar\rho=\rho_0$, so the remainder is $O(r)$, and if
moreover $\nabla^2\psi$ is Lipschitz, the expansion of Theorem~\ref{thm:second} holds; in both cases
$\delta_0$ is proportional to $\rho_0$ for small $\rho_0$.
\end{theorem}

\begin{proof}
Let $C':=\|\nabla^2\psi\|_\infty\mathrm{Lip}(f)^2$, $\Lambda:=L_0+L_1^2/(4\alpha)$, $B_D:=\mathrm{Var}/2+\E D^2/(4\alpha)$ and
$K_D:=2\sqrt{B_D}$; assume $K_D>0$.

\emph{Upper bound, step 1 (local form of $\varphi_\lambda$).} For every $x$ and $\lambda>0$,
\begin{align*}
0\le\varphi_\lambda(x)-\ell(x)&\le\sup_u\big[L_1|u|-\lambda\alpha|u|^2\big]=\frac{L_1^2}{4\lambda\alpha} && \by{$u=0$; $\ell$ is $L_1$-Lipschitz},
\end{align*}
and any $u$ with $\ell(x+u)-\lambda\alpha|u|^2\ge\ell(x)$ has $\lambda\alpha|u|^2\le L_1|u|$, i.e.\ $|u|\le L_1/(\lambda\alpha)$. Fix $x$
and let $\lambda$ be so large that $L_1/(\lambda\alpha)\le\rho(x)$ and $\lambda\alpha>C'/2$. For $|u|\le\rho(x)$,
\begin{align*}
\ell(x+u)&=\psi\big(f(x)+f'(x;u)\big) && \by{$f$ is affine along $u$ near $x$}\\
&=\ell(x)+\ell'(x;u)+q(u),\qquad|q(u)|\le\frac{C'}2|u|^2 && \by{Taylor of $\psi$; $|f'(x;u)|\le\mathrm{Lip}(f)|u|$}.
\end{align*}
With $S_\kappa:=\sup_u[\ell'(x;u)-\kappa|u|^2]$, this gives
$S_{\lambda\alpha+C'/2}\le\varphi_\lambda(x)-\ell(x)\le S_{\lambda\alpha-C'/2}$: the upper bound because only $|u|\le L_1/(\lambda\alpha)\le\rho(x)$
matters, the lower bound because the maximiser of $S_\kappa$ has norm $D/(2\kappa)\le\rho(x)$ for large $\lambda$. By positive
homogeneity of $\ell'(x;\cdot)$,
\begin{align*}
S_\kappa&=\sup_{|e|=1,\ t\ge0}\big[t\,\ell'(x;e)-\kappa t^2\big] && \by{$u=te$; positive homogeneity}\\
&=\sup_{|e|=1}\frac{(\ell'(x;e))_+^2}{4\kappa} && \by{maximise over $t\ge0$}\\
&=\frac{D(x)^2}{4\kappa} && \by{definition of $D(x)$},
\end{align*}
so $\lambda(\varphi_\lambda(x)-\ell(x))\to D(x)^2/(4\alpha)$ as $\lambda\to\infty$, for every $x$.

\emph{Step 2 (moments).} $0\le\lambda(\varphi_\lambda-\ell)\le L_1^2/(4\alpha)$, so by dominated convergence
\begin{align*}
\E\varphi_\lambda&=m+\frac{\E D^2}{4\alpha\lambda}+o(\lambda^{-1}) && \by{step 1; dominated convergence}\\
\mathrm{Var}\,\varphi_\lambda&=\mathrm{Var}+O(\lambda^{-1}) && \by{$\|\varphi_\lambda-\ell\|_\infty\le\tfrac{L_1^2}{4\lambda\alpha}$}.
\end{align*}

\emph{Step 3 (dual bound).} For $\lambda\ge\max(1,\Lambda)$, $\varphi_\lambda/\lambda$ has range at most $\Lambda/\lambda\le1$, and
\begin{align*}
\lambda\log\E e^{\varphi_\lambda/\lambda}&\le\E\varphi_\lambda+\frac{\mathrm{Var}\,\varphi_\lambda}{2\lambda}+\frac{e\Lambda^3}{6\lambda^2} && \by{Lemma~\ref{lem:mgf}(a)}\\
&=m+\frac{B_D}\lambda+o(\lambda^{-1}) && \by{step 2}.
\end{align*}
Given $\epsilon>0$, for small $r$ take $\lambda=\sqrt{(B_D+\epsilon)/r}$; then $o(\lambda^{-1})\le\epsilon/\lambda$ and
\begin{align*}
V_{\rm KO}(r)&\le\lambda r+m+\frac{B_D+\epsilon}\lambda=m+2\sqrt{(B_D+\epsilon)\,r} && \by{Lemma~\ref{lem:ko-weak}; step 3}.
\end{align*}
As $\epsilon$ is arbitrary, $\limsup_{r\to0}(V_{\rm KO}(r)-m)/\sqrt r\le2\sqrt{B_D}=K_D$.

\emph{Lower bound.} The map $(x,e)\mapsto\ell'(x;e)$ is continuous in $e$ and measurable in $x$ (a limit of difference
quotients), so the measurable maximum theorem \citep[Thm.~18.19]{aliprantis2006infinite} gives a measurable
$e^*(x)\in\arg\max_{|e|=1}\ell'(x;e)$. Use the perturbation of \S\ref{app:ko-first} with $g^\dagger=2(\ell-m)/K_D$ and
$v(x):=D(x)e^*(x)/(\alpha K_D)$, so $|v|\le L_1/(\alpha K_D)$. Its cost is at most $\varepsilon^2+c_3\varepsilon^3$ exactly as
there, since $\E[g^{\dagger2}/2+\alpha|v|^2]=(2\mathrm{Var}+\E D^2/\alpha)/K_D^2=1$. For its value,
\begin{align*}
\frac{\ell(x+\varepsilon v)-\ell(x)}\varepsilon&\to\ell'(x;v)=\frac{D(x)}{\alpha K_D}\,\ell'(x;e^*)=\frac{D(x)^2}{\alpha K_D} && \by{positive homogeneity; definition of $e^*$}
\end{align*}
pointwise, dominated by $L_1|v|$. Hence
\begin{align*}
\E_{Q_\varepsilon}\ell&=\E\big[(1+\varepsilon g^\dagger)\ell\big]+\varepsilon\,\E\Big[(1+\varepsilon g^\dagger)\frac{\ell(x+\varepsilon v)-\ell(x)}\varepsilon\Big] && \by{def.\ of $Q_\varepsilon$}\\
&=m+\varepsilon\frac{2\mathrm{Var}}{K_D}+\varepsilon\frac{\E D^2}{\alpha K_D}+o(\varepsilon) && \by{dominated convergence}\\
&=m+\varepsilon K_D+o(\varepsilon) && \by{$K_D^2=2\mathrm{Var}+\tfrac{\E D^2}\alpha$},
\end{align*}
and $\varepsilon=\sqrt r(1-c_3\sqrt r)$ gives $V_{\rm KO}(r)\ge m+\sqrt r\,K_D+o(\sqrt r)$.

\emph{$P(N)=0$.} Off $N$, $\ell$ is differentiable, $\ell'(x;e)=\nabla_x\ell\cdot e$, and the maximum over $|e|=1$ is
$|\nabla_x\ell|$, so $D=|\nabla_x\ell|$ $P$-a.s.\ and $\E D^2=G$.

\emph{Margin away from the kinks.} If $B(x,\rho_0)\cap N=\emptyset$, $f$ is differentiable on the connected set
$B(x,\rho_0)$ and piecewise affine, hence affine there, so $\ell$ is $\psi$ composed with an affine map on $B(x,\rho_0)$:
$C^2$ with Hessian bounded by $C'$, and with Lipschitz Hessian if $\nabla^2\psi$ is Lipschitz. Together with $|\nabla_x\ell(x)|\le L_1$, $\ell\le L_0$
$P$-a.s., and the growth bound, which follows from $L_1$-Lipschitz continuity, this is (A1) with $\bar\rho=\rho_0$ and
$L_2=C'$. Theorems~\ref{thm:universal}(ii) and~\ref{thm:second} then apply, and $\rho_0$ enters their range through
$\lambda_1\ge2L_1/(\alpha\rho_0)$, so $\delta_0\propto\rho_0$ for small $\rho_0$.
\end{proof}

On all of $\mathbb R^d$ ReLU logits are unbounded, so Proposition~\ref{prop:teleport}(i) gives $V_{\HK}\equiv\infty$. On
$[0,1]^d$ they are bounded, and so is cross-entropy:
\begin{align*}
\ell(x,y)=\log\sum_{j=1}^ke^{f_j(x)-f_y(x)}&\le\log k+\max_j\big(f_j(x)-f_y(x)\big) && \by{$\textstyle\sum_j e^{a_j}\le k\,e^{\max_ja_j}$}\\
&\le\log k+2\max_{x'\in[0,1]^d}\|f(x')\|_\infty && \by{$|f_j-f_y|\le2\|f\|_\infty$},
\end{align*}
finite because $f$ is continuous on a compact set. So (A2) holds; the KL-OT statement on the box is
Theorem~\ref{thm:unified} below, and we do not prove its HK analogue.

\subsection{Other norms and the pixel box}\label{app:box}

Theorems~\ref{thm:universal}--\ref{thm:second} use Euclidean transport on $\mathbb R^d$. Images live in $\mathcal X=[0,1]^d$,
and the $\ell_\infty$ threat model measures transport in $\|\cdot\|_\infty$; both change the first-order constant. Let
$g_T$ be $g$ with the coordinates that point out of the box set to zero ($g_k>0$ where $x_k=1$, $g_k<0$ where $x_k=0$),
i.e.\ the projection of $g$ on the tangent cone of $\mathcal X$ at $x$. For every $u$ with $x+u\in\mathcal X$,
\begin{equation}\label{eq:cone}
g\cdot u\le g_T\cdot u,
\end{equation}
since a zeroed coordinate $k$ has $x_k\in\{0,1\}$ and then $g_ku_k\le0$.

\begin{proposition}\label{prop:box}
Let $\mathcal X=[0,1]^d$ and let the KL-OT cost be $\alpha\|x-x'\|^2$ with $\|\cdot\|$ the $\ell_2$ or $\ell_\infty$ norm and
$\|\cdot\|_*$ its dual. Assume that $P$-a.s.\ $0\le\ell\le L_0$, $\ell(\cdot,y)$ is $L_1$-Lipschitz in $\|\cdot\|$ on
$\mathcal X$, and $|\ell(x+u)-\ell(x)-g\cdot u|\le\frac{L_2}2\|u\|^2$ for $x+u\in\mathcal X$, $\|u\|\le\bar\rho$. With
$G_*:=\E\|g_T\|_*^2$ and $K_*:=\sqrt{2\mathrm{Var}+G_*/\alpha}>0$,
\[
V_{\rm KO}(r)=m+\sqrt r\,K_*+o(\sqrt r).
\]
At $\alpha=2/s^2$ and $r=2\delta^2$, $\sqrt rK_*=\delta\sqrt{4\mathrm{Var}+s^2G_*}$: the CE score of \S\ref{sec:exp-rank}.
\end{proposition}

\begin{proof}
Fix $x$ outside a $P$-null set and $\lambda>0$, and let $\mu=\lambda\alpha$ and $\kappa_\pm:=\mu\pm L_2/2$.

\emph{Step 1 (upper bound on $\varphi_\lambda$).} Any $u$ with $\ell(x+u)-\mu\|u\|^2\ge\ell(x)$ has $\|u\|\le L_1/\mu$, by the
Lipschitz bound; let $\lambda$ be so large that $L_1/\mu\le\bar\rho$ and $\kappa_->0$. For such $u$ with $x+u\in\mathcal X$,
\begin{align*}
\ell(x+u)-\mu\|u\|^2&\le\ell(x)+g\cdot u+\frac{L_2}2\|u\|^2-\mu\|u\|^2 && \by{quadratic bound}\\
&\le\ell(x)+g_T\cdot u-\kappa_-\|u\|^2 && \by{\eqref{eq:cone}}\\
&\le\ell(x)+\|g_T\|_*\|u\|-\kappa_-\|u\|^2 && \by{H\"older}\\
&\le\ell(x)+\frac{\|g_T\|_*^2}{4\kappa_-} && \by{maximise over $\|u\|\ge0$},
\end{align*}
so $\varphi_\lambda(x)-\ell(x)\le\|g_T\|_*^2/(4\kappa_-)$.

\emph{Step 2 (lower bound on $\varphi_\lambda$).} Let $e^*:=g_T/|g_T|_2$ for $\ell_2$ and $e^*:=\mathrm{sign}(g_T)$ for $\ell_\infty$
($e^*=0$ if $g_T=0$). Then $\|e^*\|\le1$, $g_T\cdot e^*=\|g_T\|_*$, $e^*$ vanishes on the zeroed coordinates, so
$g\cdot e^*=\|g_T\|_*$, and $e^*$ points into the box at saturated pixels, so $x+te^*\in\mathcal X$ for
$0\le t\le t_0(x)$, the distance from $x$ to the faces it moves towards ($t_0(x)>0$). For $t\le\min(t_0(x),\bar\rho)$,
\begin{align*}
\varphi_\lambda(x)-\ell(x)&\ge\ell(x+te^*)-\ell(x)-\mu t^2 && \by{$x'=x+te^*$}\\
&\ge t\,\|g_T\|_*-\kappa_+t^2 && \by{quadratic bound; $g\cdot e^*=\|g_T\|_*$}\\
&=\frac{\|g_T\|_*^2}{4\kappa_+} && \by{$t=\tfrac{\|g_T\|_*}{2\kappa_+}$, admissible for large $\lambda$}.
\end{align*}

\emph{Step 3 (limit and domination).} Steps 1--2 give $\lambda(\varphi_\lambda-\ell)\to\|g_T\|_*^2/(4\alpha)$ as $\lambda\to\infty$,
for every such $x$, and $0\le\lambda(\varphi_\lambda-\ell)\le\lambda\sup_u[L_1\|u\|-\mu\|u\|^2]=L_1^2/(4\alpha)$. This is
step~1 of the proof of Theorem~\ref{thm:pl} with $D^2$ replaced by $\|g_T\|_*^2$, and its steps 2--3 give
$\limsup_{r\to0}(V_{\rm KO}(r)-m)/\sqrt r\le K_*$.

\emph{Step 4 (lower bound).} Use the perturbation of \S\ref{app:ko-first} with $g^\dagger=2(\ell-m)/K_*$ and the displacement
$v_\varepsilon:=v\,\mathds 1[\varepsilon\|v\|\le\min(t_0,\bar\rho)]$, $v:=\|g_T\|_*e^*/(\alpha K_*)$, which keeps every moved
point in the box. Since $\|v_\varepsilon\|\le\|v\|$, the cost is at most
\begin{align*}
\varepsilon^2\,\E\Big[\frac{g^{\dagger2}}2+\alpha\|v\|^2\Big]+c_3\varepsilon^3=\varepsilon^2\,\frac{2\mathrm{Var}+G_*/\alpha}{K_*^2}+c_3\varepsilon^3=\varepsilon^2+c_3\varepsilon^3 && \by{as in \S\ref{app:ko-first}}.
\end{align*}
As $\varepsilon\to0$ the indicator tends to 1 pointwise, so $(\ell(x+\varepsilon v_\varepsilon)-\ell(x))/\varepsilon\to g\cdot v=\|g_T\|_*^2/(\alpha K_*)$,
dominated by $L_1\|v\|$. Hence
\begin{align*}
\E_{Q_\varepsilon}\ell&=m+\varepsilon\,\frac{2\mathrm{Var}}{K_*}+\varepsilon\,\frac{G_*}{\alpha K_*}+o(\varepsilon)=m+\varepsilon K_*+o(\varepsilon) && \by{dominated convergence},
\end{align*}
and $\varepsilon=\sqrt r(1-c_3\sqrt r)$ gives $V_{\rm KO}(r)\ge m+\sqrt r\,K_*+o(\sqrt r)$.
\end{proof}

The remainder is $o(\sqrt r)$ rather than $O(r)$ because steps that leave the box are cut off pointwise; with 8-bit
images every unsaturated pixel is at least $1/255$ from the boundary, so for $\ell_\infty$ the cut-off is inactive once
$\varepsilon\|v\|\le1/255$.

\subsection{One first-order statement for kinks and the box (KL-OT)}\label{app:unified}

Theorem~\ref{thm:pl} handles kinks on $\mathbb R^d$ and Proposition~\ref{prop:box} handles the box for smooth losses. Both
are cases of one statement, in which the gradient norm is replaced by the steepest feasible one-sided slope. Let
$\mathcal X\subseteq\mathbb R^d$ be a closed convex polyhedron, such as $\mathbb R^d$ or $[0,1]^d$, let $\|\cdot\|$ be any norm,
and let the KL-OT cost be $\alpha\|x-x'\|^2$ with $x,x'\in\mathcal X$. Write $\mathcal X=\{z:a_i\cdot z\le b_i,\ i\le p\}$ and
$I(x)$ for the active constraints at $x$. The tangent cone is $T_{\mathcal X}(x)=\{v:a_i\cdot v\le0,\ i\in I(x)\}$, and with
$\rho_{\mathcal X}(x):=\min_{i\notin I(x)}(b_i-a_i\cdot x)/\|a_i\|_*>0$ ($+\infty$ if every constraint is active),
\begin{equation}\label{eq:polycone}
\text{for }\|u\|<\rho_{\mathcal X}(x):\qquad x+u\in\mathcal X\iff u\in T_{\mathcal X}(x),
\end{equation}
since then $a_i\cdot u<b_i-a_i\cdot x$ for every inactive $i$. Assume that $P$-a.s.\ $0\le\ell(x,y)\le L_0$, $\ell(\cdot,y)$
is $L_1$-Lipschitz on $\mathcal X$ in $\|\cdot\|$, and $\ell'(x;v):=\lim_{t\downarrow0}(\ell(x+tv)-\ell(x))/t$ exists for every
$v\in T_{\mathcal X}(x)$. Let
\[
D_{\mathcal X}(x):=\max\Big(0,\ \max_{v\in T_{\mathcal X}(x),\ \|v\|\le1}\ell'(x;v)\Big),\qquad K_{\mathcal X}:=\sqrt{2\mathrm{Var}+\E D_{\mathcal X}^2/\alpha}.
\]

\begin{theorem}\label{thm:unified}
Under these assumptions, if $K_{\mathcal X}>0$, then $V_{\rm KO}(r)=m+\sqrt r\,K_{\mathcal X}+o(\sqrt r)$; at $\alpha=2/s^2$ and
$r=2\delta^2$, $\sqrt rK_{\mathcal X}=\delta\sqrt{4\mathrm{Var}+s^2\E D_{\mathcal X}^2}$. Cross-entropy on a network with piecewise-affine
logits satisfies the assumptions on $[0,1]^d$ for every norm. Where $\ell$ is differentiable with gradient $g$,
$D_{\mathcal X}(x)=\max\{g\cdot v:v\in T_{\mathcal X}(x),\|v\|\le1\}$, which is $|\nabla_x\ell|$ on $\mathbb R^d$ with the Euclidean norm
and $\|g_T\|_*$ on the box for $\ell_2$ and $\ell_\infty$.
\end{theorem}

\begin{proof}
Fix $(x,y)$ outside a $P$-null set and write $T:=T_{\mathcal X}(x)$, $D:=D_{\mathcal X}(x)$ and $\mu:=\lambda\alpha$.

\emph{Step 0 (first-order expansion).} For $v,w\in T$, both $x+tv$ and $x+tw$ lie in $\mathcal X$ for small $t$ by
\eqref{eq:polycone}, so $|\ell(x+tv)-\ell(x+tw)|/t\le L_1\|v-w\|$ and, in the limit, $\ell'(x;\cdot)$ is $L_1$-Lipschitz on $T$;
it is positively homogeneous by definition, so the maximum defining $D$ exists ($T\cap\{\|v\|\le1\}$ is compact). We claim
\begin{equation}\label{eq:bdiff}
\omega(\rho):=\sup\Big\{\frac{|\ell(x+u)-\ell(x)-\ell'(x;u)|}{\|u\|}:\ 0<\|u\|\le\rho,\ x+u\in\mathcal X\Big\}\to0\quad(\rho\downarrow0).
\end{equation}
If not, there are $\epsilon>0$ and $u_n\to0$ with $x+u_n\in\mathcal X$ and the ratio at least $\epsilon$. Write $u_n=t_nv_n$ with
$\|v_n\|=1$; by \eqref{eq:polycone} $v_n\in T$, and by compactness $v_n\to v\in T$ along a subsequence. Then
\begin{align*}
\big|\ell(x+t_nv_n)-\ell(x)-t_n\ell'(x;v_n)\big|&\le\big|\ell(x+t_nv)-\ell(x)-t_n\ell'(x;v)\big| && \by{triangle inequality}\\
&\quad+2L_1t_n\|v_n-v\| && \by{$\ell$, $\ell'(x;\cdot)$ $L_1$-Lipschitz}\\
&=o(t_n) && \by{def.\ of $\ell'(x;v)$; $v_n\to v$},
\end{align*}
a contradiction. By homogeneity, $\ell'(x;u)\le D\|u\|$ for $u\in T$, and $\ell'(x;v^*)=D$ for some $v^*\in T$ with
$\|v^*\|=1$ when $D>0$.

\emph{Step 1 (local form of $\varphi_\lambda$).} Here $\varphi_\lambda(x):=\sup_{x'\in\mathcal X}[\ell(x')-\mu\|x'-x\|^2]$. Any
$u$ with $\ell(x+u)-\mu\|u\|^2\ge\ell(x)$ has $\|u\|\le L_1/\mu=:\rho_\mu$, by the Lipschitz bound; let $\lambda$ be so large that
$\rho_\mu<\rho_{\mathcal X}(x)$. For such $u$ with $x+u\in\mathcal X$, $u\in T$ by \eqref{eq:polycone}, and
\begin{align*}
\ell(x+u)-\mu\|u\|^2-\ell(x)&\le\ell'(x;u)+\omega(\rho_\mu)\|u\|-\mu\|u\|^2 && \by{\eqref{eq:bdiff}}\\
&\le\big(D+\omega(\rho_\mu)\big)\|u\|-\mu\|u\|^2 && \by{Step 0}\\
&\le\frac{(D+\omega(\rho_\mu))^2}{4\mu} && \by{maximise over $\|u\|$}.
\end{align*}
Conversely, if $D>0$ let $u:=\frac D{2\mu}v^*$. Then $\|u\|\le\frac{L_1}{2\mu}<\rho_{\mathcal X}(x)$ (as $D\le L_1$), so $x+u\in\mathcal X$, and
\begin{align*}
\varphi_\lambda(x)-\ell(x)&\ge\ell'(x;u)-\omega(\rho_\mu)\|u\|-\mu\|u\|^2=\frac{D^2}{2\mu}-\omega(\rho_\mu)\frac D{2\mu}-\frac{D^2}{4\mu} && \by{\eqref{eq:bdiff}; $\ell'(x;u)=\tfrac D{2\mu}D$}\\
&=\frac{D^2-2\omega(\rho_\mu)D}{4\mu} && \by{common denominator}.
\end{align*}
As $\omega(\rho_\mu)\to0$, $\lambda(\varphi_\lambda(x)-\ell(x))\to D^2/(4\alpha)$ for every such $x$ (trivially if $D=0$), and
$0\le\lambda(\varphi_\lambda-\ell)\le\lambda\sup_u[L_1\|u\|-\mu\|u\|^2]=L_1^2/(4\alpha)$.

\emph{Steps 2--3 (upper bound).} These are steps 2--3 of the proof of Theorem~\ref{thm:pl}, which use only the pointwise limit and
the domination of step 1, with $\E D^2$ replaced by $\E D_{\mathcal X}^2$. They give $\limsup_{r\to0}(V_{\rm KO}(r)-m)/\sqrt r\le K_{\mathcal X}$.

\emph{Step 4 (lower bound).} The active set $I(x)$ takes finitely many values, each on a Borel set on which $T$ and the compact set
$T\cap\{\|v\|\le1\}$ are fixed, and $(x,v)\mapsto\ell'(x;v)$ is continuous in $v$ and measurable in $x$ (a limit of difference
quotients). The measurable maximum theorem \citep[Thm.~18.19]{aliprantis2006infinite}, applied on each piece, gives a measurable
$v^*(x)$ and a measurable $D_{\mathcal X}$. Use the perturbation of \S\ref{app:ko-first} with $g^\dagger=2(\ell-m)/K_{\mathcal X}$ and
the displacement $v_\varepsilon:=v\,\mathds 1[\varepsilon\|v\|<\rho_{\mathcal X}(x)]$, $v:=D_{\mathcal X}v^*/(\alpha K_{\mathcal X})$, which
keeps every moved point in $\mathcal X$ by \eqref{eq:polycone}. Since $\|v_\varepsilon\|\le\|v\|\le L_1/(\alpha K_{\mathcal X})$, the
cost is at most
\begin{align*}
\varepsilon^2\,\E\Big[\frac{g^{\dagger2}}2+\alpha\|v\|^2\Big]+c_3\varepsilon^3=\varepsilon^2\,\frac{2\mathrm{Var}+\E D_{\mathcal X}^2/\alpha}{K_{\mathcal X}^2}+c_3\varepsilon^3=\varepsilon^2+c_3\varepsilon^3 && \by{as in \S\ref{app:ko-first}}.
\end{align*}
As $\varepsilon\to0$ the indicator tends to 1 pointwise, so by \eqref{eq:bdiff}
\begin{align*}
\frac{\ell(x+\varepsilon v_\varepsilon)-\ell(x)}\varepsilon&\to\ell'(x;v)=\frac{D_{\mathcal X}}{\alpha K_{\mathcal X}}\,\ell'(x;v^*)=\frac{D_{\mathcal X}^2}{\alpha K_{\mathcal X}} && \by{positive homogeneity; choice of $v^*$}
\end{align*}
pointwise, dominated by $L_1\|v\|$. Hence
\begin{align*}
\E_{Q_\varepsilon}\ell&=m+\varepsilon\,\frac{2\mathrm{Var}}{K_{\mathcal X}}+\varepsilon\,\frac{\E D_{\mathcal X}^2}{\alpha K_{\mathcal X}}+o(\varepsilon)=m+\varepsilon K_{\mathcal X}+o(\varepsilon) && \by{dominated convergence},
\end{align*}
and $\varepsilon=\sqrt r(1-c_3\sqrt r)$ gives $V_{\rm KO}(r)\ge m+\sqrt r\,K_{\mathcal X}+o(\sqrt r)$.

\emph{The special cases.} Cross-entropy is $\psi\circ f$ with $\psi$ smooth and Lipschitz and $f$ piecewise affine, so $\ell$ is
Lipschitz in any norm, bounded on $[0,1]^d$ (\S\ref{app:pl}), and directionally differentiable with
$\ell'(x;v)=\nabla\psi(f(x))\cdot f'(x;v)$. If $\ell$ is differentiable at $x$, $\ell'(x;v)=g\cdot v$. On $\mathbb R^d$, $T=\mathbb R^d$ and
the Euclidean maximum is $|g|$. On the box, $g\cdot v\le g_T\cdot v$ for $v\in T$ by the argument of \eqref{eq:cone}, and $g_T$
vanishes on the zeroed coordinates; for $\ell_2$ the maximum is attained at $g_T/|g_T|_2\in T$ and equals $|g_T|_2$, and for
$\ell_\infty$ at $\mathrm{sign}(g_T)\in T$ and equals $\|g_T\|_1$. In both cases this is $\|g_T\|_*$.
\end{proof}

Compared with Proposition~\ref{prop:box}, the theorem drops the quadratic bound; compared with Theorem~\ref{thm:pl}, it allows
the box and any norm. The price is the remainder: $o(\sqrt r)$ instead of $O(r)$, because $\omega$ and $\rho_{\mathcal X}$ are not
uniform in $x$. The CE score of \S\ref{sec:exp-rank} computes $\|g_T\|_*$ from the autograd gradient, which equals $D_{\mathcal X}$ wherever
the network is differentiable; the exception is a test image with a ReLU pre-activation exactly at zero.

\section{Loss-level score and attack}\label{app:alg2}

Algorithm~\ref{alg:mr-score} computes the closed-form score of Theorems~\ref{thm:universal}--\ref{thm:second} and a
move-and-reweight attack at the loss level (Move-and-Reweight Score, \textsc{MR-Score}, and Attack, \mrattack). It is the loss-level counterpart of \mreval; for robust accuracy use
Algorithm~\ref{alg:mr-eval}.

\begin{algorithm}[ht]
\caption{\textsc{MR-Score} and \mrattack: loss-level sensitivity under move-and-reweight shifts}
\label{alg:mr-score}
\begin{algorithmic}[1]
\Require classifier $f$ and loss $\ell$; data $\{(x_i,y_i)\}_{i=1}^n$; scale $s>0$, with $\alpha=2/s^2$; budgets $\delta_1,\dots,\delta_J$ ($r_j=2\delta_j^2$);
  curvature step $h>0$; penalty factors $\nu_1,\dots,\nu_M>0$; inner steps $T$
\Ensure scores $\widehat V_j$ and attack values $V^{\mathrm{att}}_j\le V(\delta_j)$, each with its adversarial distribution
\State $\ell_i\gets\ell(x_i,y_i)$, \ $g_i\gets\mathrm{Proj}_{T_{\mathcal X}(x_i)}\nabla_x\ell(x_i,y_i)$ \Comment{one forward--backward pass}
\State $m,\mathrm{Var},\kappa_3\gets$ mean, variance, third central moment of $(\ell_i)$; \ $G\gets\frac1n\sum_i|g_i|^2$; \ $C_{\ell g}\gets\mathrm{Cov}(\ell_i,|g_i|^2)$
\State $K\gets\sqrt{4\,\mathrm{Var}+s^2G}$
\State $e_i\gets g_i/|g_i|$; \ $\Omega\gets\frac1n\sum_i|g_i|^2\langle\nabla_x\ell(x_i+he_i)-\nabla_x\ell(x_i-he_i),e_i\rangle/(2h)$ \label{line:curv}
\State $\Gamma\gets(4\kappa_3+3s^2C_{\ell g}+\tfrac{s^4}2\Omega)/K^2$ (HK) \ or \ $(\tfrac83\kappa_3+2s^2C_{\ell g}+\tfrac{s^4}2\Omega)/K^2$ (KL-OT)
\For{$j=1,\dots,J$}
  \State $\widehat V_j\gets m+\delta_jK+\delta_j^2\Gamma$ \Comment{score: closed form}
  \For{$\nu\in\{\nu_1,\dots,\nu_M\}$}
    \State $\mu\gets\nu K/(2\delta_js^2)$
    \State $z_i\gets$ $T$ steps of projected ascent on $z\mapsto\ell(z,y_i)-\mu|z-x_i|^2$ over $\mathcal X$, started at $x_i+g_i/(2\mu)$
    \State $\hat\ell_i\gets\ell(z_i,y_i)$, \ $c_i\gets|z_i-x_i|^2$
    \State KL-OT: $w_i\propto e^{\beta\hat\ell_i-\alpha c_i}$, with $\beta\ge0$ set by bisection so that $\KL(w\|\tfrac1n\mathbf 1)+\alpha\sum_iw_ic_i=r_j$ \label{line:weights}
    \Statex \hspace{\algorithmicindent}\hspace{\algorithmicindent}HK: $w_i\propto\cos^2_{\pi/2}(\sqrt{c_i}/s)(t-\hat\ell_i)^{-2}$, with $t>\max_i\hat\ell_i$ set by bisection so that the HK cost is $\delta_j^2$
    \State $v_\nu\gets\sum_iw_i\hat\ell_i$ \quad (skip $\nu$ if even the cheapest weights exceed the budget)
  \EndFor
  \State $V^{\mathrm{att}}_j\gets\max_\nu v_\nu$, with distribution $\sum_iw_i\delta_{(z_i,y_i)}$ for the maximising $\nu$
\EndFor
\State \Return $\{(\widehat V_j,V^{\mathrm{att}}_j)\}_{j=1}^J$
\end{algorithmic}
\end{algorithm}

\begin{proposition}[Guarantees and cost of Algorithm~\ref{alg:mr-score}]\label{prop:mr-score}
(i)~\emph{Validity.} Every $v_\nu$ is the value of a distribution in the ball: for KL-OT the budget holds with
equality, and for HK the semi-coupling $x_i\mapsto z_i$ with masses $(\tfrac1n,w_i)$ costs $\delta_j^2$. Hence
$V^{\mathrm{att}}_j\le V(\delta_j)$ for every $f$, $\ell$, $T$, $h$ and grid.
(ii)~\emph{First-order optimality.} Under (A1), and (A2) for HK, $|V(\delta)-m-\delta K|=O(\delta^2)$, and with $T=0$ and
$\nu=1$ the attack already attains $V(\delta)-O(\delta^2)$: it starts from the first-order transport of
Secs.~\ref{app:ko-first}--\ref{app:hk-first}, and for fixed $z$ the weights of line~\ref{line:weights} are optimal
over all reweightings.
(iii)~\emph{Second order.} For losses with a Lipschitz Hessian, $V(\delta)=m+\delta K+\delta^2\Gamma+O(\delta^3)$
(Theorem~\ref{thm:second}), and the $\Omega$ of line~\ref{line:curv} tends to $\E[g^\top\nabla^2\ell\,g]$ as $h\to0$.
(iv)~\emph{Cost.} The score costs $n(c_{\rm f}+c_{\rm b})$, or $3n(c_{\rm f}+c_{\rm b})$ with the curvature term, for all
budgets together, with $c_{\rm f},c_{\rm b}$ the cost of a forward and a backward pass; the attack costs
$JM(T+1)\,n(c_{\rm f}+c_{\rm b})$, the same network cost as W-PGD \citep{bai2023wasserstein} at $T$ steps, plus a scalar
bisection.
\end{proposition}

\begin{proof}
Let $P_n=\frac1n\sum_i\delta_{(x_i,y_i)}$ and $u=\frac1n\mathbf 1$.

\emph{(i) Validity.} KL-OT: the output distribution is $Q=T_\#\eta$ with $\eta=\sum_iw_i\delta_{x_i}\ll P_n$ and $T(x_i)=z_i$, so
\begin{align*}
\KL(\eta\|P_n)+\alpha T_2(\eta,Q)&\le\sum_iw_i\log(nw_i)+\alpha\sum_iw_i|z_i-x_i|^2 && \by{coupling $(\mathrm{id},T)_\#\eta$}\\
&=\KL(w\|u)+\alpha\sum_iw_ic_i=r_j && \by{bisection on $\beta$, line~\ref{line:weights}}.
\end{align*}
HK: take $\gamma_0=\frac1n\sum_i\delta_{(x_i,z_i)}$ and $\gamma_1=\sum_iw_i\delta_{(x_i,z_i)}$, whose marginals are $P_n$ and $Q$; then
\begin{align*}
\HK_s^2(P_n,Q)&\le\sum_i\Big[\frac1n+w_i-2\sqrt{\frac{w_i}n}\cos_{\pi/2}\Big(\frac{\sqrt{c_i}}s\Big)\Big]=\delta_j^2 && \by{this semi-coupling; bisection on $t$}.
\end{align*}
Either way $Q$ is in the ball, so $v_\nu=\E_Q\ell\le V(\delta_j)$, whatever $f$, $\ell$, $T$, $h$ and the grid are.

\emph{(ii) First-order optimality.} With $T=0$ and $\nu=1$, $\mu=K/(2\delta s^2)$ and
\begin{align*}
z_i=x_i+\frac{g_i}{2\mu}=x_i+\delta\,\frac{s^2g_i}K=x_i+\delta v^*_i && \by{start point of the ascent; $T=0$},
\end{align*}
the displacement of Theorem~\ref{thm:universal}(iii) at the full step $\delta$. For fixed $z$, the KL-OT weights solve
$\max_w\sum_iw_i\hat\ell_i$ subject to $\KL(w\|u)+\alpha\sum_iw_ic_i\le r_j$: for $\beta>0$ the Lagrangian
$\sum_iw_i\hat\ell_i-\beta^{-1}[\KL(w\|u)+\alpha\sum_iw_ic_i]$ is maximised by $w_i\propto e^{\beta\hat\ell_i-\alpha c_i}$, and the
$\beta$ that makes the budget tight satisfies the KKT conditions of this convex problem. The HK weights are optimal for the
same reason, through the per-point conjugate in the remark after Theorem~\ref{thm:hk-dual}. So $v_1$ is at least the value
of any other reweighting of the points $z_i$ within the budget, in particular of $\omega_i\propto1+\varepsilon'g^*_i$ with
$\varepsilon'=\delta(1-O(\delta))$: as in Secs.~\ref{app:ko-first}--\ref{app:hk-first}, moving by $\delta v^*$ spends
$\delta^2s^2G/K^2+O(\delta^3)$ of the budget $\delta^2$ (in the units of HK, or of KL-OT halved), and the reweighting the
remaining $\varepsilon'^2\cdot4\mathrm{Var}/K^2+O(\delta^3)$. Hence
\begin{align*}
V^{\rm att}_j\ge v_1&\ge\E\big[(1+\varepsilon'g^*)\,\ell(x+\delta v^*)\big] && \by{optimal weights for fixed $z$}\\
&=m+\delta\,\E[\nabla_x\ell\cdot v^*]+\varepsilon'\E[g^*(\ell-m)]+O(\delta^2) && \by{Taylor; $\E g^*=0$}\\
&=m+\delta\frac{s^2G}K+\delta\frac{4\mathrm{Var}}K+O(\delta^2)=m+\delta K+O(\delta^2) && \by{definitions of $g^*,v^*$}\\
&\ge V(\delta_j)-O(\delta^2) && \by{Theorem~\ref{thm:universal}}.
\end{align*}

\emph{(iii) Second order.} The score is Theorem~\ref{thm:second}. For the curvature, with $\nabla^2_x\ell$ $L_3$-Lipschitz,
\begin{align*}
\nabla_x\ell(x_i\pm he_i)&=g_i\pm hHe_i+R_\pm,\quad|R_\pm|\le\tfrac12L_3h^2 && \by{Taylor of $\nabla_x\ell$}\\
\frac{\langle\nabla_x\ell(x_i+he_i)-\nabla_x\ell(x_i-he_i),e_i\rangle}{2h}&=e_i^\top He_i+O(L_3h) && \by{subtract; $|e_i|=1$},
\end{align*}
so $|g_i|^2$ times this tends to $g_i^\top Hg_i$, and the $\Omega$ of line~\ref{line:curv} to $\E[g^\top\nabla^2_x\ell\,g]$, as $h\to0$.

\emph{(iv) Cost.} Line~1 is one forward and one backward pass per sample, and line~\ref{line:curv} two more; all budgets reuse
them. The attack runs $T$ ascent steps and one evaluation for each of $J$ budgets and $M$ penalties, i.e.\ $JM(T+1)$
forward--backward passes per sample; the bisections are scalar.
\end{proof}

\section{Allocation against WDA's weight stage}\label{app:wda}

Table~\ref{tab:app-wda} runs the official WDA code \citep{le2025wasserstein} on \texttt{Rice2020Overfitting} (1000 test
images) and swaps its two stages. On our margins, WDA's linear program and our fractional knapsack give identical
$W_2$ robust accuracy at every radius, as they must, since both solve the same allocation problem; the gain of the
union over WDA comes from the support. WDA found an error point for 99.4\% of the images and DeepFool with PGD for 100\%;
where both found one, ours was closer on 34\% of the images (median distance ratio 1.008).

\input{tables/app_wda}

\section{The counting rule}\label{app:gap}

Table~\ref{tab:app-gap} varies the logit gap $\gamma$ of the counting rule on two models (10k images). In fp32, no
verdict changes with the composition of the batch for any $\gamma\ge10^{-4}$, logit gaps move by at most
$6.7\times10^{-6}$ across batches, and $W_2$ robust accuracy of the union of DeepFool, PGD, WDA and W-PGD candidates changes by at most 0.4 points between
$\gamma=10^{-4}$ and $10^{-2}$. With TF32 convolutions, gaps move by up to $3.4\times10^{-3}$, comparable to $\gamma$
itself. Half of the candidates found by WDA's search (45--55\%) sit within $10^{-3}$ of the boundary, and at
$\gamma\le10^{-4}$ between 3\% and 24\% of verdicts depend on the batch, inflating the robust accuracy of a single support
by up to 11 points. At $\gamma=10^{-3}$, TF32 and fp32 agree to within 0.42 points. We chose $\gamma=10^{-3}$ from this sweep on the
test images, evaluate in fp32, and push each candidate to clear $2\gamma$ before counting. On 2,000 training images
(\cref{tab:app-tf32}) the batch dependence has the same scale: up to $1.9\times10^{-3}$ with TF32 and at most
$5.7\times10^{-6}$ in fp32. WDA's own verdicts use no tolerance, so in TF32 its official numbers depend on the batch:
on the defended models they are 1.07--5.13 points above the same runs in fp32, which \cref{tab:main} reports. The
numbers of W-PGD change by at most 0.11 points between TF32 and fp32.

\input{tables/app_gap}

\begin{table}[ht]
\centering
\footnotesize
\caption{\textbf{Batch dependence of the logit gap on 2,000 CIFAR-10 training images}, which confirms the scale of the tolerance $\gamma$:
absolute change of $z_y-\max_{k\neq y}z_k$ between batches of 250 and batches of 7 (after a random permutation).
TF32 is used only by the candidate search; every verdict is computed in fp32.}
\label{tab:app-tf32}
\begin{tabular}{@{}llcc@{}}
\toprule
Model & Precision & Max.\ change & 99.9\% quantile \\
\midrule
\texttt{Wong2020Fast} ($\ell_\infty$) & TF32 & $1.69\times10^{-3}$ & $1.06\times10^{-3}$ \\
\texttt{Wong2020Fast} ($\ell_\infty$) & fp32 & $5.72\times10^{-6}$ & $3.34\times10^{-6}$ \\
\texttt{Xu2023Exploring} ($\ell_\infty$) & TF32 & $1.93\times10^{-3}$ & $1.28\times10^{-3}$ \\
\texttt{Xu2023Exploring} ($\ell_\infty$) & fp32 & $5.48\times10^{-6}$ & $2.86\times10^{-6}$ \\
\texttt{Rice2020Overfitting} ($\ell_2$) & TF32 & $1.76\times10^{-3}$ & $1.40\times10^{-3}$ \\
\texttt{Rice2020Overfitting} ($\ell_2$) & fp32 & $4.29\times10^{-6}$ & $3.81\times10^{-6}$ \\
\bottomrule
\end{tabular}
\end{table}

\section{Full budget grid and transport-scale ablation}\label{app:grid}

Table~\ref{tab:app-grid} gives KL-OT and HK robust accuracy over the whole budget grid, and Table~\ref{tab:app-s} fixes
the Wasserstein radius $\rho_0$ and varies the share of reweighting through $\delta=\rho_0/s$. The KL ball alone, with no
transport, leaves 73--89\% robust accuracy, while transport alone ($W_2$) leaves 0--52\%; the combination is below both
and its extra harm grows quickly with $\delta$. For every $\delta\le1/8$ the ranking of the models equals the $W_2$
ranking.

\input{tables/app_grid}
\input{tables/app_s_ablation}

\section{Natural distribution shifts}\label{app:natural}

We measure the accuracy of the 15 models on CIFAR-10.1 \citep{recht2018cifar}, on CIFAR-10-C
\citep{hendrycks2019benchmarking}, on the worst class prior within $\KL\le1/32$ of uniform (a pure reweighting), and on
that prior applied to CIFAR-10-C at severity 3 (both at once), and compare the rankings (Table~\ref{tab:app-natural}).
On the three corruption shifts, KL-OT robust accuracy reaches $\tau=0.52$--$0.79$ and clean accuracy
$0.29$--$0.52$. KL-OT and AutoAttack rank the $\ell_\infty$ models identically; on $\ell_2$, KL-OT tracks the corruptions
slightly better ($0.64$--$0.79$ against $0.57$--$0.71$), a difference of one swapped pair. Clean accuracy tracks
CIFAR-10.1 and the worst class prior best ($0.86$--$1.00$). Every KL-OT budget with $\delta\le1/8$ gives the same ranking, so these shifts do not single out a value
of $\delta$. With seven or eight models per group, swapping a single pair changes $\tau$ by 0.07--0.10.

\input{tables/app_natural}

\section{Certified distributional robust accuracy}\label{app:certified}

\Cref{tab:cert} applies \cref{cor:sandwich} to the Lipschitz radii of three 1-Lipschitz networks, and \cref{tab:app-certified-rs} to randomized smoothing~\cite{cohen2019certified} with ResNet-110 base models. HK and KL-OT certificates differ by at most 0.3 points. A $W_2$ certificate vanishes once the budget $\rho^2$ reaches the mean squared certified radius, because transport can then carry every correctly classified image to its certified radius. For the Lipschitz networks this mean is 0.222--0.251, so at $\rho=0.5$ ($\rho^2=0.25$) the certificates are at most 0.02\%. For smoothing with $\sigma=0.5$ it is 0.515, and KL-OT still certifies 10.38\% at $\rho=0.5$, against 41.50\% pointwise. Table~\ref{tab:app-population} turns test-set certificates into
population certificates (Proposition~\ref{prop:population}): $\lambda$ minimises the dual on a random half of the
images and the bound is evaluated on the other half ($n=500$ for randomized smoothing, $5000$ for the Lipschitz
networks), so for smoothing $k$ is the 97.5\% quantile of $\mathrm{Bin}(500,10^{-3})$, which is 2; the loss is about one point for the Lipschitz networks
and 5--7.5 points for randomized smoothing, which uses fewer images and allows some radii to fail.

\input{tables/app_certified_rs}
\input{tables/app_population}

\section{Where the gaps come from}\label{app:stats}

\Cref{tab:app-stats} splits the gaps of \cref{tab:main} into allocation and support, with paired-bootstrap significance, and \cref{tab:app-hk} gives the HK values.

\input{tables/app_stats}
\input{tables/app_hk}

\section{Loss-level validation}\label{app:loss}

\paragraph{Small networks.} On two tanh networks (a toy 2-D problem and a 20-D Gaussian mixture), the worst-case
loss can be bracketed by an exact dual upper bound and an explicit feasible distribution. At $s=s_{\rm bal}$
(Table~\ref{tab:app-first}), $(V-m)/(\delta K)$ converges to 1 as $O(\delta)$ for both balls; for HK above $\delta\approx0.05$
the certificate's constraint $t\ge\sup\ell$ binds and mass creation takes over, as Proposition~\ref{prop:teleport}
predicts. Table~\ref{tab:app-gamma} checks $\Gamma$ against the solver: the largest relative error is
$5.7\times10^{-3}$, and most rows agree to $10^{-3}$ or better. The rescaled first-order attack and the dual bound
bracket $V$ to $O(\delta^3)$ around $m+\delta K+\delta^2\Gamma$ for HK, KL-OT and $W_2$
(\cref{app:second}).

\input{tables/app_first_order}
\input{tables/app_second_order}

\paragraph{CIFAR-10.} Table~\ref{tab:app-cifar-loss} compares explicit attacks with the predictions on an
$\ell_2$-robust and an undefended model; only lower bounds are available at this scale. On the robust model the first
order is within 0.3--0.4\% at the smallest $\delta$, and the second order stays within 0.3\% up to $\delta\approx0.04$.
On the undefended model the first order is already 8--11\% off at the smallest $\delta$ we test, and the curvature
estimate varies by four orders of magnitude with the finite-difference step, so the expansion holds only at very small
budgets. Beyond about $2\delta_c$, mass creation drives HK on both models.

\input{tables/app_cifar_loss}

%% file: tables/app_wda.tex
\begin{table}[ht]
\centering
\footnotesize
\setlength{\tabcolsep}{4pt}
\caption{Allocation against WDA's weight stage (\texttt{Rice2020Overfitting}, $\ell_2$, 1000 test images, $W_2$ robust accuracy in \%). On the same margins, WDA's linear program and our fractional knapsack give identical numbers (columns 3 and 4; LP: WDA's linear program). ours: DeepFool and PGD candidates; union: ours together with WDA's candidates. KL-OT: Theorem~\ref{thm:margin} with each set of margins ($s=4$).}
\label{tab:app-wda}
\begin{tabular}{@{}lrrrrrrr@{}}
\toprule
 & \multicolumn{4}{c}{$W_2$} & \multicolumn{3}{c}{KL-OT} \\ \cmidrule(lr){2-5}\cmidrule(lr){6-8} $\rho$ & WDA (official) & ours, LP & ours, knapsack & union, LP & WDA & ours & union \\
\midrule
0.25 & 56.93 & 57.35 & 57.35 & 56.88 & 56.46 & 56.86 & 56.42 \\
0.5 & 34.31 & 35.02 & 35.02 & 34.01 & 32.86 & 33.66 & 32.63 \\
1 & 3.74 & 5.12 & 5.12 & 3.15 & 1.29 & 2.82 & 1.03 \\
\bottomrule
\end{tabular}
\end{table}

%% file: tables/app_gap.tex
\begin{table}[ht]
\centering
\scriptsize
\setlength{\tabcolsep}{4pt}
\caption{The counting rule: robust accuracy at $\rho_0$ (10k images) as the logit-gap tolerance $\gamma$ varies, in fp32 and with TF32 convolutions. Columns: $W_2$ robust accuracy of the candidates of DeepFool and PGD (ours), of WDA searched at $\rho_0$, of W-PGD at $\rho_0$ and $4\rho_0$, and of the union of these three families, and KL-OT robust accuracy of that union. These are three of the margin estimators of \cref{tab:main}, which also uses AutoAttack and WDA at three more radii, so the values are higher than there. Flip rate: share of candidates whose verdict changes with the composition of their batch; last column: largest change of a logit gap across batches.}
\label{tab:app-gap}
\begin{tabular}{@{}lrrrrrrrr@{}}
\toprule
Model, precision & $\gamma$ & $W_2$ ours & $W_2$ WDA & $W_2$ W-PGD & $W_2$ union & KL-OT union & Flip rate & Gap change \\
\midrule
\texttt{Wong2020Fast}, fp32 & 0 & 14.36 & 15.38 & 21.69 & 12.38 & 11.44 & 0.78\% & $4.3\times10^{-6}$ \\
 & $10^{-4}$ & 13.94 & 15.11 & 21.65 & 12.38 & 11.44 & 0.00\% & $4.3\times10^{-6}$ \\
 & $10^{-3}$ & 13.98 & 15.16 & 21.69 & 12.42 & 11.48 & 0.00\% & $5.2\times10^{-6}$ \\
 & $10^{-2}$ & 14.61 & 15.75 & 22.06 & 12.77 & 11.83 & 0.00\% & $5.2\times10^{-6}$ \\
 & $10^{-1}$ & 22.92 & 23.20 & 26.85 & 17.64 & 16.66 & 0.00\% & $5.2\times10^{-6}$ \\
\midrule
\texttt{Wong2020Fast}, TF32 & 0 & 25.24 & 25.77 & 25.08 & 13.54 & 12.55 & 23.22\% & $1.6\times10^{-3}$ \\
 & $10^{-4}$ & 18.01 & 18.99 & 22.64 & 12.92 & 11.96 & 3.46\% & $1.6\times10^{-3}$ \\
 & $10^{-3}$ & 14.24 & 15.10 & 21.93 & 12.64 & 11.70 & 0.00\% & $2.1\times10^{-3}$ \\
 & $10^{-2}$ & 14.91 & 15.69 & 22.30 & 13.01 & 12.07 & 0.00\% & $2.0\times10^{-3}$ \\
 & $10^{-1}$ & 23.15 & 23.21 & 27.06 & 17.87 & 16.88 & 0.00\% & $2.2\times10^{-3}$ \\
\midrule
\texttt{Rice2020Overfitting}, fp32 & 0 & 35.85 & 38.07 & 39.59 & 34.55 & 33.27 & 0.52\% & $6.7\times10^{-6}$ \\
 & $10^{-4}$ & 35.58 & 37.69 & 39.57 & 34.55 & 33.27 & 0.00\% & $5.2\times10^{-6}$ \\
 & $10^{-3}$ & 35.60 & 37.71 & 39.60 & 34.57 & 33.30 & 0.00\% & $5.7\times10^{-6}$ \\
 & $10^{-2}$ & 35.92 & 38.02 & 39.87 & 34.83 & 33.56 & 0.00\% & $6.2\times10^{-6}$ \\
 & $10^{-1}$ & 40.12 & 41.84 & 42.90 & 37.83 & 36.62 & 0.00\% & $5.2\times10^{-6}$ \\
\midrule
\texttt{Rice2020Overfitting}, TF32 & 0 & 43.93 & 45.41 & 42.71 & 35.53 & 34.21 & 24.14\% & $3.1\times10^{-3}$ \\
 & $10^{-4}$ & 41.26 & 42.96 & 41.25 & 35.22 & 33.92 & 8.93\% & $2.7\times10^{-3}$ \\
 & $10^{-3}$ & 35.96 & 38.13 & 39.90 & 34.80 & 33.52 & 0.00\% & $2.5\times10^{-3}$ \\
 & $10^{-2}$ & 36.18 & 38.34 & 40.16 & 35.05 & 33.78 & 0.00\% & $3.0\times10^{-3}$ \\
 & $10^{-1}$ & 40.35 & 42.16 & 43.15 & 38.03 & 36.82 & 0.00\% & $3.4\times10^{-3}$ \\
\bottomrule
\end{tabular}
\end{table}

%% file: tables/app_grid.tex
\begin{table}[t]
\centering
\footnotesize
\setlength{\tabcolsep}{4pt}
\caption{\textbf{KL-OT and HK robust accuracy (\%) over the grid of radii} (\mreval, 10k test images), with $\delta=\rho/s$ and $s=64/255$ ($\ell_\infty$: $\rho=1,2,4,8,16$ $\times$1/255) or $s=4$ ($\ell_2$: $\rho=1/16,1/8,1/4,1/2,1$).}
\label{tab:app-grid}
\begin{tabular}{@{}l rrrrr rrrrr@{}}
\toprule
Model & \multicolumn{5}{c}{KL-OT} & \multicolumn{5}{c}{HK} \\
$\rho/\rho_0$ & 1/8 & 1/4 & 1/2 & 1 & 2 & 1/8 & 1/4 & 1/2 & 1 & 2 \\
\midrule
\multicolumn{11}{@{}l}{\emph{$\ell_\infty$ models, $\rho_0=8/255$}} \\
\texttt{Wong2020Fast} & 66.35 & 55.17 & 36.31 & 7.61 & 0.00 & 66.34 & 55.15 & 36.27 & 7.79 & 0.00 \\
\texttt{Sehwag2021Proxy} & 70.88 & 61.61 & 46.13 & 19.60 & 0.00 & 70.87 & 61.58 & 46.07 & 19.65 & 0.00 \\
\texttt{Rebuffi2021Fixing} & 69.92 & 61.03 & 46.32 & 21.89 & 0.00 & 69.91 & 61.00 & 46.26 & 21.86 & 0.01 \\
\texttt{Standard} & 5.95 & 0.00 & 0.00 & 0.00 & 0.00 & 5.96 & 0.00 & 0.00 & 0.00 & 0.00 \\
\texttt{Cui2023Decoupled} & 80.79 & 72.55 & 57.62 & 29.60 & 0.06 & 80.78 & 72.51 & 57.52 & 29.49 & 0.63 \\
\texttt{Wang2023Better} & 80.89 & 72.45 & 57.29 & 29.40 & 0.04 & 80.88 & 72.42 & 57.18 & 29.29 & 0.54 \\
\texttt{Xu2023Exploring} & 81.30 & 71.96 & 55.75 & 27.44 & 1.57 & 81.29 & 71.93 & 55.65 & 27.36 & 2.20 \\
\addlinespace
\multicolumn{11}{@{}l}{\emph{$\ell_2$ models, $\rho_0=0.5$}} \\
\texttt{Rice2020Overfitting} & 77.84 & 70.11 & 56.41 & 31.35 & 1.31 & 77.83 & 70.08 & 56.32 & 31.19 & 1.97 \\
\texttt{Sehwag2021Proxy} & 80.80 & 74.28 & 62.79 & 41.43 & 10.54 & 80.79 & 74.24 & 62.68 & 41.17 & 10.93 \\
\texttt{Rade2021Helper} & 81.67 & 75.35 & 64.29 & 43.91 & 13.38 & 81.66 & 75.31 & 64.17 & 43.63 & 13.62 \\
\texttt{Ding2020MMA} & 76.14 & 68.31 & 55.22 & 31.91 & 3.52 & 76.13 & 68.28 & 55.14 & 31.74 & 4.20 \\
\texttt{Engstrom2019Robustness} & 79.64 & 71.73 & 58.25 & 33.26 & 2.24 & 79.63 & 71.70 & 58.15 & 33.07 & 2.90 \\
\texttt{Standard} & 36.87 & 5.83 & 0.00 & 0.00 & 0.00 & 36.87 & 5.84 & 0.00 & 0.00 & 0.00 \\
\texttt{Wang2023Better} & 87.88 & 82.35 & 71.97 & 50.62 & 18.60 & 87.87 & 82.31 & 71.83 & 50.21 & 18.49 \\
\texttt{Rebuffi2021Fixing} & 83.51 & 77.63 & 67.09 & 47.01 & 15.83 & 83.50 & 77.59 & 66.97 & 46.69 & 15.90 \\
\bottomrule
\end{tabular}
\end{table}

%% file: tables/app_s_ablation.tex
\begin{table}[t]
\centering
\footnotesize
\setlength{\tabcolsep}{4pt}
\caption{\textbf{Share of reweighting at a fixed radius:} KL-OT robust accuracy (\%) at $\rho_0$ as $\delta=\rho_0/s$ grows (columns), from $W_2$ ($\delta=0$) to $\delta=1/2$; ``KL only'': the KL ball with $\delta=1/8$ and no transport. \mreval\ margins, 10k test images. Last row of each group: Kendall $\tau$ between the model ranking by that column and the ranking by $W_2$ ($\tau=1$: same order).}
\label{tab:app-s}
\begin{tabular}{@{}l rrrrrrr rr@{}}
\toprule
Model & $W_2$ & 1/64 & 1/32 & 1/16 & 1/8 & 1/4 & 1/2 & KL only & Clean \\
\midrule
\multicolumn{10}{@{}l}{\emph{$\ell_\infty$ models, $\rho_0=8/255$}} \\
\texttt{Wong2020Fast} & 8.34 & 8.33 & 8.29 & 8.16 & 7.61 & 5.52 & 0.00 & 73.40 & 83.34 \\
\texttt{Sehwag2021Proxy} & 20.58 & 20.56 & 20.51 & 20.33 & 19.60 & 16.74 & 6.81 & 74.91 & 84.59 \\
\texttt{Rebuffi2021Fixing} & 23.25 & 23.23 & 23.17 & 22.90 & 21.89 & 18.43 & 7.61 & 73.63 & 83.53 \\
\texttt{Standard} & 0.00 & 0.00 & 0.00 & 0.00 & 0.00 & 0.00 & 0.00 & 88.37 & 94.78 \\
\texttt{Cui2023Decoupled} & 30.45 & 30.44 & 30.40 & 30.24 & 29.60 & 27.04 & 17.32 & 84.64 & 92.16 \\
\texttt{Wang2023Better} & 30.27 & 30.25 & 30.21 & 30.05 & 29.40 & 26.81 & 17.05 & 85.03 & 92.44 \\
\texttt{Xu2023Exploring} & 28.28 & 28.27 & 28.23 & 28.07 & 27.44 & 24.92 & 15.43 & 86.78 & 93.69 \\
\midrule
Kendall $\tau$ vs $W_2$ & 1.00 & 1.00 & 1.00 & 1.00 & 1.00 & 1.00 & 0.98 & 0.05 & 0.05 \\
\addlinespace
\multicolumn{10}{@{}l}{\emph{$\ell_2$ models, $\rho_0=0.5$}} \\
\texttt{Rice2020Overfitting} & 32.58 & 32.56 & 32.50 & 32.27 & 31.35 & 28.12 & 16.88 & 80.01 & 88.67 \\
\texttt{Sehwag2021Proxy} & 42.92 & 42.90 & 42.82 & 42.54 & 41.43 & 37.37 & 24.62 & 81.43 & 89.76 \\
\texttt{Rade2021Helper} & 45.41 & 45.38 & 45.31 & 45.03 & 43.91 & 39.78 & 26.55 & 82.49 & 90.57 \\
\texttt{Ding2020MMA} & 33.39 & 33.37 & 33.30 & 33.01 & 31.91 & 28.02 & 16.01 & 79.18 & 88.02 \\
\texttt{Engstrom2019Robustness} & 34.51 & 34.49 & 34.43 & 34.19 & 33.26 & 30.08 & 18.89 & 82.84 & 90.83 \\
\texttt{Standard} & 0.00 & 0.00 & 0.00 & 0.00 & 0.00 & 0.00 & 0.00 & 88.37 & 94.78 \\
\texttt{Wang2023Better} & 51.90 & 51.88 & 51.82 & 51.58 & 50.62 & 47.26 & 36.32 & 88.94 & 95.16 \\
\texttt{Rebuffi2021Fixing} & 48.49 & 48.47 & 48.40 & 48.12 & 47.01 & 42.95 & 30.01 & 84.13 & 91.79 \\
\midrule
Kendall $\tau$ vs $W_2$ & 1.00 & 1.00 & 1.00 & 1.00 & 1.00 & 0.93 & 0.93 & 0.36 & 0.36 \\
\bottomrule
\end{tabular}
\end{table}

%% file: tables/app_natural.tex
\begin{table}[t]
\centering
\footnotesize
\setlength{\tabcolsep}{4pt}
\caption{\textbf{Kendall $\tau$ between the ranking by each predictor (rows) and by accuracy under natural shifts} (columns): CIFAR-10.1, CIFAR-10-C (mean over corruptions, and severity 5), the worst class prior within $\KL\le1/32$ of uniform, and that prior on CIFAR-10-C at severity 3. With 7 or 8 models, swapping one pair changes $\tau$ by 0.07--0.10.}
\label{tab:app-natural}
\begin{tabular}{@{}lrrrrr@{}}
\toprule
Predictor & C10.1 & C10-C mean & C10-C sev.\ 5 & Worst prior & Combined \\
\midrule
\multicolumn{6}{@{}l}{\emph{$\ell_\infty$ (7 models)}} \\
Clean accuracy & 0.90 & 0.43 & 0.33 & 1.00 & 0.52 \\
AutoAttack & $-$0.05 & 0.62 & 0.71 & 0.05 & 0.52 \\
$W_2$, \mreval & $-$0.05 & 0.62 & 0.71 & 0.05 & 0.52 \\
KL-OT, \mreval & $-$0.05 & 0.62 & 0.71 & 0.05 & 0.52 \\
CE score & $-$0.14 & 0.52 & 0.43 & $-$0.05 & 0.43 \\
\addlinespace
\multicolumn{6}{@{}l}{\emph{$\ell_2$ (8 models)}} \\
Clean accuracy & 0.86 & 0.43 & 0.29 & 1.00 & 0.43 \\
AutoAttack & 0.43 & 0.71 & 0.57 & 0.43 & 0.71 \\
$W_2$, \mreval & 0.36 & 0.79 & 0.64 & 0.36 & 0.79 \\
KL-OT, \mreval & 0.36 & 0.79 & 0.64 & 0.36 & 0.79 \\
CE score & 0.29 & 0.57 & 0.43 & 0.29 & 0.57 \\
\bottomrule
\end{tabular}
\end{table}

%% file: tables/app_certified_rs.tex
\begin{table}[t]
\centering
\footnotesize
\setlength{\tabcolsep}{5pt}
\caption{\textbf{Certified robust accuracy from randomized smoothing} (\%, $\ell_2$, first 1000 test images, ResNet-110 base models trained with noise level $\sigma$; $N=10^4$, failure probability $10^{-3}$ per radius, the 3 radii allowed to fail set to zero; $s=4$, $\delta=\rho/s$). We report certificates only: \mreval\ needs error points of the smoothed classifier, which is defined by a Monte-Carlo vote, and our attacks do not target it.}
\label{tab:app-certified-rs}
\begin{tabular}{@{}lrrrrr@{}}
\toprule
Model & $\rho$ & Pointwise & $W_2$ & KL-OT & HK \\
\midrule
$\sigma=0.12$ & 0.125 & 71.00 & 45.53 & 45.40 & 45.39 \\
 & 0.5 & 0.00 & 0.00 & 0.00 & 0.00 \\
\addlinespace
$\sigma=0.25$ & 0.125 & 66.30 & 46.88 & 46.67 & 46.66 \\
 & 0.5 & 40.20 & 0.00 & 0.00 & 0.00 \\
\addlinespace
$\sigma=0.5$ & 0.125 & 59.20 & 43.25 & 42.97 & 42.96 \\
 & 0.5 & 41.50 & 11.64 & 10.38 & 10.59 \\
\addlinespace
$\sigma=1.0$ & 0.125 & 41.90 & 30.67 & 30.22 & 30.23 \\
 & 0.5 & 32.60 & 10.93 & 9.12 & 9.40 \\
\bottomrule
\end{tabular}
\end{table}

%% file: tables/app_population.tex
\begin{table}[ht]
\centering
\footnotesize
\setlength{\tabcolsep}{4pt}
\caption{Population certificates (Proposition~\ref{prop:population}, confidence 0.95, KL-OT, $s=4$): certified robust accuracy on all test images from the raw radii (\cref{tab:app-certified-rs} instead sets the radii allowed to fail to zero) and the population lower bound; $k$: radii allowed to be wrong. $\lambda$ is chosen on a random half of the images and the bound evaluated on the other half (500 for RS, 5000 for LipNet).}
\label{tab:app-population}
\begin{tabular}{@{}lrrrr@{}}
\toprule
Model & $\rho$ & Test set & Population & $k$ \\
\midrule
LipConvNet-M, AOL & 0.0625 & 52.23 & 51.48 & 0 \\
 & 0.125 & 38.97 & 38.12 & 0 \\
 & 0.25 & 19.63 & 18.73 & 0 \\
LipConvNet-M, CPL & 0.0625 & 56.35 & 55.19 & 0 \\
 & 0.125 & 43.30 & 42.29 & 0 \\
 & 0.25 & 23.24 & 22.12 & 0 \\
LipConvNet-M, SLL & 0.0625 & 54.06 & 53.16 & 0 \\
 & 0.125 & 40.86 & 39.84 & 0 \\
 & 0.25 & 21.00 & 19.79 & 0 \\
Smoothing, $\sigma=0.12$ & 0.0625 & 60.67 & 53.38 & 2 \\
 & 0.125 & 45.70 & 38.39 & 2 \\
 & 0.25 & 12.35 & 4.97 & 2 \\
Smoothing, $\sigma=0.25$ & 0.0625 & 57.67 & 52.48 & 2 \\
 & 0.125 & 46.97 & 41.50 & 2 \\
 & 0.25 & 29.98 & 23.80 & 2 \\
Smoothing, $\sigma=0.5$ & 0.0625 & 51.64 & 46.11 & 2 \\
 & 0.125 & 43.27 & 38.06 & 2 \\
 & 0.25 & 30.27 & 24.93 & 2 \\
Smoothing, $\sigma=1.0$ & 0.0625 & 35.88 & 29.00 & 2 \\
 & 0.125 & 30.52 & 23.38 & 2 \\
 & 0.25 & 22.16 & 14.71 & 2 \\
\bottomrule
\end{tabular}
\end{table}

%% file: tables/app_stats.tex
\begin{table}[t]
\centering
\scriptsize
\setlength{\tabcolsep}{3pt}
\caption{\textbf{Where the gaps of \cref{tab:main} come from} ($\rho_0$, 10k test images, points). Allocation: official $W_2$ number minus the $W_2$ robust accuracy of the candidates of the same run (WDA and W-PGD at $\rho_0$) scored by the common criterion and allocated exactly; positive values mean that exact allocation is the stronger attack. Support: \mreval\ minus a single candidate family, both allocated exactly (negative: the union is stronger); ours: DeepFool and PGD; AA: AutoAttack. $^*$: the 95\% paired-bootstrap interval excludes 0.}
\label{tab:app-stats}
\begin{tabular}{@{}l rr rr rrrr@{}}
\toprule
 & \multicolumn{2}{c}{Allocation ($W_2$)} & \multicolumn{2}{c}{Support, $W_2$} & \multicolumn{4}{c}{Support, KL-OT} \\
\cmidrule(lr){2-3}\cmidrule(lr){4-5}\cmidrule(lr){6-9}
Model & WDA & W-PGD & $-$WDA$^\dagger$ & $-$W-PGD$^\dagger$ & $-$WDA$^\dagger$ & $-$W-PGD$^\dagger$ & $-$ours & $-$AA \\
\midrule
\multicolumn{9}{@{}l}{\emph{$\ell_\infty$ models, $\rho_0=8/255$}} \\
\texttt{Wong2020Fast} & $-$0.14 & 0.00 & $-4.40^*$ & $-13.26^*$ & $-4.15^*$ & $-12.65^*$ & $-5.36^*$ & $-0.95^*$ \\
\texttt{Sehwag2021Proxy} & $-$0.07 & 0.00 & $-4.39^*$ & $-10.89^*$ & $-4.04^*$ & $-10.27^*$ & $-4.92^*$ & $-0.97^*$ \\
\texttt{Rebuffi2021Fixing} & $-$0.09 & 0.00 & $-2.53^*$ & $-7.35^*$ & $-2.45^*$ & $-7.03^*$ & $-3.32^*$ & $-1.24^*$ \\
\texttt{Standard} & 0.00 & 0.00 & $0.00$ & $0.00$ & $0.00$ & $0.00$ & $0.00$ & $0.00$ \\
\texttt{Cui2023Decoupled} & $-$0.04 & $-$0.00 & $-4.36^*$ & $-8.65^*$ & $-4.01^*$ & $-8.19^*$ & $-5.21^*$ & $-1.45^*$ \\
\texttt{Wang2023Better} & $-$0.04 & 0.00 & $-4.13^*$ & $-9.04^*$ & $-3.80^*$ & $-8.59^*$ & $-5.01^*$ & $-1.53^*$ \\
\texttt{Xu2023Exploring} & $-$0.02 & 0.00 & $-11.94^*$ & $-13.27^*$ & $-11.24^*$ & $-12.60^*$ & $-11.35^*$ & $-0.60^*$ \\
\addlinespace
\multicolumn{9}{@{}l}{\emph{$\ell_2$ models, $\rho_0=0.5$}} \\
\texttt{Rice2020Overfitting} & $-$0.05 & $-$0.00 & $-2.11^*$ & $-7.03^*$ & $-2.06^*$ & $-6.79^*$ & $-2.91^*$ & $-0.56^*$ \\
\texttt{Sehwag2021Proxy} & $-$0.04 & $-$0.00 & $-1.85^*$ & $-5.66^*$ & $-1.87^*$ & $-5.53^*$ & $-2.60^*$ & $-1.21^*$ \\
\texttt{Rade2021Helper} & $-$0.04 & $-$0.00 & $-0.90^*$ & $-3.19^*$ & $-0.93^*$ & $-3.15^*$ & $-1.32^*$ & $-1.91^*$ \\
\texttt{Ding2020MMA} & $-$0.01 & $-$0.00 & $-2.21^*$ & $-5.21^*$ & $-2.21^*$ & $-5.07^*$ & $-6.05^*$ & $-0.58^*$ \\
\texttt{Engstrom2019Robustness} & $-$0.02 & $-$0.00 & $-2.39^*$ & $-6.81^*$ & $-2.35^*$ & $-6.59^*$ & $-5.62^*$ & $-0.39^*$ \\
\texttt{Standard} & 0.00 & 0.00 & $0.00$ & $0.00$ & $0.00$ & $0.00$ & $0.00$ & $0.00$ \\
\texttt{Wang2023Better} & $-$0.02 & $-$0.00 & $-2.51^*$ & $-4.48^*$ & $-2.56^*$ & $-4.48^*$ & $-3.19^*$ & $-1.00^*$ \\
\texttt{Rebuffi2021Fixing} & $-$0.06 & 0.00 & $-1.12^*$ & $-3.36^*$ & $-1.15^*$ & $-3.37^*$ & $-1.56^*$ & $-1.94^*$ \\
\bottomrule
\end{tabular}
\end{table}

%% file: tables/app_hk.tex
\begin{table}[t]
\centering
\footnotesize
\setlength{\tabcolsep}{5pt}
\caption{\textbf{HK robust accuracy (\%; $\downarrow$: lower is a stronger attack)} at $\rho_0$ with $\delta=1/8$, 10k test images; columns as in \cref{tab:main}, strongest attack in \textbf{bold}, \mreval\ shaded. Last column: \mreval\ HK minus \mreval\ KL-OT, in points.}
\label{tab:app-hk}
\begin{tabular}{@{}l rr>{\columncolor{oursbg}}r r@{}}
\toprule
 & \multicolumn{3}{c}{HK ball $\downarrow$} & \\
\cmidrule(lr){2-4}
Model & WDA$^\dagger$ & W-PGD$^\dagger$ & \mreval{} & HK $-$ KL-OT \\
\midrule
\multicolumn{5}{@{}l}{\emph{$\ell_\infty$ models, $\rho_0=8/255$}} \\
\texttt{Wong2020Fast} & 11.89 & 20.30 & \textbf{7.79} & 0.18 \\
\texttt{Sehwag2021Proxy} & 23.62 & 29.80 & \textbf{19.65} & 0.05 \\
\texttt{Rebuffi2021Fixing} & 24.33 & 28.86 & \textbf{21.86} & $-$0.04 \\
\texttt{Standard} & \textbf{0.00} & \textbf{0.00} & \textbf{0.00} & 0.00 \\
\texttt{Cui2023Decoupled} & 33.44 & 37.58 & \textbf{29.49} & $-$0.11 \\
\texttt{Wang2023Better} & 33.03 & 37.78 & \textbf{29.29} & $-$0.11 \\
\texttt{Xu2023Exploring} & 38.46 & 39.80 & \textbf{27.36} & $-$0.08 \\
\addlinespace
\multicolumn{5}{@{}l}{\emph{$\ell_2$ models, $\rho_0=0.5$}} \\
\texttt{Rice2020Overfitting} & 33.27 & 37.95 & \textbf{31.19} & $-$0.16 \\
\texttt{Sehwag2021Proxy} & 43.06 & 46.69 & \textbf{41.17} & $-$0.26 \\
\texttt{Rade2021Helper} & 44.58 & 46.77 & \textbf{43.63} & $-$0.28 \\
\texttt{Ding2020MMA} & 33.98 & 36.81 & \textbf{31.74} & $-$0.16 \\
\texttt{Engstrom2019Robustness} & 35.44 & 39.65 & \textbf{33.07} & $-$0.19 \\
\texttt{Standard} & \textbf{0.00} & \textbf{0.00} & \textbf{0.00} & 0.00 \\
\texttt{Wang2023Better} & 52.80 & 54.70 & \textbf{50.21} & $-$0.41 \\
\texttt{Rebuffi2021Fixing} & 47.86 & 50.06 & \textbf{46.69} & $-$0.32 \\
\bottomrule
\end{tabular}
\end{table}

%% file: tables/app_first_order.tex
\begin{table}[ht]
\centering
\small
\setlength{\tabcolsep}{4pt}
\caption{First-order check on the toy 2-D network ($s=s_{\rm bal}$): $(V-m)/(\delta K)$ for the dual upper bound and the explicit lower bound of each ball. Rows with $\delta\ge0.05$ for HK are where the certificate's $t\ge\sup\ell$ binds and mass creation takes over (Proposition~\ref{prop:teleport}).}
\label{tab:app-first}
\begin{tabular}{@{}lrrrr@{}}
\toprule
$\delta$ & HK lower & HK upper & KL-OT lower & KL-OT upper \\
\midrule
0.2 & 2.83378 & 3.21388 & 1.28257 & 1.28257 \\
0.1 & 1.42763 & 1.75603 & 1.14647 & 1.14647 \\
0.05 & 0.79054 & 1.15403 & 1.07550 & 1.07550 \\
0.02 & 1.04157 & 1.04157 & 1.03062 & 1.03063 \\
0.01 & 1.02061 & 1.02061 & 1.01534 & 1.01534 \\
0.005 & 1.01026 & 1.01026 & 1.00767 & 1.00767 \\
0.002 & 1.00409 & 1.00409 & 1.00306 & 1.00307 \\
0.001 & 1.00204 & 1.00204 & 1.00153 & 1.00153 \\
\bottomrule
\end{tabular}
\end{table}

%% file: tables/app_second_order.tex
\begin{table}[ht]
\centering
\small
\setlength{\tabcolsep}{4pt}
\caption{Second-order coefficient on two small networks: prediction of Theorem~\ref{thm:second} against the solver (midpoint of the dual and primal bounds, Richardson-extrapolated from $\delta=0.002,0.001$).}
\label{tab:app-gamma}
\begin{tabular}{@{}llcrrr@{}}
\toprule
Network & $s/s_{\rm bal}$ & Set & Predicted $\Gamma$ & Solver & Rel.\ error \\
\midrule
toy 2-D & 0.3 & HK & 1.1184 & 1.1184 & 2.4e-07 \\
toy 2-D & 0.3 & KL-OT & 0.7487 & 0.7444 & 5.7e-03 \\
toy 2-D & 1 & HK & 2.4932 & 2.4932 & 9.7e-06 \\
toy 2-D & 1 & KL-OT & 1.8724 & 1.8717 & 3.8e-04 \\
toy 2-D & 3 & HK & 12.8039 & 12.8167 & 1.0e-03 \\
toy 2-D & 3 & KL-OT & 11.9425 & 11.9551 & 1.1e-03 \\
\midrule
20-D & 0.3 & HK & 3.4777 & 3.4777 & 2.3e-06 \\
20-D & 0.3 & KL-OT & 2.3229 & 2.3229 & 6.1e-07 \\
20-D & 1 & HK & 5.6269 & 5.6269 & 4.8e-06 \\
20-D & 1 & KL-OT & 4.0478 & 4.0439 & 9.7e-04 \\
20-D & 3 & HK & 20.3700 & 20.3433 & 1.3e-03 \\
20-D & 3 & KL-OT & 18.3844 & 18.3871 & 1.5e-04 \\
\bottomrule
\end{tabular}
\end{table}

%% file: tables/app_cifar_loss.tex
\begin{table}[ht]
\centering
\footnotesize
\setlength{\tabcolsep}{4pt}
\caption{Loss level on CIFAR-10 ($\ell_2$, $s=s_{\rm bal}$; 500 test images for \texttt{Rice2020Overfitting} and 200 for \texttt{Standard}): attack value over the first-order and second-order predictions, $(V_{\rm att}-m)/(\text{prediction}-m)$, as KL-OT / HK, and Proposition~\ref{prop:teleport}'s mass creation bound over the first-order prediction. $u=\delta s^2\sqrt G/K$: typical $\ell_2$ displacement of an image by the first-order attack, in pixel units (an image has norm about 30).}
\label{tab:app-cifar-loss}
\begin{tabular}{@{}lrrccr@{}}
\toprule
Model & $u$ & $\delta$ & vs 1st order & vs 2nd order & Creation / 1st \\
\midrule
\texttt{Rice2020Overfitting} & 0.001 & 0.00142 & 1.0029 / 1.0038 & 0.9999 / 0.9999 & 0.0350 \\
 & 0.003 & 0.00425 & 1.0074 / 1.0100 & 0.9999 / 1.0000 & 0.1049 \\
 & 0.01 & 0.0142 & 1.0244 / 1.0335 & 1.0009 / 1.0015 & 0.3498 \\
 & 0.03 & 0.0425 & 1.0734 / 1.1014 & 1.0001 / 1.0024 & 1.0489 \\
 & 0.1 & 0.142 & 1.2549 / 1.3777 & 1.0097 / 1.0377 & 3.4805 \\
 & 0.3 & 0.425 & 1.7068 / 2.3193 & 1.0082 / 1.1911 & 10.0203 \\
\midrule
\texttt{Standard} & 0.001 & 0.0284 & 1.0811 / 1.1115 & 0.9880 / 0.9917 & 0.5983 \\
 & 0.003 & 0.0852 & 1.2075 / 1.3265 & 0.9506 / 0.9826 & 1.7919 \\
 & 0.01 & 0.284 & 1.5870 / 2.0985 & 0.8683 / 1.0025 & 5.8632 \\
\bottomrule
\end{tabular}
\end{table}